\documentclass{article}

\PassOptionsToPackage{numbers,sort&compress}{natbib}

 \usepackage[main, final]{neurips_2026}

\usepackage[utf8]{inputenc} %
\usepackage[T1]{fontenc}    %
\usepackage{graphicx}
\usepackage{tikz}
\usetikzlibrary{arrows.meta,calc}
\usepackage{hyperref}       %
\usepackage{titletoc}       %
\usepackage{url}            %
\usepackage{booktabs}       %
\usepackage{multirow}       %
\usepackage{amsfonts}       %
\usepackage{amssymb}        %
\usepackage{nicefrac}       %
\usepackage[expansion=false]{microtype}      %
\usepackage{xcolor}         %
\usepackage{placeins}
\usepackage{amsmath}
\usepackage{amsthm}
\usepackage{wrapfig}
\usepackage{calc}


\newtheorem{theorem}{Theorem}[section]

\title{Unsupervised Concept Discovery\\
with Dirichlet Concept Diffusion Models
}

\author{%
  Yuchong Geng \qquad Ao Tang \\
  School of Electrical and Computer Engineering \\
  Cornell University \\
  Ithaca, NY 14853 \\
  \texttt{\{yg534, atang\}@cornell.edu}
}

\begin{document}

\maketitle

\begin{abstract}
  We show that a generative model can discover concepts from data in an unsupervised setting while learning to generate. The Dirichlet Concept Diffusion Model (DCDM) embeds concept discovery into diffusion-based generation. DCDM learns concept centers and infers a Dirichlet distribution over them for each input. The resulting weighted center shapes the forward diffusion mean and reverse denoising process, so components are learned through the same evidence lower bound used to model the data. The method uses no class labels, attribute annotations, captions, pretrained text-to-image priors, or semantic concept supervision. Analysis shows how the formulation preserves concept-level information along diffusion paths and reduces denoising ambiguity, creating pressure for concept centers to capture stable modes. Experiments across diverse image domains show that the learned components form coherent prototypes, support interventions, and reflect recurring visual structure. Code is available at \url{https://github.com/Yuchong-Geng/dcdm}.
\end{abstract}

\section{Introduction}

Richard Feynman's maxim, ``What I cannot create, I do not understand,'' suggests a natural test for modern generative models. If a model learns to create images, can the learning process also uncover reusable concept components that help explain the images it creates? Existing image generators can synthesize realistic samples, yet sample quality alone does not reveal whether the model has structured its representation around interpretable and reusable abstractions. What is missing is a model whose process of learning to generate exposes the recurring components driving its samples.
 
Researchers have long studied how observations can be organized into reusable abstractions, from early rule-based, category-based, and probabilistic accounts to modern neural and multimodal formulations \citep{angluin1988queries,tom_ml,alcove,anderson1991rational,box,Mao2019TheNC,ucla_competence_learner,Mei2022FALCONFV,marconato2022glancenets,geng2026a,teehan2024collegeconceptembeddinggeneration}. Concept Bottleneck Models and their variants further show that concept structure can support interpretable prediction, intervention, and probabilistic reasoning \citep{koh2020cbm,oikarinen2023labelfreecbm,yuksekgonul2023posthoccbm,xu2024energybasedconceptbottleneckmodels}. Despite these advances, many concept-learning methods still depend on externally specified semantic information. Such information is costly to obtain and difficult to scale.

We therefore ask whether a generative model can discover concept components from data alone, with components emerging from the same evidence lower bound used to model the data distribution. No class labels, attribute annotations, captions, pretrained text-image priors, or semantic concept supervision are used to define or learn them.

The Dirichlet Concept Diffusion Model (DCDM) makes concept discovery intrinsic to the diffusion model's process of learning to generate. Standard diffusion perturbs all samples toward a single zero-centered Gaussian target, independent of their underlying content. In contrast, DCDM learns a set of concept centers and, for each input, infers a Dirichlet distribution over them. The weighted average of these centers defines the forward diffusion mean and steers the reverse denoising process. Through these dynamics, the data-likelihood objective drives the centers to capture structure that explains and generates the data.

The proposed formulation departs from mixture and discrete latent-variable models that place component structure in a latent bottleneck and typically commit each sample to a single component \citep{vae_clustering,gumbel,curl,infinitevae,kong2024learning}. Separately, prior Dirichlet VAEs place the Dirichlet on a VAE bottleneck latent \citep{joo2019dirichletvariationalautoencoder}, but do not learn explicit concept centers in data space or integrate the Dirichlet into diffusion dynamics. DCDM instead infers a Dirichlet distribution that combines multiple concept centers in different proportions, allowing recurring patterns to be shared across samples while preserving instance-level variation, and threads concept structure through the corruption path, the reverse posterior, and generation themselves. In contrast to prior generative approaches to concept discovery that obtain semantic structure through pretrained text-to-image models, post-hoc decomposition, or external concept sources \citep{comet,decomp,liu2023unsupervised,NoiseCLR,disdiff}, DCDM takes a fully unsupervised route in which concept discovery arises from a single data-likelihood objective.

We make three contributions. (1) We introduce DCDM, a fully unsupervised diffusion formulation that learns Dirichlet-weighted concept centers from the data-likelihood objective alone. (2) We analyze how the formulation preserves concept-level information through the forward diffusion path and reduces denoising ambiguity in the reverse process, creating pressure for concept centers to capture stable modes as generation proceeds from concept-level recovery to instance-level refinement. (3) We evaluate DCDM across diverse and visually complex image domains through qualitative, interventional, and quantitative diagnostics, showing that the learned components consistently reflect recurring visual structure.

\section{Method}

\subsection{Preliminaries}

\paragraph{DDPM.} Denoising Diffusion Probabilistic Models (DDPMs) \citep{sohldickstein2015diffuion_model, ho2020ddpm, kingma2023variationaldiffusionmodels} define a Markov forward process that gradually perturbs data toward Gaussian noise and train a neural reverse process to denoise it. With variance schedule $\{\beta_t\}_{t=1}^T$, the forward transition is

\begin{equation*}
    q(\mathbf{x}_t \mid \mathbf{x}_{t-1}) = \mathcal{N}(\mathbf{x}_t \mid \sqrt{1-\beta_t}\mathbf{x}_{t-1}, \beta_t \mathbf{I}) \quad q(\mathbf{x}_{1:T} \mid \mathbf{x}_0) = \prod^T_{t=1} q(\mathbf{x}_t \mid \mathbf{x}_{t-1})
\end{equation*}

\noindent
The learned model approximates the corresponding reverse transitions, typically using a Gaussian denoising parameterization.

\paragraph{Latent Diffusion.} Pixel-space diffusion is computationally expensive for high-resolution images. Latent diffusion models first encode images into a lower-dimensional VAE latent space, train the diffusion model in that space, and decode denoised latents back to images \citep{rombach2021latentdiffusion}.

\subsection{Dirichlet Concept Diffusion Model}

\begin{figure}[ht]
  \centering
  % Reuse the geometry, sample positions, and arrows from slide 4
% in dcdm_slides/dcdm_seminar.tex.
% Colors distinguish representative concept mixtures across both panels.
\begingroup
\definecolor{overviewBlue}{RGB}{0,114,178}
\definecolor{overviewOrange}{RGB}{213,94,0}
\definecolor{overviewTeal}{RGB}{0,158,115}
\footnotesize
\begin{minipage}[t]{0.48\linewidth}
  \raggedright
  \textbf{(a) DDPM}\par\vspace{0.3em}
  \begin{minipage}[t][2.5\baselineskip][t]{\linewidth}
    \raggedright
    All samples drift toward a single Gaussian.
  \end{minipage}
  \par\centering
  \begin{tikzpicture}[scale=1.0]
    \useasboundingbox (-2.7,-1.9) rectangle (2.7,1.9);
    \fill[gray!15] (0,0) ellipse (1.6 and 0.9);
    \node at (0,0) {\(\mathcal{N}(\mathbf{0},\mathbf{I})\)};
    \foreach \x/\y/\col in {%
      -2.2/1.0/overviewBlue, -2.0/-1.1/overviewTeal,
      2.1/0.9/overviewOrange, 2.3/-1.0/overviewOrange,
      -1.4/1.5/overviewBlue, 1.4/-1.4/overviewTeal%
    } {
      \fill[\col] (\x,\y) circle (0.06);
      \draw[->, \col!75, thin] (\x,\y) -- ($(0,0)!0.85!(\x,\y)$);
    }
  \end{tikzpicture}
  \par\vspace{0.3em}\centering
  \(\mathbf{x}_T \approx \boldsymbol{\epsilon}\)
\end{minipage}\hfill
\begin{minipage}[t]{0.48\linewidth}
  \raggedright
  \textbf{(b) DCDM}\par\vspace{0.3em}
  \begin{minipage}[t][2.5\baselineskip][t]{\linewidth}
    \raggedright
    Each sample drifts toward a Dirichlet-weighted\\concept center.
  \end{minipage}
  \par\centering
  \begin{tikzpicture}[scale=1.0]
    \useasboundingbox (-2.7,-1.9) rectangle (2.7,1.9);
    \foreach \cx/\cy/\col in {%
      -1.2/0.6/overviewBlue, 1.2/0.6/overviewOrange,
      0/-1.0/overviewTeal%
    } {
      \fill[\col!20] (\cx,\cy) ellipse (0.6 and 0.4);
      \fill[\col] (\cx,\cy) circle (0.07);
    }
    \foreach \x/\y/\tx/\ty/\col in {%
      -2.2/1.0/-1.2/0.6/overviewBlue, -1.6/1.4/-1.2/0.6/overviewBlue,
      2.0/1.1/1.2/0.6/overviewOrange, 1.6/1.4/1.2/0.6/overviewOrange,
      -0.5/-1.6/0/-1.0/overviewTeal, 0.6/-1.5/0/-1.0/overviewTeal%
    } {
      \fill[\col] (\x,\y) circle (0.06);
      \draw[->, \col!75, thin] (\x,\y) -- ($(\tx,\ty)!0.7!(\x,\y)$);
    }
  \end{tikzpicture}
  \par\vspace{0.3em}\centering
  \(\mathbf{x}_T \approx \sum_{k=1}^{K}\pi_k\,\mathbf{c}_k+\boldsymbol{\epsilon}\)
\end{minipage}
\par\vspace{0.8em}\centering
\(\boldsymbol{\epsilon}\sim\mathcal{N}(\mathbf{0},\mathbf{I})\)
\par
\endgroup
  \caption{\textbf{Concept discovery through generative learning.} DDPM progressively removes sample-dependent structure as samples approach a common zero-centered Gaussian. DCDM instead drifts each sample toward a Dirichlet-weighted combination of learned concept centers, retaining concept-level information in the diffusion mean even at high noise. Optimizing a fully unsupervised generative objective encourages these centers to capture shared semantic structure, allowing concepts to emerge without labels or concept supervision.}
  \label{fig:dcdm-overview}
\end{figure}
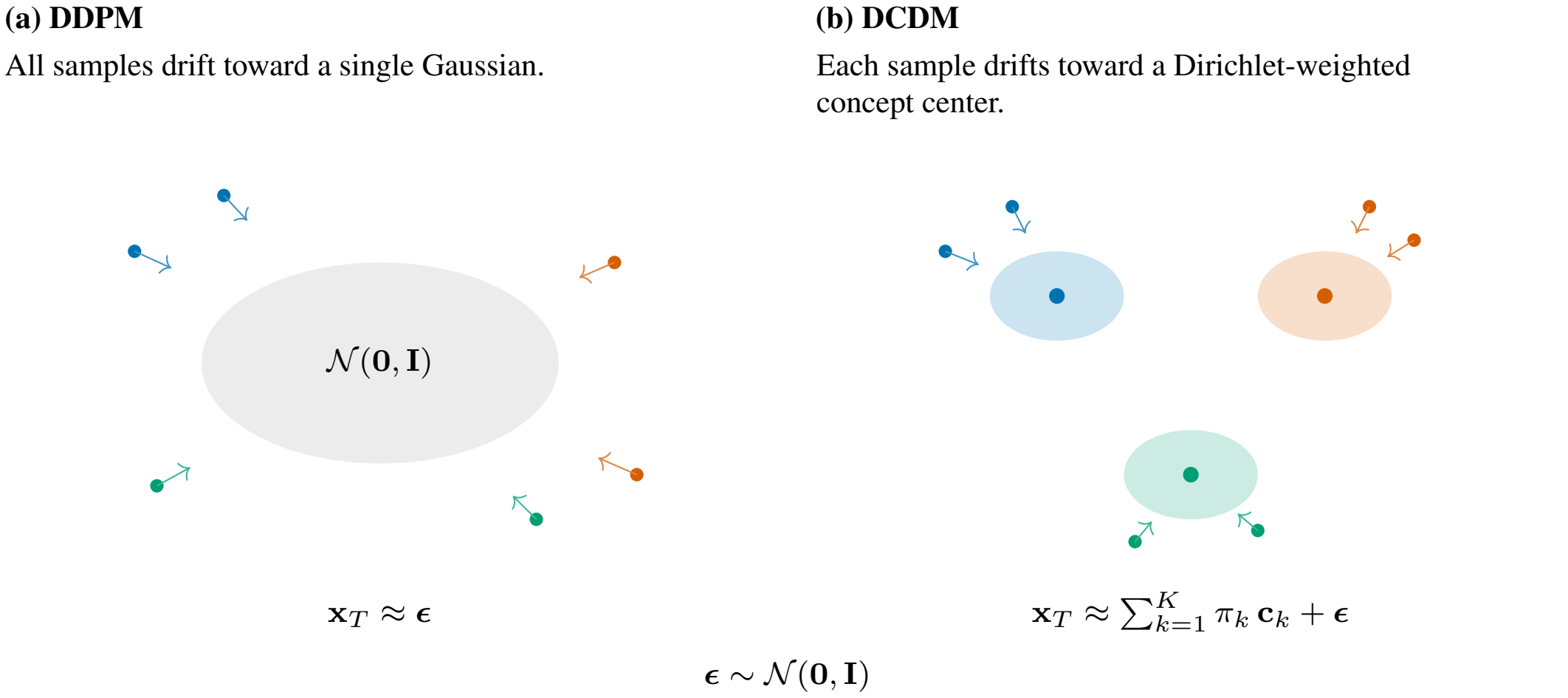

The core idea behind the proposed Dirichlet Concept Diffusion Model (DCDM) is simple and intuitive. Instead of using a single transition kernel that perturbs all input data toward a standard Gaussian, regardless of their semantic structure, we introduce a Gaussian transition kernel whose mean is parameterized as a weighted combination of learned concept centers, which biases the diffusion process toward structured regions of the data space. Naturally, each component corresponds to a distinct ``concept'' within a data distribution that is often multimodal. At a high level, generating meaningful samples requires the model to capture shared structure across data points and represent them in terms of these underlying concepts. Given an input data point, the model infers a distribution over these concept centers, which composes multiple concepts into a weighted representation that parameterizes the transition dynamics. Concept discovery therefore arises from the same unsupervised objective used to learn the generative model. Figure~\ref{fig:dcdm-overview} contrasts the forward processes of DDPM and DCDM.

\paragraph{Notation.} We largely follow the standard notation used in DDPMs, with only necessary modifications. Specifically, we denote the data at timestep \( t \in [0, T] \) by \( \mathbf{x}_t \). We use \(q_\phi\) for the variational forward process, \(p_\theta\) for the denoising transitions in the reverse process and \(p_{\theta, \phi}\) for the full generative joint. For a family of \( K \) concept centers, let \( \boldsymbol{\pi} \sim \mathrm{Dir}(\boldsymbol{\alpha}) \) denote a latent variable on the probability simplex \( \Delta^{K-1} \), representing a distribution over the \( K \) components, where \( \boldsymbol{\alpha} \in \mathbb{R}_+^K \). Let \( k \in \{1, \dots, K\} \) index the \( k \)-th component, with learnable concept center \( \mathbf{c}_{\phi,k} \), which we abbreviate as \( \mathbf{c}_k \) when the context is clear. We define the aggregated concept center corresponding to \( \boldsymbol{\pi} \) as $\mathbf{c}(\boldsymbol{\pi}) := \sum_{k=1}^K \pi_k \mathbf{c}_k$. To avoid confusion, we distinguish between different mean-like quantities. The notation \( \mathbf{c}_k \) denotes the learnable center of the \( k \)-th component, \( \mathbf{c}(\boldsymbol{\pi}) \) denotes the aggregated concept center parameterized by \( \boldsymbol{\pi} \), \( \widetilde{\boldsymbol{\mu}}_t(\cdot) \) denotes the posterior mean in the reverse step, and \( \boldsymbol{\mu}_\theta(\cdot) \) denotes the neural-network output in the denoising process. The noise schedule is defined as the sequence $\{\beta_t\}_{t=1}^T$, where each $\beta_t \in (0, 1)$. We define \( \alpha_t := 1 - \beta_t \) and \( \bar{\alpha}_t := \prod_{s=1}^t \alpha_s \).

\subsubsection{Forward Diffusion}

Similar to standard DDPM, a Gaussian transition kernel defines the forward diffusion process in our model. The diffusion gradually pulls input data toward the aggregated concept center \( \mathbf{c}(\boldsymbol{\pi}) \) under a shared schedule $\{\eta_t\}_{t=1}^T$. Specifically, we have:

\begin{equation}
\label{eq:transition_kernel}
    q_\phi(\mathbf{x}_t \mid \mathbf{x}_{t-1}, \boldsymbol{\pi}) = \mathcal{N}(\mathbf{x}_t \mid \sqrt{\alpha_t} \mathbf{x}_{t-1} + \eta_t \mathbf{c}(\boldsymbol{\pi}), \beta_t\mathbf{I}).
\end{equation}

We set \(\eta_t=1-\sqrt{\alpha_t}\), which makes the aggregated concept center \(\mathbf{c}(\boldsymbol{\pi})\) the fixed point of the noiseless dynamics. Under this choice, the marginal at timestep \(t\) admits the closed form
\[
q_\phi(\mathbf{x}_t\mid \mathbf{x}_0,\boldsymbol{\pi})
=
\mathcal{N}
\left(
\mathbf{x}_t
\mid
\sqrt{\bar{\alpha}_t}\mathbf{x}_0
+
(1-\sqrt{\bar{\alpha}_t})\mathbf{c}(\boldsymbol{\pi}),
(1-\bar{\alpha}_t)\mathbf{I}
\right),
\]

\subsubsection{Reverse Diffusion}

For $t \ge 2$, the one-step reverse posterior conditioned on $\mathbf{x}_0$ is the closed-form Gaussian
\begin{equation}
\begin{gathered}
q_\phi(\mathbf{x}_{t-1}\mid \mathbf{x}_t,\mathbf{x}_0,\boldsymbol{\pi})
=
\mathcal{N}\!\left(
\mathbf{x}_{t-1}\mid
\widetilde{\boldsymbol{\mu}}_t(\mathbf{x}_t,\mathbf{x}_0,\boldsymbol{\pi}),
\tilde{\beta}_t \mathbf{I}
\right), \\
\widetilde{\boldsymbol{\mu}}_t(\mathbf{x}_t,\mathbf{x}_0,\boldsymbol{\pi})
=
A_t \mathbf{x}_t + B_t \mathbf{x}_0 + C_t \mathbf{c}(\boldsymbol{\pi}), \\[0.25em]
A_t
=
\frac{\sqrt{\alpha_t}\bigl(1-\bar{\alpha}_{t-1}\bigr)}{1-\bar{\alpha}_t},
\qquad
B_t
=
\frac{\sqrt{\bar{\alpha}_{t-1}}\,\beta_t}{1-\bar{\alpha}_t}, \\
C_t
=
1 - A_t - B_t
=
\frac{\bigl(1-\sqrt{\alpha_t}\bigr)\bigl(1-\sqrt{\bar{\alpha}_{t-1}}\bigr)}{1+\sqrt{\bar{\alpha}_t}},
\qquad
\tilde{\beta}_t
=
\frac{1-\bar{\alpha}_{t-1}}{1-\bar{\alpha}_t}\,\beta_t.
\end{gathered}
\end{equation}

A generator trained to approximate the posterior distribution takes the form:
\begin{equation}
    p_\theta(\mathbf{x}_{t-1} \mid \mathbf{x}_t, \boldsymbol{\pi})
    =
    \mathcal{N}
    \left(
        \mathbf{x}_{t-1}
        \mid
        \boldsymbol{\mu}_\theta(\mathbf{x}_t, \mathbf{c}(\boldsymbol{\pi}), t),
        \tilde{\beta}_t \mathbf{I}
    \right).
\end{equation}

We initialize the reverse process from a concept-dependent terminal distribution $p_\phi(\mathbf{x}_T \mid \boldsymbol{\pi})=\mathcal{N}\left(\mathbf{x}_T \mid \mathbf{c}(\boldsymbol{\pi}), \mathbf{I}\right)$.

\subsubsection{Fitting the Model}

We fit the model by maximizing the evidence lower bound (ELBO). Given a data sample $\mathbf{x}_0$, the ELBO for its log data likelihood is given by:

\begin{equation}
\label{elbo}
    \log p_{\theta,\phi}(\mathbf{x}_0) \ge \mathbb{E}_{q_\phi} \left[  \log \frac{p_{\theta,\phi}(\mathbf{x}_0, \mathbf{x}_{1:T}, \boldsymbol{\pi})}{q_\phi(\boldsymbol{\pi}, \mathbf{x}_{1:T} \mid \mathbf{x}_0)} \right] := -\mathcal{L}(\mathbf{x}_0).
\end{equation}

The variational encoder factorizes as

\begin{equation}
\label{encoder_term}
    q_\phi(\boldsymbol{\pi}, \mathbf{x}_{1:T} \mid \mathbf{x}_0) = q_\phi(\boldsymbol{\pi} \mid \mathbf{x}_0) q_\phi(\mathbf{x}_{1:T} \mid \mathbf{x}_{0}, \boldsymbol{\pi}) = q_\phi(\boldsymbol{\pi} \mid \mathbf{x}_0) \prod_{t=1}^{T}q_\phi(\mathbf{x}_{t} \mid \mathbf{x}_{t-1}, \boldsymbol{\pi})
\end{equation}

where $q_\phi(\boldsymbol{\pi} \mid \mathbf{x}_0)$ is modeled as a Dirichlet distribution, $q_\phi(\boldsymbol{\pi} \mid \mathbf{x}_0) = \mathrm{Dir}(\boldsymbol{\alpha})$, and is parameterized by a neural network denoted as $f_{\text{concept}}^\phi: \mathbf{x}_0 \mapsto \mathbb{R}_+^K$. It takes a clean input \( \mathbf{x}_0 \) and outputs concentration parameters \( \boldsymbol{\alpha} \).

The Dirichlet latent variable \( \boldsymbol{\pi} \) induces a compositional structure that allows multiple components to be active simultaneously and contribute to the representation in different proportions. As a result, the model can capture recurring patterns by reusing components across data instances, leading to a more structured and expressive representation of complex, multimodal data. Furthermore, this formulation naturally extends to multiple groups of components. One can introduce a collection of latent variables $\{\boldsymbol{\pi}^{(g)}\}_{g=1}^G$, each defined on its own simplex and associated with a separate set of component centers. The aggregated representation is then formed by combining contributions across groups, enabling different groups of components to represent distinct aspects of variation.

Combining the concept-dependent terminal distribution with the reverse denoising transitions, we have

\begin{equation}
\label{decoder_term}
    p_{\theta,\phi}(\mathbf{x}_0, \mathbf{x}_{1:T}, \boldsymbol{\pi})
    =
    p(\boldsymbol{\pi})
    p_\phi(\mathbf{x}_{T} \mid \boldsymbol{\pi})
    \prod_{t=1}^{T}
    p_\theta(\mathbf{x}_{t-1} \mid \mathbf{x}_{t}, \boldsymbol{\pi}).
\end{equation}

where \(p(\boldsymbol{\pi})\) is the prior over the simplex. In this work, we fix
\(p(\boldsymbol{\pi})\) to be a uniform prior and leave other options, such as learnable priors, as future work.

Substituting Eqs.~\eqref{encoder_term} and~\eqref{decoder_term} into Eq.~\eqref{elbo} and rearranging terms, we obtain

\begin{equation}
    \begin{split}
        \mathcal{L}(\mathbf{x}_0) &= \mathbb{E}_{q_\phi(\boldsymbol{\pi} \mid \mathbf{x}_0)} \left[ \underbrace{D_{\mathbb{KL}}(q_\phi(\mathbf{x}_T \mid \mathbf{x}_0, \boldsymbol{\pi}) \,\Vert\, p_\phi(\mathbf{x}_T \mid \boldsymbol{\pi}))}_{L_T} \underbrace{- \mathbb{E}_{q_\phi(\mathbf{x}_1 \mid \mathbf{x}_0, \boldsymbol{\pi})} \log p_\theta(\mathbf{x}_0 \mid \mathbf{x}_1, \boldsymbol{\pi}) }_{L_0} \right] + \\
        & \mathbb{E}_{q_\phi(\boldsymbol{\pi} \mid \mathbf{x}_0)} \left[ \sum_{t=2}^{T} \mathbb{E}_{q_\phi(\mathbf{x}_t \mid \mathbf{x}_0, \boldsymbol{\pi})} \underbrace{D_{\mathbb{KL}}(q_\phi(\mathbf{x}_{t-1} \mid \mathbf{x}_{t}, \mathbf{x}_0, \boldsymbol{\pi}) \,\Vert\, p_\theta(\mathbf{x}_{t-1} \mid \mathbf{x}_{t}, \boldsymbol{\pi}))}_{L_{t-1}} \right] + \\
        & \underbrace{D_{\mathbb{KL}} \left( q_\phi(\boldsymbol{\pi} \mid \mathbf{x}_0) \,\Vert\, p(\boldsymbol{\pi}) \right)}_{L_{\mathrm{reg}}}.
    \end{split}
\end{equation}

After dropping constants, the terminal KL \(L_T\) contributes only
\(\frac{1}{2}\bar{\alpha}_T\|\mathbf{x}_0-\mathbf{c}(\boldsymbol{\pi})\|_2^2\). Since diffusion schedules choose \(\bar{\alpha}_T\approx 0\), this contribution is negligible, and we omit \(L_T\) from the training objective. Following~\cite{ho2020ddpm}, we replace the reconstruction and denoising terms \(L_0\) and \(L_{t-1}\) with the standard simplified surrogate loss \(L_{\mathrm{simple}} = \mathbb{E}_{\boldsymbol{\epsilon} \sim \mathcal{N}(\boldsymbol{0}, \mathbf{I}),\, t \sim \text{Unif}(1,T)}\!\left[\left\|\boldsymbol{\epsilon} - \boldsymbol{\epsilon}_\theta(\mathbf{x}_t,\mathbf{c}(\boldsymbol{\pi}),t)\right\|_2^2\right]\), where \(\mathbf{x}_t = \sqrt{\bar{\alpha}_t}\mathbf{x}_0 + (1-\sqrt{\bar{\alpha}_t})\mathbf{c}(\boldsymbol{\pi}) + \sqrt{1-\bar{\alpha}_t}\boldsymbol{\epsilon}\). Consistent with DDPM, the denoising network
\(\boldsymbol{\epsilon}_\theta(\cdot)\)
is trained to predict the noise \(\boldsymbol{\epsilon}\). We then approximate the expectation over \(q_\phi(\boldsymbol{\pi} \mid \mathbf{x}_0)\) using Monte Carlo sampling during training and optimize

\begin{equation}
\label{eq:loss_diff}
\mathcal{L}(\theta,\phi; \mathbf{x}_0)
=
\mathbb{E}_{\boldsymbol{\pi} \sim q_\phi(\boldsymbol{\pi} \mid \mathbf{x}_0)}
\bigl[
L_{\mathrm{simple}}
\bigr]
+
D_{\mathbb{KL}}
\bigl(
q_\phi(\boldsymbol{\pi} \mid \mathbf{x}_0)
\,\Vert\,
p(\boldsymbol{\pi})
\bigr).
\end{equation}

We denote the first term in Eq.~\eqref{eq:loss_diff} by \(L_{\text{diff}}\) and the KL term by \(L_{\mathrm{reg}}\).

Given $\mathbf{x}_0$, $L_{\text{diff}}$ encourages the concept encoder $f_{\text{concept}}^\phi$, which parameterizes $q_\phi(\boldsymbol{\pi} \mid \mathbf{x}_0)$, to produce latent distributions that enable accurate denoising of $\mathbf{x}_0$. The concept centers are shared across samples and optimized jointly with the encoder and denoiser. Gradients from \(L_{\text{diff}}\) reach the centers through both the concept-dependent forward mean and the denoiser's conditioning input. The linear aggregation \(\mathbf{c}(\boldsymbol{\pi})=\sum_{k=1}^{K}\pi_k\mathbf{c}_k\) scales each sample's gradient contribution to center \(\mathbf{c}_k\) by its weight \(\pi_k\), as inferred by the concept encoder through \(q_\phi(\boldsymbol{\pi}\mid\mathbf{x}_0)\). Together, these updates encourage the inferred concept distributions and shared centers to capture information useful for reconstructing the data under the diffusion process. As a result, the model naturally discovers structure in the data through the objective of improving denoising performance.

On the other hand, $L_{\mathrm{reg}}$ regularizes $q_\phi(\boldsymbol{\pi} \mid \mathbf{x}_0)$ by discouraging degenerate solutions and encouraging diversity in the latent distributions. Without this regularization, the model may collapse to producing nearly identical or highly concentrated Dirichlet distributions, effectively reducing to standard DDPM behavior.

Appendix~\ref{app:dcdm_derivations} gives the full derivations.

\subsection{Latent Dirichlet Concept Diffusion}

To improve computational efficiency, we extend DCDM to a latent formulation in a pretrained VAE latent space. Let \( \mathbf{z}_0 = \mathcal{E}(\mathbf{x}_0) \), where \( \mathcal{E} \) denotes the encoder. All diffusion states and learnable concept centers \( \{\mathbf{c}_k\} \) are then defined in latent space.

The forward process follows the same form as Eq.~\eqref{eq:transition_kernel}, with \( \mathbf{x} \) replaced by \( \mathbf{z} \).
\begin{equation}
q_\phi(\mathbf{z}_t \mid \mathbf{z}_{t-1}, \boldsymbol{\pi})
=
\mathcal{N}(
\mathbf{z}_t
\mid
\sqrt{\alpha_t} \mathbf{z}_{t-1}
+
(1-\sqrt{\alpha_t}) \mathbf{c}(\boldsymbol{\pi}),
\beta_t \mathbf{I}
).
\end{equation}
The reverse process and training objective follow identically in latent space, with the denoising model trained to predict noise on \( \mathbf{z}_t \) under Eq.~\eqref{eq:loss_diff}. During generation, the reverse process first produces \( \mathbf{z}_0 \), which is decoded to pixel space as \( \mathbf{x}_0 = \mathcal{D}(\mathbf{z}_0) \). 

\section{Theoretical Perspective}

We analyze why \textsc{DCDM} encourages concept discovery through the denoising objective. The aggregated concept center plays two roles, shaping diffusion trajectories and reducing ambiguity in denoising. Optimizing the objective therefore creates pressure for the model to discover stable latent centers that capture shared semantic structure across samples.

\paragraph{Diffusion-path mechanism.} To analyze how the proposed forward process differs from standard diffusion, decompose the clean sample as \(\mathbf{x}_0 = \mathbf{c}(\boldsymbol{\pi}) + \boldsymbol{\delta}\), where \(\boldsymbol{\delta}\) is the instance-specific residual around the aggregated concept center. Under standard diffusion,
\[
\mathbf{x}_t^{\mathrm{std}} = \sqrt{\bar{\alpha}_t}\mathbf{x}_0 + \sqrt{1-\bar{\alpha}_t}\boldsymbol{\epsilon} = \sqrt{\bar{\alpha}_t}\mathbf{c}(\boldsymbol{\pi}) + \sqrt{\bar{\alpha}_t}\boldsymbol{\delta} + \sqrt{1-\bar{\alpha}_t}\boldsymbol{\epsilon},
\]
whereas under the proposed process,
\[
\mathbf{x}_t^{\mathrm{prop}} = \sqrt{\bar{\alpha}_t}\mathbf{x}_0 + (1-\sqrt{\bar{\alpha}_t})\mathbf{c}(\boldsymbol{\pi}) + \sqrt{1-\bar{\alpha}_t}\boldsymbol{\epsilon} = \mathbf{c}(\boldsymbol{\pi}) + \sqrt{\bar{\alpha}_t}\boldsymbol{\delta} + \sqrt{1-\bar{\alpha}_t}\boldsymbol{\epsilon},
\]
with \(\boldsymbol{\epsilon} \sim \mathcal{N}(\mathbf{0},\mathbf{I})\). The key structural difference is that, under standard diffusion, the concept-level signal is attenuated by \(\sqrt{\bar{\alpha}_t}\), whereas under the proposed process, the aggregated center remains in the mean at every timestep. As a result, at the same noise level, the proposed forward process preserves more data-dependent semantic information, which remains visible even at high noise levels.

The same aggregated center also enters the reverse process directly. The exact reverse posterior mean can be written in the affine form \(\widetilde{\boldsymbol{\mu}}_t(\mathbf{x}_t,\mathbf{x}_0,\boldsymbol{\pi}) = A_t\mathbf{x}_t + B_t\mathbf{x}_0 + C_t\mathbf{c}(\boldsymbol{\pi})\), where \(C_t \ge 0\). Consequently, for fixed \(\mathbf{x}_t\) and \(\mathbf{x}_0\),
\[
\widetilde{\boldsymbol{\mu}}_t(\mathbf{x}_t,\mathbf{x}_0,\boldsymbol{\pi}_1) - \widetilde{\boldsymbol{\mu}}_t(\mathbf{x}_t,\mathbf{x}_0,\boldsymbol{\pi}_2) = C_t\bigl(\mathbf{c}(\boldsymbol{\pi}_1)-\mathbf{c}(\boldsymbol{\pi}_2)\bigr).
\]
The aggregated center induces separation between samples associated with different inferred semantics, steering both the forward and reverse processes. Consequently, samples with similar inferred semantics are encouraged to align around similar aggregated centers, whereas samples with different semantics follow separated diffusion paths. The proposed process therefore provides a mechanism that enables the model to organize samples around semantically meaningful concept centers.

\paragraph{Denoising mechanism.} At timestep \(t\), denoising can be viewed as a regression problem in which a noisy sample \(\mathbf{x}_t\) is used to predict a target \(\mathbf{u}\), which may be \(\mathbf{x}_0\), \(\boldsymbol{\epsilon}\), or an equivalent parameterization. A noisy sample may remain compatible with multiple plausible clean explanations, especially at large noise levels. In standard denoising, the Bayes-optimal predictor only observes \(\mathbf{x}_t\), so it must average across explanations that remain consistent with the noisy sample. In the proposed model, the inferred concept distribution \(\boldsymbol{\pi}\) reduces that ambiguity by steering prediction toward the concept-consistent explanation. The theorem below characterizes the Bayes-optimal denoisers with and without access to \(\boldsymbol{\pi}\) and quantifies the resulting risk gap \(R_{\mathrm{std}}(t) - R_{\mathrm{guided}}(t)\).

\begin{theorem}[From concepts to details in denoising]
\label{thm:weighted_gap}
Assume the decomposition \(\mathbf{x}_0 = \mathbf{c}(\boldsymbol{\pi}) + \boldsymbol{\delta}\), and suppose \(\boldsymbol{\delta} \mid \boldsymbol{\pi} \sim \mathcal{N}(\mathbf{0},\boldsymbol{\Sigma}_{\delta})\). Define \(\mathbf{G}_t = \sqrt{\bar{\alpha}_t}\boldsymbol{\Sigma}_{\delta}{(\bar{\alpha}_t\boldsymbol{\Sigma}_{\delta} + (1-\bar{\alpha}_t)\mathbf{I})}^{-1}\). Then the Bayes-optimal denoisers for predicting \(\mathbf{x}_0\) satisfy \(\mathbb{E}[\mathbf{x}_0 \mid \mathbf{x}_t, \boldsymbol{\pi}] = \mathbf{G}_t \mathbf{x}_t + (\mathbf{I}-\mathbf{G}_t)\mathbf{c}(\boldsymbol{\pi})\) and \(\mathbb{E}[\mathbf{x}_0 \mid \mathbf{x}_t] = \mathbf{G}_t \mathbf{x}_t + (\mathbf{I}-\mathbf{G}_t)\mathbb{E}[\mathbf{c}(\boldsymbol{\pi}) \mid \mathbf{x}_t]\). Let \(R_{\mathrm{guided}}(t) = \mathbb{E}[\|\mathbf{x}_0 - \mathbb{E}[\mathbf{x}_0 \mid \mathbf{x}_t,\boldsymbol{\pi}]\|^2]\) and \(R_{\mathrm{std}}(t) = \mathbb{E}[\|\mathbf{x}_0 - \mathbb{E}[\mathbf{x}_0 \mid \mathbf{x}_t]\|^2]\). Then
\[
R_{\mathrm{std}}(t) - R_{\mathrm{guided}}(t) = \mathbb{E}\!\left[\operatorname{tr}((\mathbf{I}-\mathbf{G}_t)\boldsymbol{\Sigma}_{c}(\mathbf{x}_t){(\mathbf{I}-\mathbf{G}_t)}^{\top})\right],
\]
where \(\boldsymbol{\Sigma}_{c}(\mathbf{x}_t) = \mathbb{E}[(\mathbf{c}(\boldsymbol{\pi})-\mathbb{E}[\mathbf{c}(\boldsymbol{\pi}) \mid \mathbf{x}_t]){(\mathbf{c}(\boldsymbol{\pi})-\mathbb{E}[\mathbf{c}(\boldsymbol{\pi}) \mid \mathbf{x}_t])}^{\top} \mid \mathbf{x}_t]\).
\end{theorem}
The proof is deferred to Appendix~\ref{app:theory_proofs}.

Under the homoskedastic-Gaussian residual assumption, the theorem characterizes the gain from concept guidance in terms of the posterior uncertainty of the aggregated center \(\mathbf{c}(\boldsymbol{\pi})\) that remains unresolved from \(\mathbf{x}_t\), weighted by \((\mathbf{I}-\mathbf{G}_t)\). At high noise levels, \(\mathbf{x}_t\) provides limited information about the residual detail \(\boldsymbol{\delta}\), so the inferred \(\boldsymbol{\pi}\) helps reduce ambiguity among multiple plausible clean explanations. As the noise decreases, \(\mathbf{x}_t\) becomes increasingly informative about instance-specific detail, and the Bayes-optimal predictor correspondingly places more weight on the observation. Thus, the analysis implies a coarse-to-fine denoising behavior in which concept-level information helps organize early predictions, while later steps refine instance-level details. Figure~\ref{fig:controlled-diffusion} provides a qualitative counterpart to this interpretation, showing that the proposed trajectories resolve coherent coarse structure earlier than the baseline and preserve it through later refinement. We empirically validate the risk gap in Appendix~\ref{app:risk_gap}, where the measured \(R_{\mathrm{std}}(t)-R_{\mathrm{guided}}(t)\) tracks the qualitative shape implied by Theorem~\ref{thm:weighted_gap}.

Taken together, these results establish that the denoising objective creates structural and statistical pressure for stable concept centers to emerge during learning. In the diffusion process, the aggregated center remains active in both the forward trajectory and the reverse posterior, organizing generation around concept-dependent paths. On top of those paths, Theorem~\ref{thm:weighted_gap} shows that Bayes-optimal denoising naturally transitions from concept-level recovery at high noise toward data-point-specific refinement at low noise. These two mechanisms jointly create training pressure favoring stable, semantically organized concept centers.

\newcommand{\controlleddiffusionrow}[2]{%
  \noindent
  \begin{minipage}[c]{0.105\linewidth}
    \raggedleft\scriptsize\textbf{#1}
  \end{minipage}\hfill
  \begin{minipage}[c]{0.875\linewidth}
    \includegraphics[width=\linewidth]{#2}
  \end{minipage}\par\vspace{0.02em}
}

\begin{figure}[!t]
  \centering
  \setlength{\abovecaptionskip}{4pt}
  \begin{minipage}[c]{0.105\linewidth}\strut\end{minipage}\hfill
  \begin{minipage}[c]{0.875\linewidth}
    \scriptsize
    \centering high noise / concept-level recovery \(\longrightarrow\) low noise / instance-level refinement\\[-0.48em]
    {\fontsize{5}{5}\selectfont
    \makebox[\linewidth][l]{\hspace{0.18em}\(t{=}999\)}%
    \hspace{-\linewidth}%
    \makebox[\linewidth][r]{\(t{=}500\)\hspace*{-0.18em}}}
  \end{minipage}
  \vspace{-0.12em}

  \controlleddiffusionrow{Baseline}{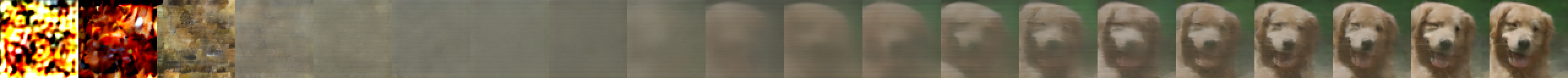}
  \controlleddiffusionrow{Proposed}{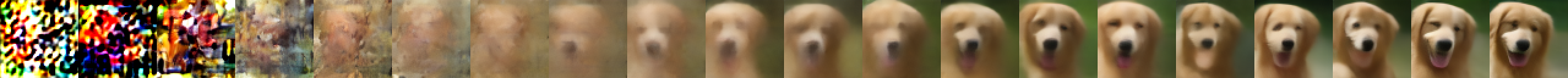}
  \vspace{0.04em}
  \controlleddiffusionrow{Baseline}{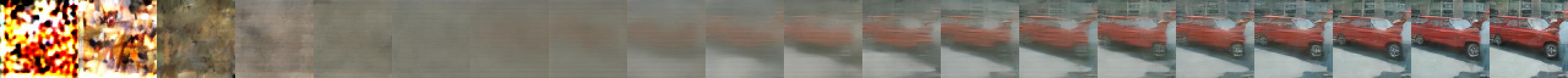}
  \controlleddiffusionrow{Proposed}{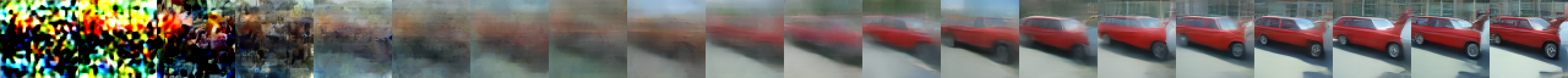}

  \caption{Matched reverse denoising trajectories for two examples. Each pair compares the baseline and the proposed model over the same reverse-time interval. Consistent with the coarse-to-fine interpretation of Theorem~\ref{thm:weighted_gap}, the proposed trajectories resolve coherent coarse structure earlier and then refine instance-specific details on top of it.}
  \label{fig:controlled-diffusion}
\end{figure}

\FloatBarrier
\section{Empirical Evaluation}

\newcommand{\conceptstripcell}[2]{%
  \begin{minipage}[t]{0.485\linewidth}
    \centering
    \includegraphics[width=\linewidth]{#1}\\[-0.35em]
    \parbox[t]{\linewidth}{\centering\scriptsize #2}
  \end{minipage}%
}

\newcommand{\conceptdatasetblock}[2]{%
  \noindent
  \begin{minipage}[c]{0.065\linewidth}
    \centering
    \rotatebox{90}{\scriptsize\textbf{#1}}
  \end{minipage}\hfill
  \begin{minipage}[c]{0.91\linewidth}
    #2
  \end{minipage}\par
}

\newcommand{\conceptmethodrow}[3]{%
  \noindent
  \makebox[0pt][r]{\raisebox{#1}{\rotatebox[origin=c]{90}{\scriptsize\textbf{#2}}}\hspace{0.75em}}%
  \begin{minipage}[c]{\linewidth}
    #3
  \end{minipage}\par
}

\newcommand{\caclabeledpair}[3]{%
  \begin{minipage}[t]{\linewidth}
    \centering
    \includegraphics[width=\linewidth]{#1}\\[0.1em]
    \includegraphics[width=\linewidth]{#2}\\[-0.35em]
    \parbox[t]{\linewidth}{\centering\scriptsize #3}
  \end{minipage}%
}

\newcommand{\caclabeledsingle}[2]{%
  \begin{minipage}[t]{\linewidth}
    \centering
    \includegraphics[width=0.98\linewidth]{#1}\\[-0.35em]
    \parbox[t]{\linewidth}{\centering\scriptsize #2}
  \end{minipage}%
}

\newcommand{\cacrowpair}[3]{%
  \begin{minipage}[t]{\linewidth}
    \begin{minipage}[t]{0.485\linewidth}
      \centering
      \includegraphics[width=\linewidth]{#1}
    \end{minipage}\hfill
    \begin{minipage}[t]{0.485\linewidth}
      \centering
      \includegraphics[width=\linewidth]{#2}
    \end{minipage}\\[-0.35em]
    \parbox[t]{\linewidth}{\centering\scriptsize #3}
  \end{minipage}%
}

\begin{wrapfigure}[16]{r}{0.34\linewidth}
  \vspace{-0.8\baselineskip}
  \centering
  \setlength{\abovecaptionskip}{2pt}
  \includegraphics[width=\linewidth]{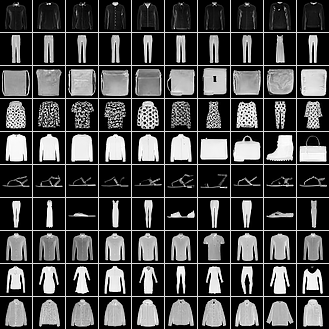}
  \caption{Uncurated generated samples from discovered \textsc{DCDM} concepts on FashionMNIST, organized by learned component with all components included.}
  \label{fig:fashionmnist-pixel-grid}
\end{wrapfigure}

We test whether the unsupervised components discovered by \textsc{DCDM} behave like meaningful visual concepts rather than arbitrary internal labels. Evaluation covers FashionMNIST~\citep{Fashion-MNIST}, CIFAR-10~\citep{cifar10}, Conceptual ImageNet\footnote{A curated ImageNet subset~\citep{imagenet} chosen to cover a balanced range of visual semantics with construction details in Appendix~\ref{app:conceptual-imagenet}.}, CelebA~\citep{liu2015faceattributes}, LSUN Bedroom, and LSUN Church~\citep{lsun}. The study first visualizes learned components qualitatively (Sections~\ref{sec:pixel-space-dcdm}--\ref{sec:concept-prototypes}), then quantifies concept validity through three diagnostics (Section~\ref{sec:concept-validity}), and finally evaluates source-generation agreement (Section~\ref{sec:sga}). Full experimental details are in Appendix~\ref{app:experimental_details}.

\vspace{0.5\baselineskip}
\subsection{Pixel-Space DCDM}
\label{sec:pixel-space-dcdm}

We begin in pixel space, applying \textsc{DCDM} to FashionMNIST and CIFAR-10. Figure~\ref{fig:fashionmnist-pixel-grid} shows uncurated FashionMNIST samples generated from each learned component. Components recover footwear, bags, outerwear, pants, and recurring texture patterns, among others. Similar component-wise coherence appears on CIFAR-10 (first row of Figure~\ref{fig:concept-strips}).

\subsection{Concept Prototypes Across Datasets}
\label{sec:concept-prototypes}

\begin{figure}[p]
  \centering
  \setlength{\parskip}{0pt}
  \setlength{\abovecaptionskip}{4pt}
  \footnotesize
  \conceptdatasetblock{CIFAR-10}{%
    \conceptmethodrow{0.45em}{DCDM}{%
      \conceptstripcell{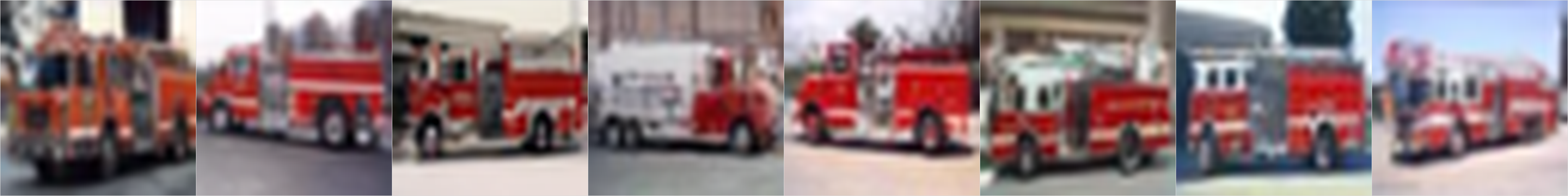}{Fire trucks}\hfill
      \conceptstripcell{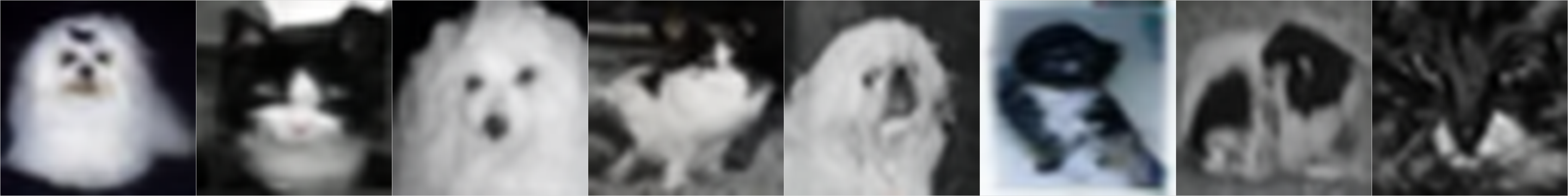}{Cats and dogs}
    }\vspace{0.35em}
    \conceptmethodrow{0.45em}{LDCD}{%
      \conceptstripcell{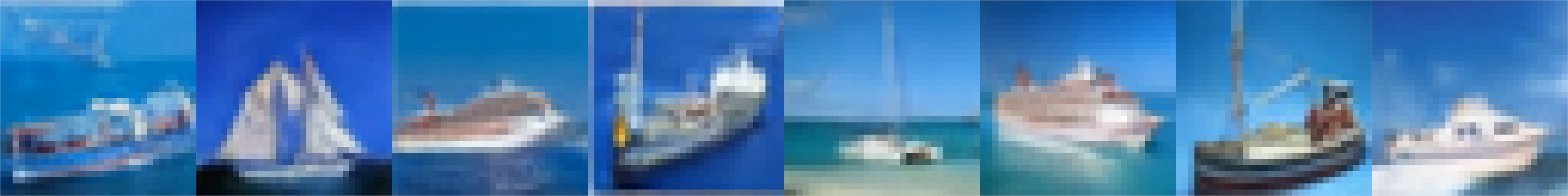}{Boats and ships}\hfill
      \conceptstripcell{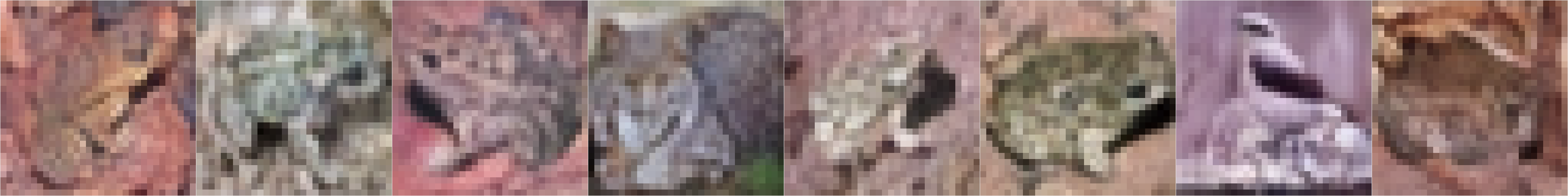}{Frogs}\par\vspace{0.35em}
      \conceptstripcell{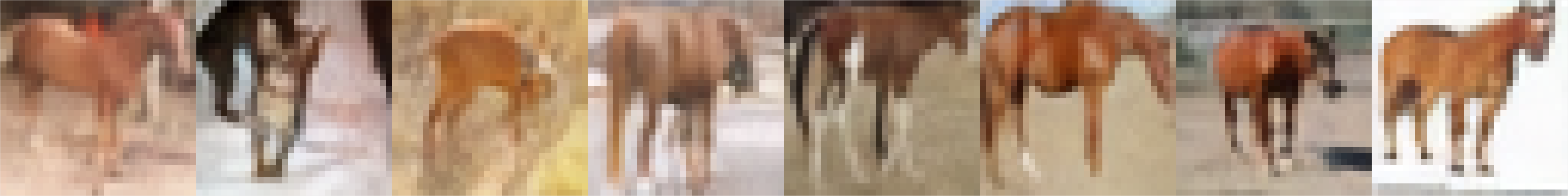}{Horses}\hfill
      \conceptstripcell{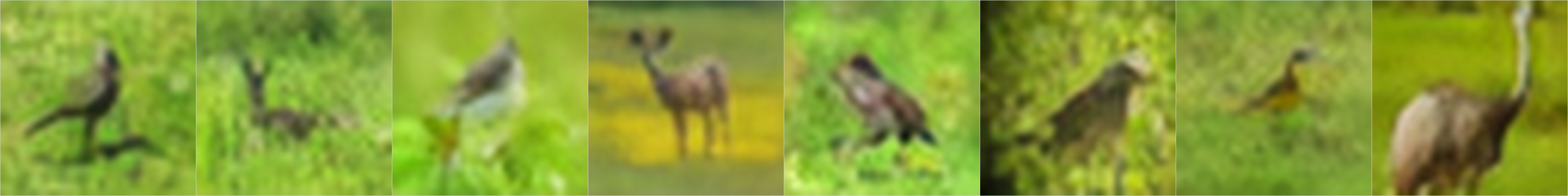}{Wildlife in greenery}\par\vspace{0.35em}
      \conceptstripcell{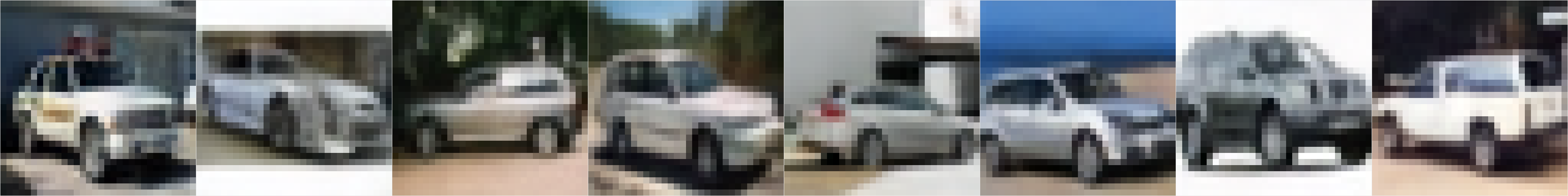}{White and gray cars}\hfill
      \conceptstripcell{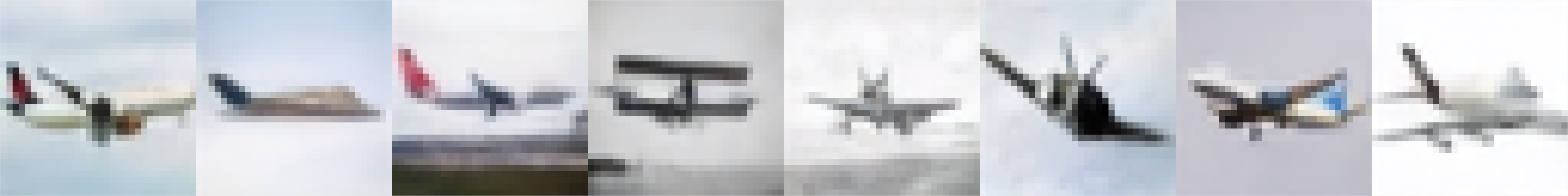}{Aircraft}
    }
  }

  \vspace{0.2em}
  \conceptdatasetblock{Conceptual ImageNet}{%
    \conceptstripcell{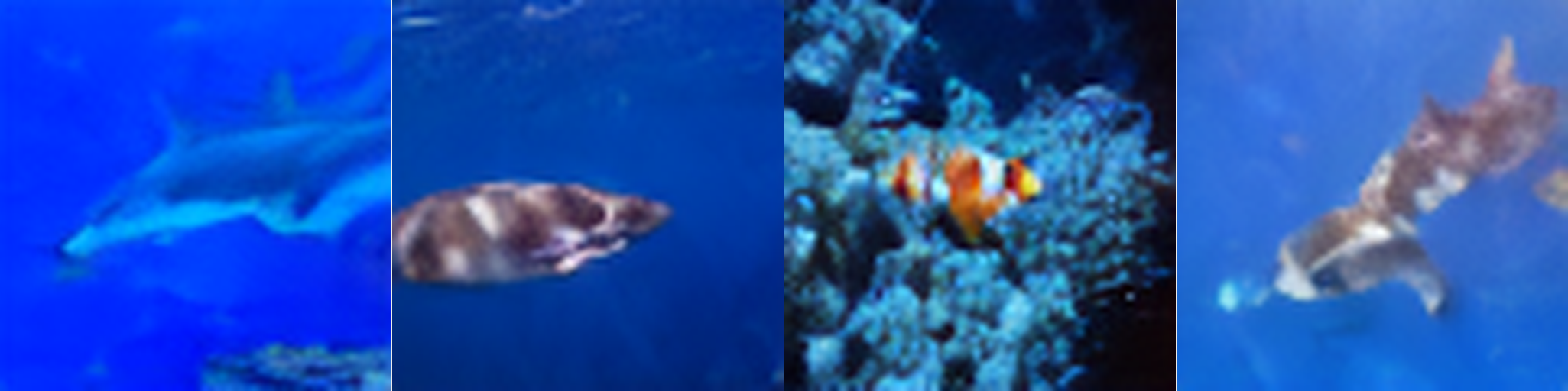}{Marine animals}\hfill
    \conceptstripcell{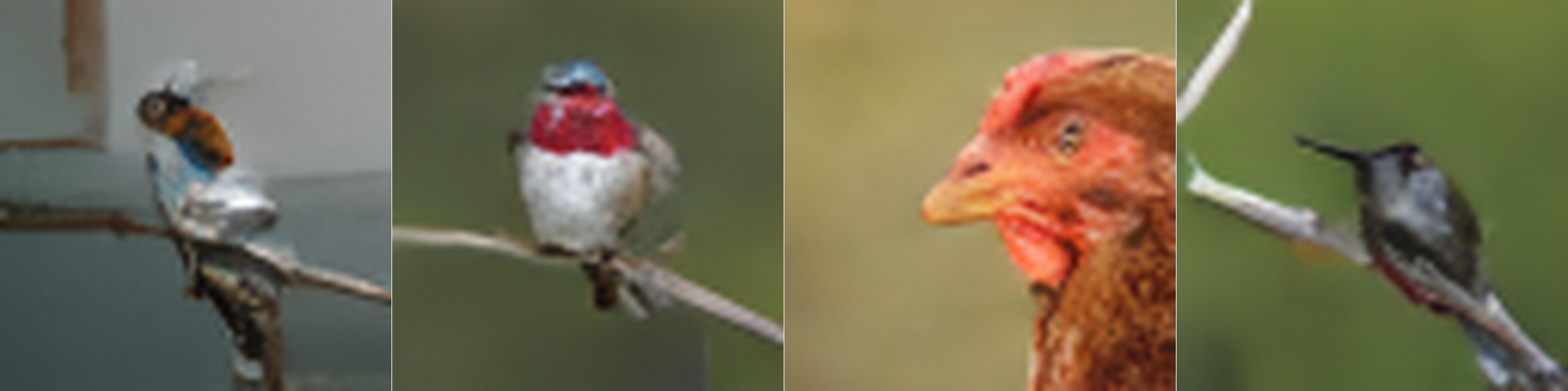}{Perched birds}\par\vspace{0.35em}
    \conceptstripcell{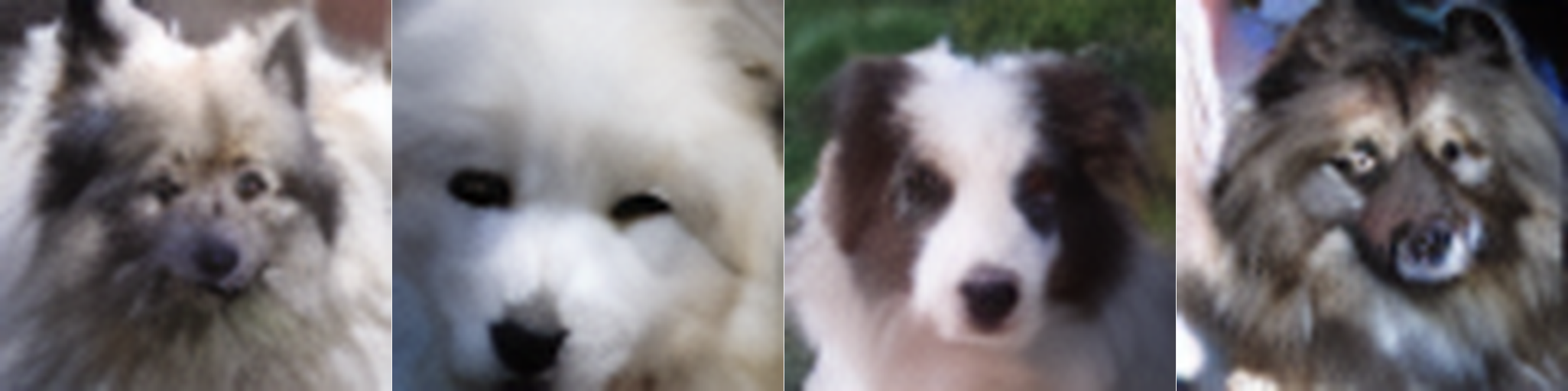}{Dog faces}\hfill
    \conceptstripcell{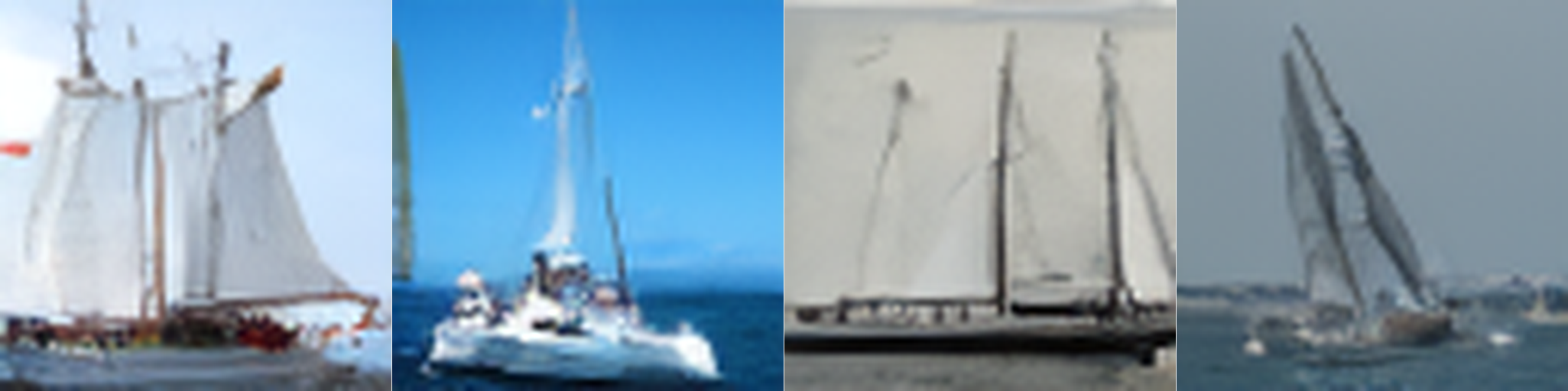}{Sailing boats}
  }

  \vspace{0.2em}
  \conceptdatasetblock{CelebA}{%
    \conceptstripcell{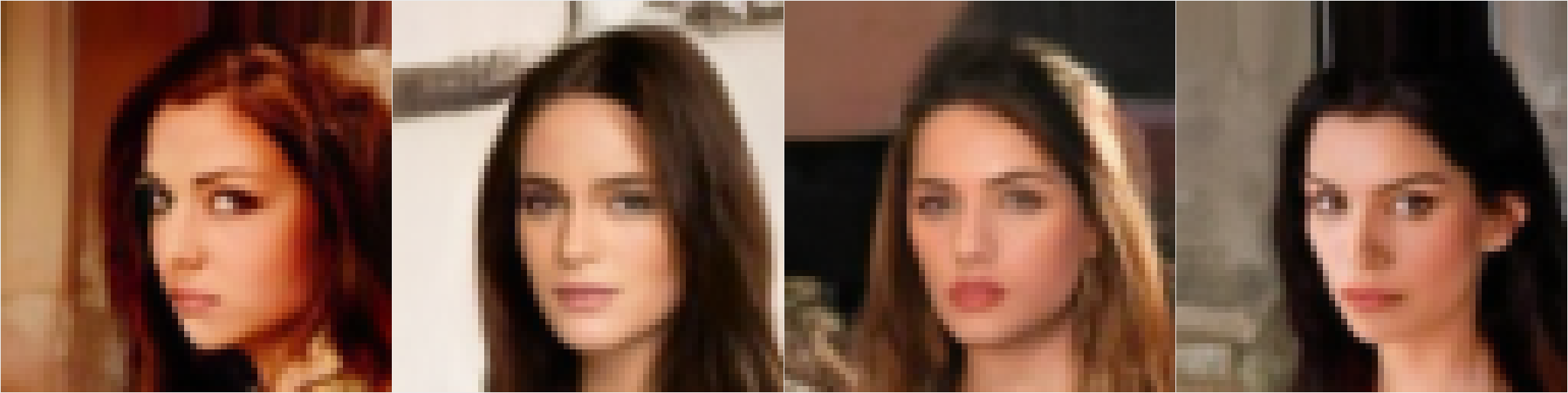}{Brunette portraits}\hfill
    \conceptstripcell{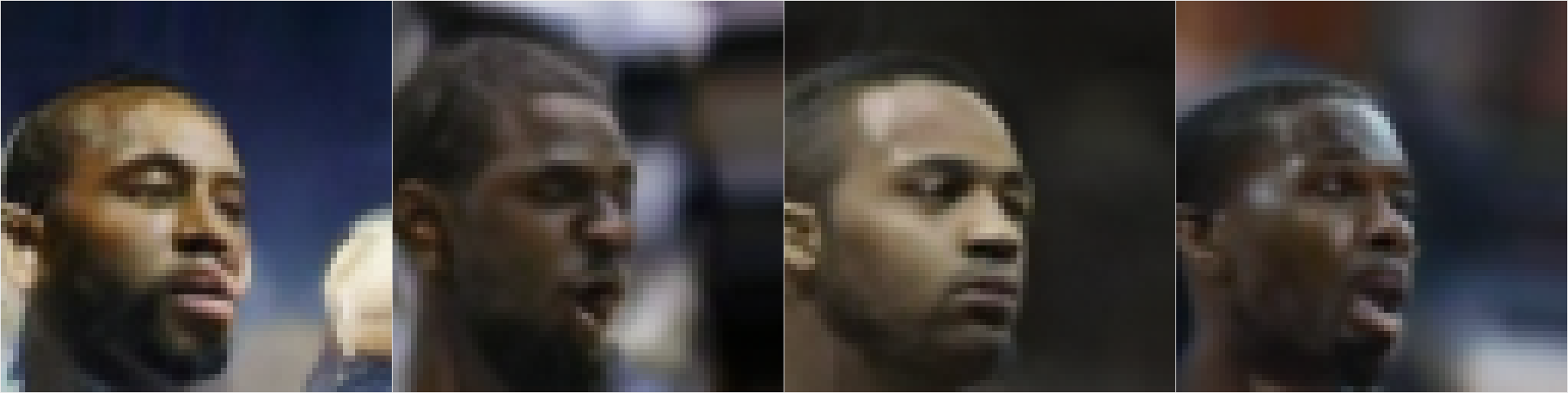}{Dark-skinned male side profiles}\par\vspace{0.35em}
    \conceptstripcell{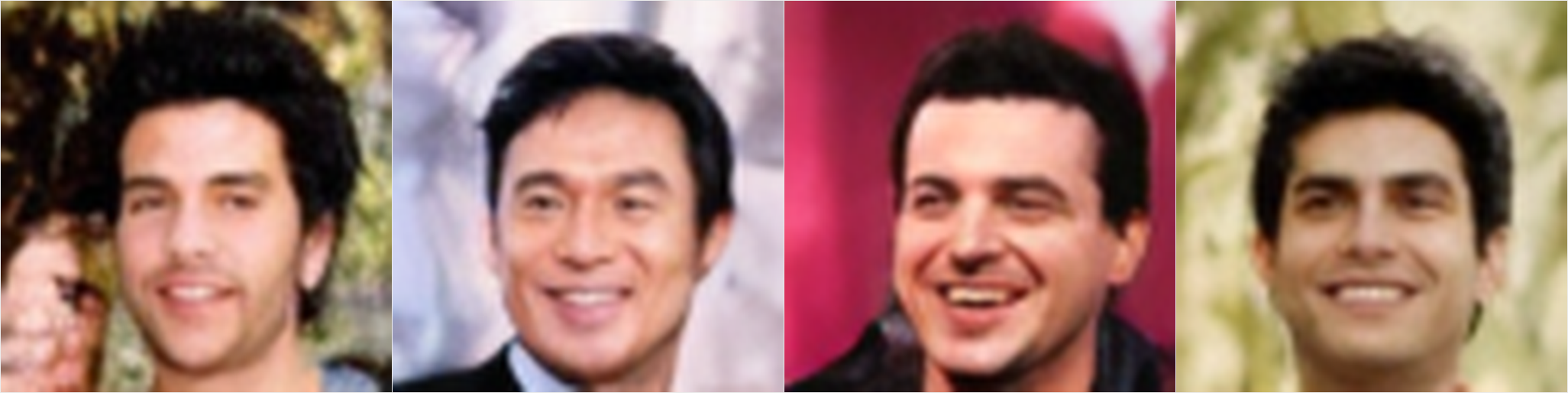}{Dark-haired male portraits}\hfill
    \conceptstripcell{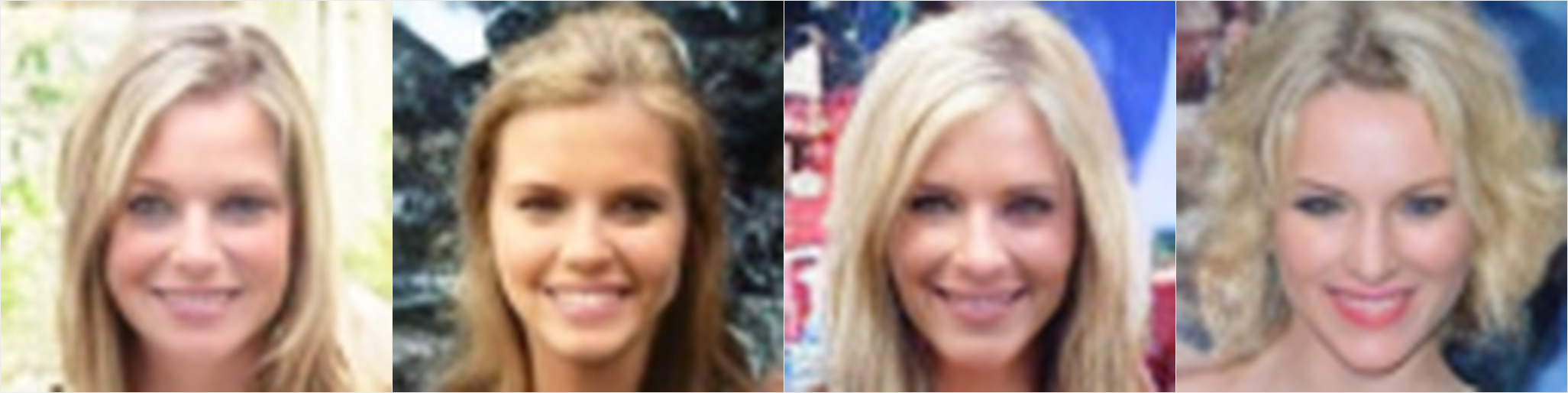}{Blonde portraits}
  }

  \vspace{0.2em}
  \conceptdatasetblock{LSUN Bedroom}{%
    \conceptstripcell{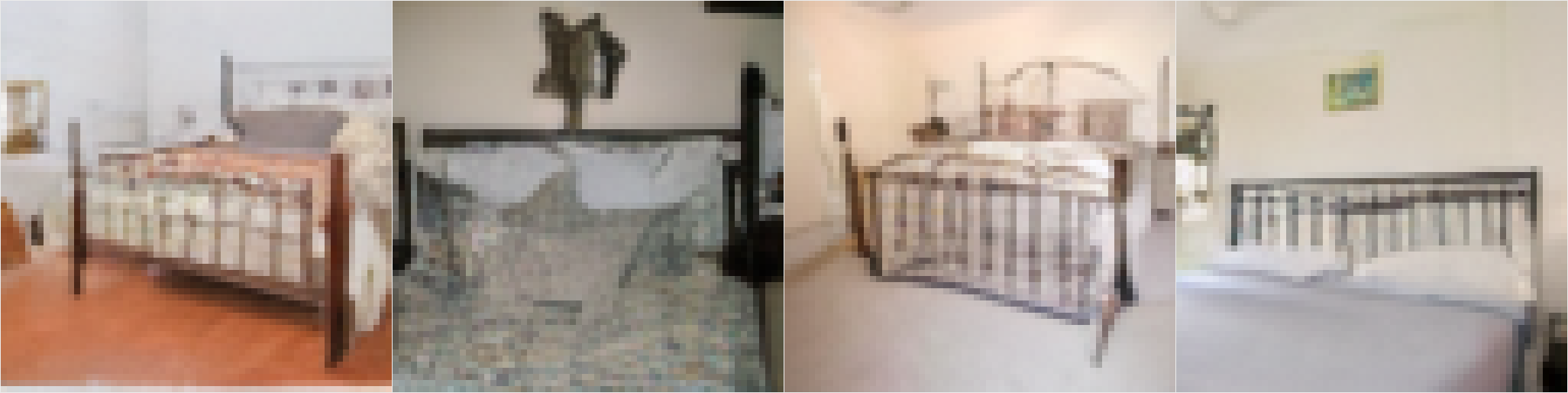}{Metal bedframes}\hfill
    \conceptstripcell{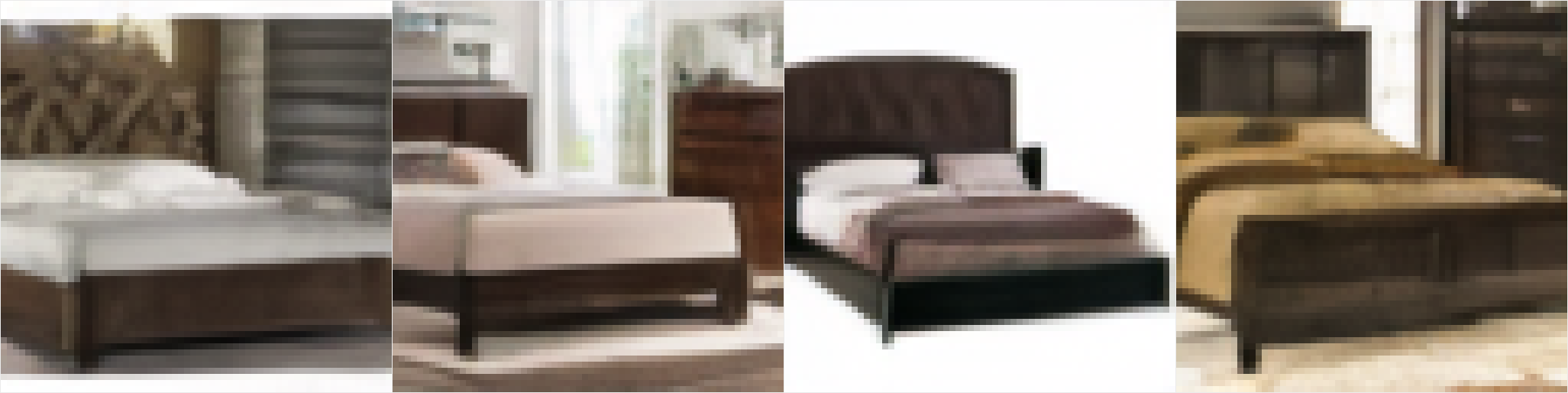}{Dark wood beds}\par\vspace{0.35em}
    \conceptstripcell{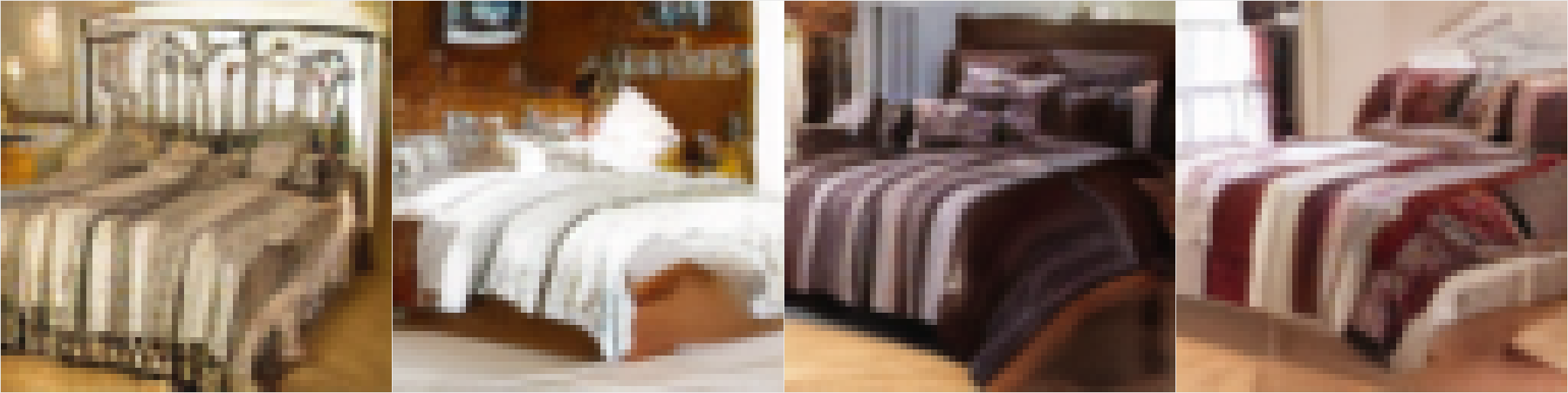}{Striped bedding}\hfill
    \conceptstripcell{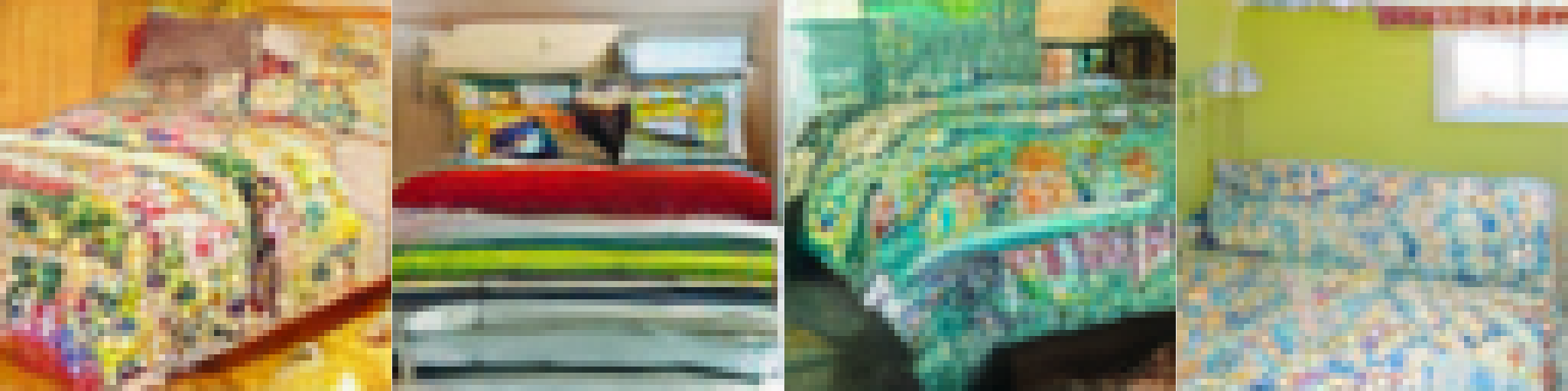}{Colorful bedding}
  }

  \vspace{0.2em}
  \conceptdatasetblock{LSUN Church}{%
    \conceptstripcell{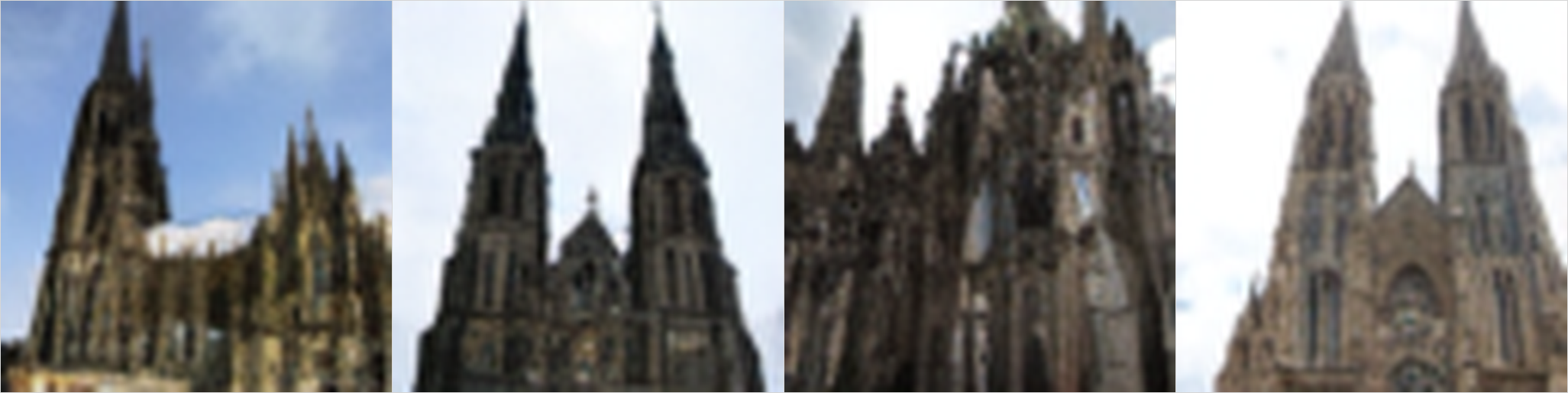}{Dark Gothic facades}\hfill
    \conceptstripcell{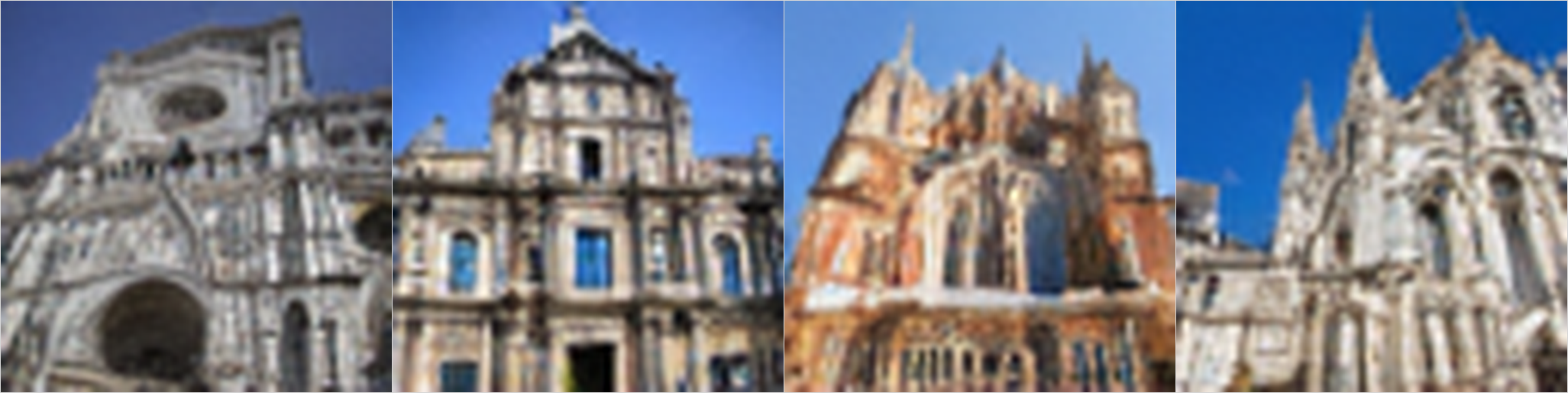}{Ornate cathedral facades}\par\vspace{0.35em}
    \conceptstripcell{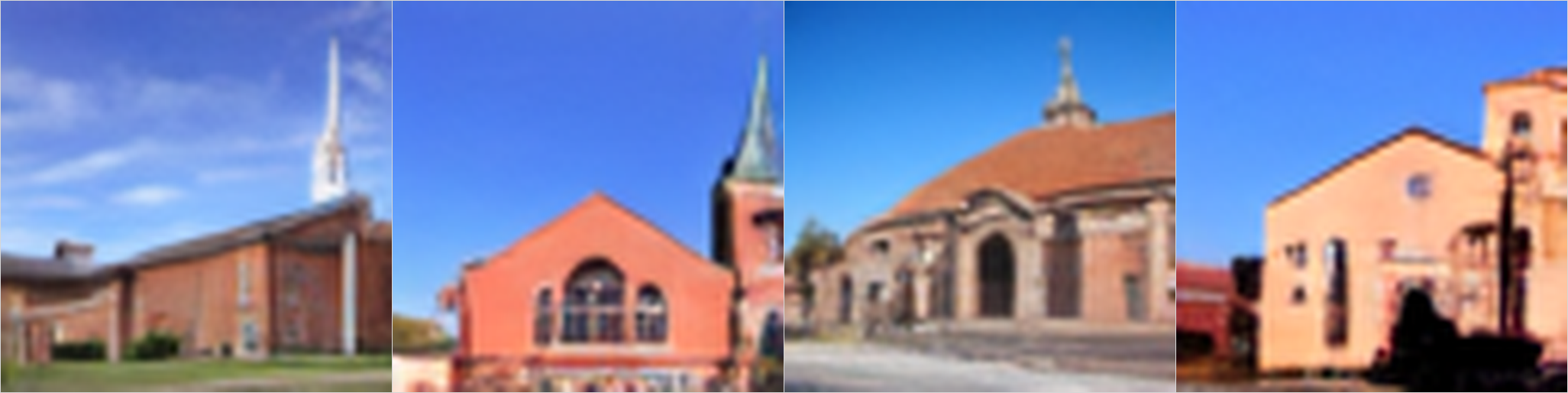}{Red brick churches}\hfill
    \conceptstripcell{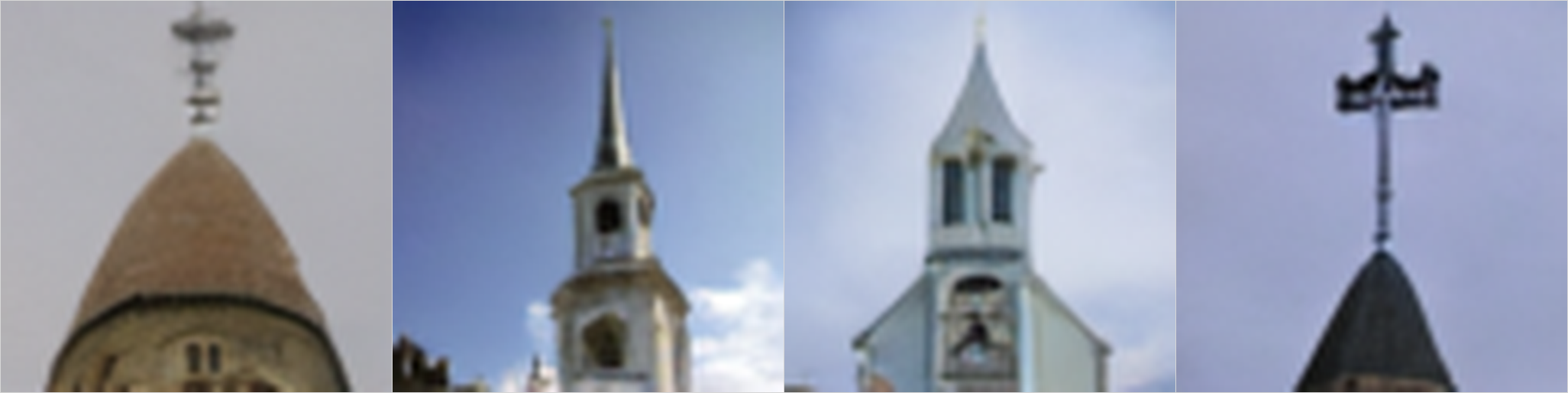}{Steeples and crosses}
  }

  \caption{Generated prototypes associated with learned concept components across datasets. Text below each strip gives a post hoc semantic interpretation. The CIFAR-10 top row uses pixel-space \textsc{DCDM}, while the remaining rows use the latent-space formulation. Components are learned without labels, attribute annotations, text captions, or pretrained text-image priors.}
  \label{fig:concept-strips}
\end{figure}

For the remaining experiments, we use the latent formulation for computational efficiency. Figure~\ref{fig:concept-strips} provides a qualitative overview of the learned concepts across datasets.

For each learned component, we generate samples from concept distributions with high corresponding posterior responsibility. The learned components consistently capture coherent visual concepts, with complete component-wise visualizations in Appendix~\ref{app:global_concept_visualizations}. Generation quality, measured with concept distributions sampled from the empirical aggregated posterior, favors \textsc{DCDM} on every dataset except CelebA, where the baseline retains a small advantage. Full results and sampling details appear in Table~\ref{tab:generation-metrics} and Appendix~\ref{app:generation-metrics}.

\subsection{Discovered Concept Validity}
\label{sec:concept-validity}

A discovered concept should have a targeted effect under intervention, collect samples into coherent semantic neighborhoods, and be predictable from independent visual features. Throughout these diagnostics, \(f_{\text{emb}}\) denotes a normalized frozen image encoder, and \(\widehat{\boldsymbol{\pi}}_i=\mathbb{E}_{q_\phi(\boldsymbol{\pi}\mid\mathbf{x}_{0,i})}[\boldsymbol{\pi}]\) denotes the inferred posterior mean for \(\mathbf{x}_{0,i}\). When its argument is a concept distribution, \(f_{\text{emb}}\) abbreviates the embedding of a generated sample using that distribution.

\paragraph{Concept ablation change.}
\label{sec:cac}

\begin{wrapfigure}[22]{R}{0.30\textwidth}
  \vspace{-1.0\baselineskip}
  \centering
  \setlength{\parskip}{0pt}
  \setlength{\abovecaptionskip}{4pt}
  \makebox[\linewidth][l]{%
  \begin{minipage}{\linewidth}%
    \footnotesize
    \centering
    \scriptsize\noindent
    \sbox0{\scriptsize$\boldsymbol{\pi}$}%
    \sbox1{\scriptsize$\boldsymbol{\pi}^{\setminus k}$}%
    \makebox[\linewidth][l]{%
      \rlap{\hspace*{0.092\linewidth}\makebox[0pt][c]{$\boldsymbol{\pi}$}}%
      \rlap{\hspace*{\dimexpr 0.092\linewidth + 0.5\wd0 + 10pt\relax}%
            $\xrightarrow{\hspace{\dimexpr 0.65\linewidth - 0.092\linewidth - 0.5\wd0 - 0.5\wd1 - 20pt\relax}}$%
      }%
      \rlap{\hspace*{0.65\linewidth}\makebox[0pt][c]{$\boldsymbol{\pi}^{\setminus k}$}}%
      \rlap{\hspace*{0.92\linewidth}\makebox[0pt][c]{$\boldsymbol{\pi}^{\setminus k'}$}}%
    }%
    \par\footnotesize
    \vspace{0.2em}
    \caclabeledpair{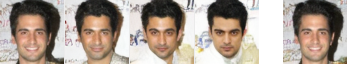}{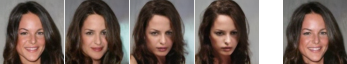}{Smile}
    \par\vspace{0.15em}
    \caclabeledpair{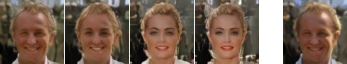}{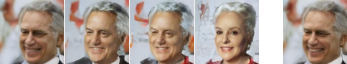}{Gender}
    \par\vspace{0.3em}
    \caclabeledpair{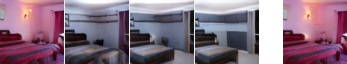}{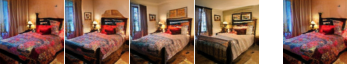}{Vibrant bedrooms}
    \par\vspace{0.15em}
    \caclabeledpair{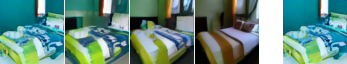}{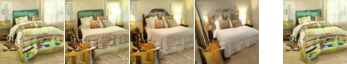}{Colorful bedding}
  \end{minipage}%
  }
  \caption{CAC sweeps with controls at right.}
  \label{fig:cac-decay}
\end{wrapfigure}
For a learned component to be meaningful, changing its mass should have a targeted effect on generation. \emph{Concept ablation change} (CAC) tests this criterion by ablating one component from an inferred concept distribution $\boldsymbol{\pi}$. A content-bearing component should produce a larger semantic shift than a control edit that removes a low-mass non-target component.

For $\boldsymbol{\pi}\in\Delta^{K-1}$, let $\boldsymbol{\pi}^{\setminus k}$ denote $\boldsymbol{\pi}$ with $\pi_k$ replaced by zero and the remaining mass renormalized onto the simplex. For a target concept $k$ and a low-mass non-target concept $k'$ chosen as a control, we measure $\Delta_{\text{tgt}}=\|f_{\text{emb}}(\boldsymbol{\pi})-f_{\text{emb}}(\boldsymbol{\pi}^{\setminus k})\|_2$ and define $\Delta_{\text{ctrl}}$ analogously by replacing $k$ with $k'$. The CAC lift, $\Delta_{\text{tgt}}-\Delta_{\text{ctrl}}$, isolates concept-specific semantic change from generic sensitivity to perturbing $\boldsymbol{\pi}$.

Figure~\ref{fig:cac-decay} shows that targeted ablation smoothly removes a specific visual attribute, while the control panel leaves the image largely unchanged, indicating the effect is semantic rather than generic. The CAC columns of Table~\ref{tab:cac-sga} confirm the effect quantitatively. CAC lift is positive on every dataset, ranging from 0.72 to 1.21, and remains positive under a stricter control that ablates the second-highest-mass non-target component (Appendix~\ref{app:cac-extended}). The learned components are therefore interventionally meaningful and correspond to identifiable visual regularities in generated images.

\vspace{0.25\baselineskip}
\paragraph{Concept coherence and predictability.}
\label{sec:concept-coherence-predictability}

We use two complementary tests to evaluate whether the discovered concepts correspond to visual structure. Neighborhood Coherence (NC) is a chance-normalized metric measuring whether samples generated under the same concept are close in an independent embedding space, with NC = 0 corresponding to chance and NC = 1 to perfect alignment. Linear probe predictability measures whether independent image features can predict \(\widehat{\boldsymbol{\pi}}_i\). Across encoder choices and datasets, NC is positive on every dataset, ranging from \(0.186 \pm 0.009\) to \(0.387 \pm 0.012\), and probe \(R^2\) ranges from \(0.437 \pm 0.003\) to \(0.741 \pm 0.001\) (Appendix~\ref{app:npc-probe-extended}). Together, these results indicate that \textsc{DCDM} concepts capture semantically related visual structure and track visual content rather than internal labels.

We further evaluate whether the inferred concept distributions capture CelebA's annotated visual attributes, following InfoDiffusion's evaluation protocol~\citep{infodiff}. Attribute annotations are used only for evaluation. As shown in Table~\ref{tab:infodiffusion-comparison}, \textsc{DCDM} scores higher than both published InfoDiffusion configurations on all three reported metrics, providing complementary evidence that the inferred concept distributions capture annotated visual attributes on CelebA.

\begin{table}[ht]
  \centering
  \caption{CelebA representation evaluation following InfoDiffusion's released protocol. InfoDiffusion results are taken from \citet{infodiff}. \textsc{DCDM} values are means $\pm$ standard deviations across five evaluation folds using one checkpoint.}
  \label{tab:infodiffusion-comparison}
  \footnotesize
  \setlength{\tabcolsep}{4pt}
  \begin{tabular}{l c c c c}
    \toprule
    Method & Latent dim. & TAD $\uparrow$ & Captured attrs. $\uparrow$ & Macro AUROC $\uparrow$ \\
    \midrule
    InfoDiffusion ($\lambda=0.01$) & 32 & $0.299 \pm 0.006$ & $3.0 \pm 0.0$ & $0.836 \pm 0.002$ \\
    InfoDiffusion ($\lambda=0.1$) & 32 & $0.192 \pm 0.004$ & $2.8 \pm 0.4$ & $0.848 \pm 0.001$ \\
    \textbf{DCDM} & 24 & $\mathbf{0.595 \pm 0.033}$ & $\mathbf{8.6 \pm 0.5}$ & $\mathbf{0.858 \pm 0.001}$ \\
    \bottomrule
  \end{tabular}
\end{table}

\subsection{Source-Generation Agreement}
\label{sec:sga}

Source-generation agreement (SGA) measures whether a sample generated from the inferred concept distribution remains semantically close to the source image. Given a real image $\mathbf{x}_{0,i}$, we use \(\widehat{\boldsymbol{\pi}}_i\) to generate a sample $\mathbf{x}'_{0,i}$ and measure \(S_{\text{match},i}=\cos(f_{\text{emb}}(\mathbf{x}_{0,i}),f_{\text{emb}}(\mathbf{x}'_{0,i}))\). We define \(S_{\text{mis},i}\) analogously by replacing the generated sample with \(\mathbf{x}'_{0,j}\) from a mismatched source \(j\neq i\). The SGA lift, \(S_{\text{match},i}-S_{\text{mis},i}\), is computed per source image and averaged over the dataset.

\begin{table}[h]
  \centering
  \caption{CAC and SGA metrics.}
  \label{tab:cac-sga}
  \scriptsize
  \setlength{\tabcolsep}{2.6pt}
  \resizebox{\linewidth}{!}{%
  \begin{tabular}{l ccc ccc}
    \toprule
    & \multicolumn{3}{c}{CAC} & \multicolumn{3}{c}{SGA} \\
    \cmidrule(lr){2-4}\cmidrule(lr){5-7}
    Dataset
      & $\Delta_{\text{tgt}}\,\uparrow$
      & $\Delta_{\text{ctrl}}\,\downarrow$
      & lift $\uparrow$
      & $S_{\text{match}}\,\uparrow$
      & $S_{\text{mis}}\,\downarrow$
      & lift $\uparrow$ \\
    \midrule
    CIFAR-10      & $1.283 \pm 0.004$ & $0.069 \pm 0.004$ & $1.214 \pm 0.007$ & $0.759 \pm 0.001$ & $0.094 \pm 0.000$ & $0.665 \pm 0.001$ \\
    C-ImageNet    & $1.250 \pm 0.003$ & $0.356 \pm 0.009$ & $0.893 \pm 0.010$ & $0.242 \pm 0.000$ & $0.031 \pm 0.000$ & $0.211 \pm 0.000$ \\
    CelebA        & $0.990 \pm 0.010$ & $0.162 \pm 0.001$ & $0.828 \pm 0.010$ & $0.648 \pm 0.000$ & $0.335 \pm 0.000$ & $0.313 \pm 0.000$ \\
    LSUN Bedroom  & $1.017 \pm 0.018$ & $0.297 \pm 0.004$ & $0.720 \pm 0.022$ & $0.481 \pm 0.001$ & $0.314 \pm 0.002$ & $0.167 \pm 0.002$ \\
    LSUN Church   & $1.189 \pm 0.008$ & $0.264 \pm 0.004$ & $0.925 \pm 0.007$ & $0.360 \pm 0.001$ & $0.098 \pm 0.000$ & $0.262 \pm 0.001$ \\
    \bottomrule
  \end{tabular}%
  }
\end{table}

The SGA columns of Table~\ref{tab:cac-sga} show positive lifts on every dataset, ranging from 0.17 to 0.67, well above the reported \(2\sigma\) variation. Appendix~\ref{app:sga-extended} reports qualitative visualizations and fuller metrics across encoder choices that exhibit the same pattern. The positive lift shows that the inferred concept distribution carries source-image semantics that shape generation.

Additional ablations and auxiliary diagnostics are reported in Appendix~\ref{app:additional_experiments}. Ablating the number of learned components \(K\) shows that \textsc{DCDM} remains robust in centering generation around coherent discovered concepts (Table~\ref{tab:concept-capacity-ablation}). As concept capacity increases, \textsc{DCDM} captures more source-image-specific semantic detail, while excessive capacity can lead to overlapping semantic roles across different components. \(K\) controls the capacity of the shared concept dictionary and need not match the number of semantic classes. Our single-group CIFAR-10 sweep suggests a practical heuristic of choosing the smallest \(K\) at which CAC and SGA have largely plateaued while neighborhood coherence remains strong. We also compare against a foundation-model-distilled variant of \textsc{DCDM} in Appendix~\ref{app:concept-distillation}, which is closer in spirit to prior concept-discovery methods that rely on pretrained priors. Unsupervised \textsc{DCDM} matches the distilled variant on the interventional metrics (CAC, SGA), indicating that external semantic supervision is not required for the learned components to control generation. Distillation primarily improves geometric alignment between the concept space and external semantic representations (NC, probe \(R^2\)).

\FloatBarrier
\section{Discussion and Limitations}
\label{sec:discussion-limitations}

\textsc{DCDM} suggests that a plain data log-likelihood objective can make learned visual structure explicit. The learned components not only enable coherent sample generation but also produce, for each sample, an inferred concept distribution whose components can be perturbed to test what each contributes. Because our goal is fully unsupervised concept discovery, we evaluate the discovered components through complementary desiderata including targeted changes when component mass is perturbed, coherence and predictability, and source-generation agreement. These diagnostics test whether components act as reusable visual concepts during generation, rather than only whether post hoc labels can be assigned to samples. By design, \textsc{DCDM} adds little computational overhead over standard diffusion. The concept posterior is estimated by Monte Carlo during training, and the reverse denoiser stays architecturally close to a plain diffusion network, so the only meaningful added cost is the concept encoder itself.

A current limitation is that the number of components fixes the granularity of the discovered concept space. Across moderate capacity changes, the learned components remain coherent and interpretable, while excessive capacity can fragment related structure or assign overlapping semantic roles to multiple components. A natural direction is adaptive concept growth and merging, in the spirit of Chinese restaurant processes and rational models of categorization~\citep{anderson1991rational}. The inferred concept distributions in \textsc{DCDM} may provide indirect signals for such a method. Diverse samples assigned nearly identical concept distributions suggest that the current components are too coarse and warrant adding new ones, while components with similar activation patterns across data are candidates for merging. A complementary direction is hierarchical concepts that vary along the diffusion path. As Theorem~\ref{thm:weighted_gap} shows denoising progresses from concept-level recovery at high noise to instance-specific refinement at low noise, coarser concepts could organize early timesteps while finer ones shape later refinement, extending \textsc{DCDM} from a flat concept space to a hierarchical one.

If creation is to serve as evidence of understanding, \textsc{DCDM} shows that generative models are capable of not only creating realistic samples but also exposing the reusable structure behind creation in forms humans can inspect and test.

\FloatBarrier

\renewcommand{\acksection}{\section*{Acknowledgments}}
\begin{ack}
This work was supported in part by the Office of Naval Research (ONR) under award N000142612461.
\end{ack}

\bibliographystyle{plainnat}
\bibliography{nips2026}

\appendix

\clearpage

\startcontents[appendix]
\section*{Appendix Contents}
\printcontents[appendix]{}{1}[2]{}

\clearpage

\section{Related Work}

\paragraph{Concept Learning.}
Pioneering work on concept learning defines concepts as Boolean rules \citep{angluin1988queries, tom_ml}, often based on associations with attributes or other concepts.\ \citet{alcove} introduce ALCOVE, a connectionist model that uses attention over stored exemplars to perform categorization, while \citet{anderson1991rational} model concept learning as Bayesian inference over a mixture of Gaussians, where each component represents a concept defined over observed features.

i 

While these approaches demonstrate the benefits of structuring models around interpretable concepts, they typically assume concepts are provided, weakly supervised, or derived from pretrained representations. Such assumptions raise a fundamental question of how concepts can be obtained directly from data in a scalable and unsupervised manner, which is the focus of our work.

\paragraph{Concept Discovery in Generative Models.}
Recent work extracts or composes concepts within generative models through additive energy-based decomposition \citep{comet}, product-of-experts compositional modeling \citep{du2024compositionalgenerativemodelingsingle}, score aggregation across separate denoisers \citep{decomp}, and discovery via pretrained text-to-image models \citep{liu2023unsupervised, NoiseCLR}. A complementary line learns structured latents directly from diffusion models, including semantic encoders that condition the reverse process \citep{diffae}, information-theoretic extensions with flexible priors \citep{infodiff}, and post-hoc score decomposition into per-factor sub-fields \citep{disdiff}.

\paragraph{Mixture-Based Generative Models.}
Mixture-based latent variable models compose multiple components to capture multimodal data, from Gaussian mixture VAEs \citep{vae_clustering, gumbel, curl, infinitevae} to disentanglement-oriented variants \citep{betavae, factorvae}. In diffusion models, related work modifies reverse transitions for component recovery \citep{guo2023gaussianmixturesolversdiffusion, shah2023learningmixturesgaussiansusing, gatmiry2025learningmixturesgaussiansusing}, introduces structured Gaussian priors \citep{Zach_2023_Explicit_Diffusion}, analyzes implicit clustering \citep{wang2024diffusionmodelslearnlowdimensional}, jointly learns a mixture prior \citep{blessing2025endtoend_gaussian_prior}, or shifts the forward kernel toward a structured non-zero target such as a per-sample VAE reconstruction \citep{diffusevae}, a data-dependent prior from observed conditioning \citep{PriorGrad}, or the output of a pre-trained mean estimator for supervised conditional density modeling \citep{card}.

Our formulation makes concept structure intrinsic to the generative dynamics. Like the kernel-shifting models above, we center the forward kernel on a structured non-zero target. Unlike those models, the target is a Dirichlet-weighted aggregation of \emph{latent} concept centers learned jointly with the diffusion model, rather than a target derived from observed conditioning or a pretrained estimator. The per-sample mixture is inferred via amortized variational inference, and the entire model is trained end-to-end under a single denoising ELBO. Each concept is realized as a learned anchor in data space, with weights on the Dirichlet simplex. Concept discovery emerges from learning to generate, rather than from an auxiliary objective, post-hoc decomposition, reverse-process conditioning, or external supervision. Methods that discover concepts on top of pretrained text-to-image diffusion models~\citep{NoiseCLR, liu2023unsupervised, disdiff} inherit the text-image supervision used to train those models and operate in an easier problem setting.

\section{Derivations for the Dirichlet Concept Diffusion Model}
\label{app:dcdm_derivations}

Throughout, we fix a data point $\mathbf{x}_0$ and a concept distribution
$\boldsymbol{\pi}$. To simplify notation, we write
$\mathbf{m} := \mathbf{c}(\boldsymbol{\pi}) = \sum_{k=1}^K \pi_k \mathbf{c}_k$.
Recall that $\alpha_t = 1-\beta_t$ and
$\bar{\alpha}_t = \prod_{s=1}^t \alpha_s$, with $\bar{\alpha}_0=1$.

\subsection{Closed-form marginal of the forward process}
\label{app:forward_marginal}

The forward transition in DCDM is
\begin{equation*}
    q_\phi(\mathbf{x}_t \mid \mathbf{x}_{t-1}, \boldsymbol{\pi})
    =
    \mathcal{N}
    \left(
        \mathbf{x}_t
        \mid
        \sqrt{\alpha_t}\mathbf{x}_{t-1}
        + \eta_t \mathbf{m},
        \beta_t \mathbf{I}
    \right).
\end{equation*}
Equivalently, we may write
\(\mathbf{x}_t
=
\sqrt{\alpha_t}\mathbf{x}_{t-1}
+ \eta_t \mathbf{m}
+ \sqrt{\beta_t}\boldsymbol{\epsilon}_t\),
where \(\boldsymbol{\epsilon}_t \sim \mathcal{N}(\mathbf{0},\mathbf{I})\).
For general coefficients \(\eta_1,\dots,\eta_T\), unrolling the recursion gives
\(\mathbb{E}[\mathbf{x}_t \mid \mathbf{x}_0,\boldsymbol{\pi}]
=
\sqrt{\bar{\alpha}_t}\mathbf{x}_0 + c_t \mathbf{m}\),
where

\begin{equation*}
    c_t =
\sum_{s=1}^t \eta_s \prod_{r=s+1}^t \sqrt{\alpha_r}
=
\sum_{s=1}^t \eta_s \sqrt{\frac{\bar{\alpha}_t}{\bar{\alpha}_s}}
\end{equation*}

Thus, for arbitrary \(\eta_t\), the coefficient of \(\mathbf{m}\) is an accumulated weighted sum. We choose \(\eta_t = 1-\sqrt{\alpha_t}\). Under this choice, the expression for \(c_t\) becomes a telescoping sum:
\begin{align*}
    c_t
    &=
    \sum_{s=1}^t
    \left(1-\sqrt{\alpha_s}\right)
    \sqrt{\frac{\bar{\alpha}_t}{\bar{\alpha}_s}}
    \nonumber \\
    &=
    \sum_{s=1}^t
    \left(
        \sqrt{\frac{\bar{\alpha}_t}{\bar{\alpha}_s}}
        -
        \sqrt{\frac{\bar{\alpha}_t}{\bar{\alpha}_{s-1}}}
    \right)
    \nonumber \\
    &=
    1-\sqrt{\bar{\alpha}_t}.
\end{align*}
Therefore
\(\mathbb{E}[\mathbf{x}_t \mid \mathbf{x}_0,\boldsymbol{\pi}]
=
\sqrt{\bar{\alpha}_t}\mathbf{x}_0
+
\left(1-\sqrt{\bar{\alpha}_t}\right)\mathbf{m}\).

It remains to compute the variance. Because the additional term \(\eta_t \mathbf{m}\) is deterministic given \(\boldsymbol{\pi}\), it affects only the mean, so the conditional variance follows the standard DDPM recursion. Writing \(\mathrm{Var}(\mathbf{x}_t \mid \mathbf{x}_0,\boldsymbol{\pi}) = v_t \mathbf{I}\), we have \(v_t = \alpha_t v_{t-1} + \beta_t\) with \(v_0 = 0\), and therefore \(v_t = 1-\bar{\alpha}_t\).
Hence,
\begin{equation}
\label{eq:app_forward_marginal}
    q_\phi(\mathbf{x}_t \mid \mathbf{x}_0,\boldsymbol{\pi})
    =
    \mathcal{N}
    \left(
        \mathbf{x}_t
        \mid
        \sqrt{\bar{\alpha}_t}\mathbf{x}_0
        +
        \left(1-\sqrt{\bar{\alpha}_t}\right)\mathbf{m},
        \left(1-\bar{\alpha}_t\right)\mathbf{I}
    \right).
\end{equation}

\subsection{Derivation of the reverse posterior}
\label{app:reverse_posterior_derivation}

We now derive the closed-form posterior
\(q_\phi(\mathbf{x}_{t-1} \mid \mathbf{x}_t,\mathbf{x}_0,\boldsymbol{\pi})\).
From Eq.~\eqref{eq:app_forward_marginal},
\begin{equation*}
    q_\phi(\mathbf{x}_{t-1}\mid \mathbf{x}_0,\boldsymbol{\pi})
    =
    \mathcal{N}
    \left(
        \mathbf{x}_{t-1}
        \mid
        \boldsymbol{\mu}^{\mathrm{fwd}}_{t-1},
        (1-\bar{\alpha}_{t-1}) \mathbf{I}
    \right),
\end{equation*}
where
\(\boldsymbol{\mu}^{\mathrm{fwd}}_{t-1}
=
\sqrt{\bar{\alpha}_{t-1}}\mathbf{x}_0
+
\left(1-\sqrt{\bar{\alpha}_{t-1}}\right)\mathbf{m}\).

The one-step forward transition is
\begin{equation*}
    q_\phi(\mathbf{x}_t\mid \mathbf{x}_{t-1},\boldsymbol{\pi})
    =
    \mathcal{N}
    \left(
        \mathbf{x}_t
        \mid
        \sqrt{\alpha_t}\mathbf{x}_{t-1}
        +
        \left(1-\sqrt{\alpha_t}\right)\mathbf{m},
        \beta_t\mathbf{I}
    \right).
\end{equation*}
By Bayes' rule,
\(q_\phi(\mathbf{x}_{t-1} \mid \mathbf{x}_t,\mathbf{x}_0,\boldsymbol{\pi})
\propto
q_\phi(\mathbf{x}_t \mid \mathbf{x}_{t-1},\boldsymbol{\pi})
q_\phi(\mathbf{x}_{t-1} \mid \mathbf{x}_0,\boldsymbol{\pi})\).
Taking logs and keeping only terms involving $\mathbf{x}_{t-1}$ gives
\begin{align*}
    \log q_\phi
    (
        \mathbf{x}_{t-1}
        \mid
        \mathbf{x}_t,\mathbf{x}_0,\boldsymbol{\pi}
    )
    &=
    -\frac{1}{2\beta_t}
    \left\|
        \mathbf{x}_t
        -
        \sqrt{\alpha_t}\mathbf{x}_{t-1}
        -
        \left(1-\sqrt{\alpha_t}\right)\mathbf{m}
    \right\|_2^2
    \nonumber \\
    &\quad
    -\frac{1}{2(1-\bar{\alpha}_{t-1})}
    \left\|
        \mathbf{x}_{t-1}
        -
        \boldsymbol{\mu}^{\mathrm{fwd}}_{t-1}
    \right\|_2^2
    + \mathrm{const}.
\end{align*}
which is quadratic in $\mathbf{x}_{t-1}$, so the posterior is Gaussian. Its precision is
\begin{align*}
    \tilde{\beta}_t^{-1}
    &=
    \frac{\alpha_t}{\beta_t}
    +
    \frac{1}{1-\bar{\alpha}_{t-1}}
    \nonumber \\
    &=
    \frac{
        \alpha_t(1-\bar{\alpha}_{t-1})+\beta_t
    }{
        \beta_t(1-\bar{\alpha}_{t-1})
    }
    \nonumber \\
    &=
    \frac{
        1-\alpha_t\bar{\alpha}_{t-1}
    }{
        \beta_t(1-\bar{\alpha}_{t-1})
    }
    =
    \frac{
        1-\bar{\alpha}_t
    }{
        \beta_t(1-\bar{\alpha}_{t-1})
    }.
\end{align*}
Therefore
\(\tilde{\beta}_t
=
\frac{1-\bar{\alpha}_{t-1}}{1-\bar{\alpha}_t}\beta_t\).

The posterior mean is obtained by multiplying the posterior covariance by the natural parameter:
\begin{align*}
    \widetilde{\boldsymbol{\mu}}_t
    (
        \mathbf{x}_t,\mathbf{x}_0,\boldsymbol{\pi}
    )
    &=
    \tilde{\beta}_t
    \left[
        \frac{\sqrt{\alpha_t}}{\beta_t}
        \left(
            \mathbf{x}_t
            -
            \left(1-\sqrt{\alpha_t}\right)\mathbf{m}
        \right)
        +
        \frac{1}{1-\bar{\alpha}_{t-1}}
        \boldsymbol{\mu}^{\mathrm{fwd}}_{t-1}
    \right].
\end{align*}
Substituting the expression for $\boldsymbol{\mu}^{\mathrm{fwd}}_{t-1}$ and grouping terms yields
\begin{equation*}
    \widetilde{\boldsymbol{\mu}}_t
    (
        \mathbf{x}_t,\mathbf{x}_0,\boldsymbol{\pi}
    )
    =
    A_t \mathbf{x}_t
    +
    B_t \mathbf{x}_0
    +
    C_t \mathbf{m},
\end{equation*}
where
\(A_t = \frac{\sqrt{\alpha_t}(1-\bar{\alpha}_{t-1})}{1-\bar{\alpha}_t}\)
and
\(B_t = \frac{\sqrt{\bar{\alpha}_{t-1}}\beta_t}{1-\bar{\alpha}_t}\).
The coefficient of $\mathbf{m}$ is
\begin{equation*}
    C_t
    =
    \tilde{\beta}_t
    \left[
        -\frac{
            \sqrt{\alpha_t}
            (1-\sqrt{\alpha_t})
        }{
            \beta_t
        }
        +
        \frac{
            1-\sqrt{\bar{\alpha}_{t-1}}
        }{
            1-\bar{\alpha}_{t-1}
        }
    \right].
\end{equation*}
Let $r := \sqrt{\alpha_t}$ and $s := \sqrt{\bar{\alpha}_{t-1}}$. Then
$\beta_t=1-r^2$, $\bar{\alpha}_t=r^2s^2$, and
\begin{align*}
    C_t
    &=
    \frac{(1-r^2)(1-s^2)}{1-r^2s^2}
    \left[
        -\frac{r(1-r)}{1-r^2}
        +
        \frac{1-s}{1-s^2}
    \right]
    \nonumber \\
    &=
    \frac{(1-r^2)(1-s^2)}{1-r^2s^2}
    \left[
        -\frac{r}{1+r}
        +
        \frac{1}{1+s}
    \right]
    \nonumber \\
    &=
    \frac{(1-r^2)(1-s^2)}{1-r^2s^2}
    \left[
        \frac{1-rs}{(1+r)(1+s)}
    \right]
    \nonumber \\
    &=
    \frac{(1-r)(1-s)}{1+rs}.
\end{align*}
Returning to the original notation,
\(C_t
=
\frac{
    \left(1-\sqrt{\alpha_t}\right)
    \left(1-\sqrt{\bar{\alpha}_{t-1}}\right)
}{
    1+\sqrt{\bar{\alpha}_t}
}\).

The identity \(C_t=1-A_t-B_t\) can also be seen by shifting coordinates around the concept center.
Let \(\mathbf{y}_t=\mathbf{x}_t-\mathbf{m}\). In these coordinates, the forward process reduces to the standard DDPM form, so the posterior mean is
\(A_t\mathbf{y}_t+B_t\mathbf{y}_0\). Transforming back to \(\mathbf{x}\)-coordinates gives
\[
\widetilde{\boldsymbol{\mu}}_t
=
\mathbf{m}
+
A_t(\mathbf{x}_t-\mathbf{m})
+
B_t(\mathbf{x}_0-\mathbf{m})
=
A_t\mathbf{x}_t+B_t\mathbf{x}_0+(1-A_t-B_t)\mathbf{m}.
\]
Hence \(C_t=1-A_t-B_t\).

Combining the results, for $t \geq 2$,
\begin{equation}
\label{eq:app_reverse_posterior}
    q_\phi
    (
        \mathbf{x}_{t-1}
        \mid
        \mathbf{x}_t,\mathbf{x}_0,\boldsymbol{\pi}
    )
    =
    \mathcal{N}
    \left(
        \mathbf{x}_{t-1}
        \mid
        A_t\mathbf{x}_t
        +
        B_t\mathbf{x}_0
        +
        C_t\mathbf{m},
        \tilde{\beta}_t\mathbf{I}
    \right).
\end{equation}

\subsection{ELBO derivation}
\label{app:elbo_derivation}

We factorize the variational distribution as
\begin{align*}
    q_\phi(\boldsymbol{\pi},\mathbf{x}_{1:T} \mid \mathbf{x}_0)
    &=
    q_\phi(\boldsymbol{\pi}\mid \mathbf{x}_0)
    q_\phi(\mathbf{x}_{1:T}\mid \mathbf{x}_0,\boldsymbol{\pi}), \\
    q_\phi(\mathbf{x}_{1:T}\mid \mathbf{x}_0,\boldsymbol{\pi})
    &=
    \prod_{t=1}^T q_\phi(\mathbf{x}_t\mid \mathbf{x}_{t-1},\boldsymbol{\pi}).
\end{align*}
The generative model can be factorized as
\begin{equation*}
    p_{\theta,\phi}
    (
        \mathbf{x}_{0:T},\boldsymbol{\pi}
    )
    =
    p(\boldsymbol{\pi})
    p_\phi(\mathbf{x}_T\mid \boldsymbol{\pi})
    \prod_{t=1}^T
    p_\theta(\mathbf{x}_{t-1}\mid \mathbf{x}_t,\boldsymbol{\pi}).
\end{equation*}

Starting from the marginal likelihood, Jensen's inequality gives
\begin{align*}
    \log p_{\theta,\phi}(\mathbf{x}_0)
    &=
    \log
    \mathbb{E}_{q_\phi}
    \left[
        \frac{
            p_{\theta,\phi}
            (
                \mathbf{x}_{0:T},\boldsymbol{\pi}
            )
        }{
            q_\phi
            (
                \boldsymbol{\pi},\mathbf{x}_{1:T}
                \mid
                \mathbf{x}_0
            )
        }
    \right]
    \\
    &\geq
    \mathbb{E}_{q_\phi}
    \left[
        \log
        \frac{
            p_{\theta,\phi}
            (
                \mathbf{x}_{0:T},\boldsymbol{\pi}
            )
        }{
            q_\phi
            (
                \boldsymbol{\pi},\mathbf{x}_{1:T}
                \mid
                \mathbf{x}_0
            )
        }
    \right].
\end{align*}
Define the negative ELBO by
\[
\mathcal{L}(\mathbf{x}_0)
:=
-
\mathbb{E}_{q_\phi}
\left[
    \log
    \frac{
        p_{\theta,\phi}(\mathbf{x}_{0:T},\boldsymbol{\pi})
    }{
        q_\phi(\boldsymbol{\pi},\mathbf{x}_{1:T} \mid \mathbf{x}_0)
    }
\right].
\]
Using the factorized forms above,
\begin{align*}
    \mathcal{L}(\mathbf{x}_0)
    &=
    \mathbb{E}_{q_\phi}
    \left[
        \log
        \frac{
            q_\phi(\boldsymbol{\pi}\mid \mathbf{x}_0)
        }{
            p(\boldsymbol{\pi})
        }
    \right]
    \\
    &\quad
    +
    \mathbb{E}_{q_\phi}
    \left[
        \log
        \frac{
            q_\phi(\mathbf{x}_{1:T}\mid \mathbf{x}_0,\boldsymbol{\pi})
        }{
            p_\phi(\mathbf{x}_T\mid \boldsymbol{\pi})
            \prod_{t=1}^T
            p_\theta(\mathbf{x}_{t-1}\mid \mathbf{x}_t,\boldsymbol{\pi})
        }
    \right].
\end{align*}
The first term is simply $L_{\mathrm{reg}}=D_{\mathbb{KL}}\left(q_\phi(\boldsymbol{\pi}\mid \mathbf{x}_0)\,\Vert\,p(\boldsymbol{\pi})\right)$.

For the second term, we use the reverse-time factorization of the forward process conditioned on $\mathbf{x}_0$:
\begin{equation*}
    q_\phi(\mathbf{x}_{1:T}\mid \mathbf{x}_0,\boldsymbol{\pi})
    =
    q_\phi(\mathbf{x}_T\mid \mathbf{x}_0,\boldsymbol{\pi})
    \prod_{t=2}^T
    q_\phi
    (
        \mathbf{x}_{t-1}
        \mid
        \mathbf{x}_t,\mathbf{x}_0,\boldsymbol{\pi}
    ).
\end{equation*}
Substituting this expression gives
\begin{align*}
    \mathcal{L}(\mathbf{x}_0)
    &=
    D_{\mathbb{KL}}
    \left(
        q_\phi(\boldsymbol{\pi}\mid \mathbf{x}_0)
        \,\Vert\,
        p(\boldsymbol{\pi})
    \right)
    \\
    &\quad
    +
    \mathbb{E}_{q_\phi(\boldsymbol{\pi}\mid \mathbf{x}_0)}
    \Bigg[
        D_{\mathbb{KL}}
        \left(
            q_\phi(\mathbf{x}_T\mid \mathbf{x}_0,\boldsymbol{\pi})
            \,\Vert\,
            p_\phi(\mathbf{x}_T\mid \boldsymbol{\pi})
        \right)
    \\
    &\qquad
        +
        \sum_{t=2}^T
        \mathbb{E}_{q_\phi(\mathbf{x}_t\mid \mathbf{x}_0,\boldsymbol{\pi})}
        D_{\mathbb{KL}}
        \left(
            q_\phi
            (
                \mathbf{x}_{t-1}
                \mid
                \mathbf{x}_t,\mathbf{x}_0,\boldsymbol{\pi}
            )
            \,\Vert\,
            p_\theta
            (
                \mathbf{x}_{t-1}
                \mid
                \mathbf{x}_t,\boldsymbol{\pi}
            )
        \right)
    \\
    &\qquad
        -
        \mathbb{E}_{q_\phi(\mathbf{x}_1\mid \mathbf{x}_0,\boldsymbol{\pi})}
        \log
        p_\theta(\mathbf{x}_0\mid \mathbf{x}_1,\boldsymbol{\pi})
    \Bigg].
\end{align*}
Thus, defining
\begin{align*}
    L_T
    &:=
    D_{\mathbb{KL}}
    \left(
        q_\phi(\mathbf{x}_T\mid \mathbf{x}_0,\boldsymbol{\pi})
        \,\Vert\,
        p_\phi(\mathbf{x}_T\mid \boldsymbol{\pi})
    \right),
    \\
    L_{t-1}
    &:=
    \mathbb{E}_{q_\phi(\mathbf{x}_t\mid \mathbf{x}_0,\boldsymbol{\pi})}
    D_{\mathbb{KL}}
    \left(
        q_\phi
        (
            \mathbf{x}_{t-1}
            \mid
            \mathbf{x}_t,\mathbf{x}_0,\boldsymbol{\pi}
        )
        \,\Vert\,
        p_\theta
        (
            \mathbf{x}_{t-1}
            \mid
            \mathbf{x}_t,\boldsymbol{\pi}
        )
    \right),
    \\
    L_0
    &:=
    -
    \mathbb{E}_{q_\phi(\mathbf{x}_1\mid \mathbf{x}_0,\boldsymbol{\pi})}
    \log
    p_\theta(\mathbf{x}_0\mid \mathbf{x}_1,\boldsymbol{\pi}),
\end{align*}
the negative ELBO can be written compactly as
\begin{equation}
\label{eq:app_full_elbo}
    \mathcal{L}(\mathbf{x}_0)
    =
    \mathbb{E}_{q_\phi(\boldsymbol{\pi}\mid \mathbf{x}_0)}
    \left[
        L_T
        +
        \sum_{t=2}^T
        L_{t-1}
        +
        L_0
    \right]
    +
    L_{\mathrm{reg}}.
\end{equation}

\subsection{Gradients for individual concept centers}
\label{app:center_gradients}

We make explicit how the simplified denoising objective in Eq.~\eqref{eq:loss_diff} updates each learnable center. For one training example, sample \(\boldsymbol{\pi}\sim q_\phi(\boldsymbol{\pi}\mid\mathbf{x}_0)\), \(t\sim\mathrm{Unif}\{1,\ldots,T\}\), and \(\boldsymbol{\epsilon}\sim\mathcal{N}(\mathbf{0},\mathbf{I})\), and write
\begin{align*}
    \mathbf{m}
    &= \sum_{j=1}^{K}\pi_j\mathbf{c}_j, \\
    \mathbf{x}_t
    &= \sqrt{\bar{\alpha}_t}\mathbf{x}_0
    + \left(1-\sqrt{\bar{\alpha}_t}\right)\mathbf{m}
    + \sqrt{1-\bar{\alpha}_t}\boldsymbol{\epsilon}, \\
    \ell
    &= \left\|\boldsymbol{\epsilon}
    - \boldsymbol{\epsilon}_\theta(\mathbf{x}_t,\mathbf{m},t)\right\|_2^2.
\end{align*}
The concept encoder predicts the Dirichlet parameters from \(\mathbf{x}_0\) independently of the center bank, so \(\boldsymbol{\pi}\) is fixed when taking the partial derivative with respect to \(\mathbf{c}_k\). Consequently,
\[
    \frac{\partial\mathbf{m}}{\partial\mathbf{c}_k}
    = \pi_k\mathbf{I}.
\]
Treating \(\mathbf{x}_t\) and \(\mathbf{m}\) as separate inputs to the denoiser, the chain rule gives
\begin{equation}
\label{eq:individual_center_gradient}
    \nabla_{\mathbf{c}_k}\ell
    =
    \pi_k
    \left[
        \underbrace{
            \left(1-\sqrt{\bar{\alpha}_t}\right)
            \nabla_{\mathbf{x}_t}\ell
        }_{\text{through the forward mean}}
        +
        \underbrace{
            \left.\nabla_{\mathbf{m}}\ell\right|_{\mathbf{x}_t\ \mathrm{fixed}}
        }_{\text{through denoiser conditioning}}
    \right].
\end{equation}
The first term propagates gradients through the concept-dependent forward mean, while the second captures the denoiser's explicit dependence on the aggregated center with \(\mathbf{x}_t\) held fixed. Both contributions are scaled by the inferred weight \(\pi_k\). Averaging the per-example gradients over a minibatch gives a Monte Carlo estimate of the gradient of the batch-averaged \(L_{\text{diff}}\). Each shared center therefore accumulates denoising signals from multiple samples in proportion to their inferred weights. The Dirichlet regularizer \(L_{\mathrm{reg}}\) does not directly depend on the centers under the stated encoder parameterization and contributes no additional center-gradient term.

\subsection{Terminal KL term}
\label{app:terminal_kl}

The terminal distribution under the forward process is
\[
q_\phi(\mathbf{x}_T\mid \mathbf{x}_0,\boldsymbol{\pi})
=
\mathcal{N}
\left(
    \sqrt{\bar{\alpha}_T}\mathbf{x}_0
    +
    \left(1-\sqrt{\bar{\alpha}_T}\right)\mathbf{c}(\boldsymbol{\pi}),
    \left(1-\bar{\alpha}_T\right)\mathbf{I}
\right),
\]
whereas the generative terminal distribution is
\[
p_\phi(\mathbf{x}_T\mid \boldsymbol{\pi})
=
\mathcal{N}
\left(
    \mathbf{c}(\boldsymbol{\pi}),
    \mathbf{I}
\right).
\]
Therefore,
\begin{align*}
    L_T
    &=
    \frac{1}{2}
    \left[
        d(1-\bar{\alpha}_T)
        +
        \left\|
            \sqrt{\bar{\alpha}_T}\mathbf{x}_0
            +
            \left(1-\sqrt{\bar{\alpha}_T}\right)\mathbf{c}(\boldsymbol{\pi})
            -
            \mathbf{c}(\boldsymbol{\pi})
        \right\|_2^2
        -
        d
        -
        d\log(1-\bar{\alpha}_T)
    \right]
    \\
    &=
    \frac{1}{2}
    \left[
        d(1-\bar{\alpha}_T)
        -
        d
        -
        d\log(1-\bar{\alpha}_T)
    \right]
    +
    \frac{1}{2}
    \bar{\alpha}_T
    \left\|
        \mathbf{x}_0-\mathbf{c}(\boldsymbol{\pi})
    \right\|_2^2.
\end{align*}
The first bracket depends only on the noise schedule and dimension. The only parameter-dependent part is proportional to
\[
\bar{\alpha}_T
\left\| \mathbf{x}_0-\mathbf{c}(\boldsymbol{\pi}) \right\|_2^2.
\]
Since typical diffusion schedules choose $T$ so that $\bar{\alpha}_T$ is close to zero, this term is negligible and is omitted in the training objective.

\subsection{Connection to the simplified noise-prediction objective}
\label{app:simple_objective}

For $t\geq 2$, suppose the reverse model uses the same variance as the true reverse posterior, i.e.,
\[
    p_\theta(\mathbf{x}_{t-1}\mid \mathbf{x}_t,\boldsymbol{\pi})
    =
    \mathcal{N}
    \left(
        \mathbf{x}_{t-1}
        \mid
        \boldsymbol{\mu}_\theta(\mathbf{x}_t,\mathbf{c}(\boldsymbol{\pi}),t),
        \tilde{\beta}_t\mathbf{I}
    \right).
\]
Then
\begin{align*}
    D_{\mathbb{KL}}
    \left(
        q_\phi
        (
            \mathbf{x}_{t-1}
            \mid
            \mathbf{x}_t,\mathbf{x}_0,\boldsymbol{\pi}
        )
        \,\Vert\,
        p_\theta
        (
            \mathbf{x}_{t-1}
            \mid
            \mathbf{x}_t,\boldsymbol{\pi}
        )
    \right)
    &=
    \frac{1}{2\tilde{\beta}_t}
    \left\|
        \widetilde{\boldsymbol{\mu}}_t
        (
            \mathbf{x}_t,\mathbf{x}_0,\boldsymbol{\pi}
        )
        -
        \boldsymbol{\mu}_\theta(\mathbf{x}_t,\mathbf{c}(\boldsymbol{\pi}),t)
    \right\|_2^2
    +
    \mathrm{const}.
\end{align*}

Using the forward marginal, we can sample
\[
\mathbf{x}_t
=
\sqrt{\bar{\alpha}_t}\mathbf{x}_0
+
\left(1-\sqrt{\bar{\alpha}_t}\right)\mathbf{c}(\boldsymbol{\pi})
+
\sqrt{1-\bar{\alpha}_t}\boldsymbol{\epsilon},
\qquad
\boldsymbol{\epsilon}\sim \mathcal{N}(\mathbf{0},\mathbf{I}).
\]
Given a noise predictor
\(\boldsymbol{\epsilon}_\theta(\mathbf{x}_t,\mathbf{c}(\boldsymbol{\pi}),t)\),
define the induced prediction of $\mathbf{x}_0$ as
\begin{equation*}
    \widehat{\mathbf{x}}_0
    =
    \frac{
        \mathbf{x}_t
        -
        \left(1-\sqrt{\bar{\alpha}_t}\right)\mathbf{c}(\boldsymbol{\pi})
        -
        \sqrt{1-\bar{\alpha}_t}
        \boldsymbol{\epsilon}_\theta(\mathbf{x}_t,\mathbf{c}(\boldsymbol{\pi}),t)
    }{
        \sqrt{\bar{\alpha}_t}
    }.
\end{equation*}
We parameterize the reverse mean by substituting $\widehat{\mathbf{x}}_0$ into the exact posterior mean, namely
\[
\boldsymbol{\mu}_\theta(\mathbf{x}_t,\mathbf{c}(\boldsymbol{\pi}),t)
=
A_t\mathbf{x}_t
+
B_t\widehat{\mathbf{x}}_0
+
C_t\mathbf{c}(\boldsymbol{\pi}).
\]
Since the exact posterior mean is
\[
\widetilde{\boldsymbol{\mu}}_t
=
A_t\mathbf{x}_t
+
B_t\mathbf{x}_0
+
C_t\mathbf{c}(\boldsymbol{\pi}),
\]
we have
\begin{align*}
    \widetilde{\boldsymbol{\mu}}_t
    -
    \boldsymbol{\mu}_\theta
    &=
    B_t
    \left(
        \mathbf{x}_0-\widehat{\mathbf{x}}_0
    \right)
    \\
    &=
    \frac{
        B_t\sqrt{1-\bar{\alpha}_t}
    }{
        \sqrt{\bar{\alpha}_t}
    }
    \left(
        \boldsymbol{\epsilon}_\theta(\mathbf{x}_t,\mathbf{c}(\boldsymbol{\pi}),t)
        -
        \boldsymbol{\epsilon}
    \right).
\end{align*}
Therefore, the exact denoising KL is equal, up to a constant, to
\[
    D_{\mathbb{KL}}
    \left(
        q_\phi
        (
            \mathbf{x}_{t-1}
            \mid
            \mathbf{x}_t,\mathbf{x}_0,\boldsymbol{\pi}
        )
        \,\Vert\,
        p_\theta
        (
            \mathbf{x}_{t-1}
            \mid
            \mathbf{x}_t,\boldsymbol{\pi}
        )
    \right)
    =
    w_t
    \left\|
        \boldsymbol{\epsilon}
        -
        \boldsymbol{\epsilon}_\theta(\mathbf{x}_t,\mathbf{c}(\boldsymbol{\pi}),t)
    \right\|_2^2
    +
    \mathrm{const},
\]
where
\[
w_t
=
\frac{B_t^2(1-\bar{\alpha}_t)}{2\tilde{\beta}_t\bar{\alpha}_t}
=
\frac{\beta_t}{2\alpha_t(1-\bar{\alpha}_{t-1})}.
\]
Following the standard DDPM simplification, we drop the time-dependent weighting and optimize the unweighted surrogate
\begin{equation}
\label{eq:app_lsimple}
    L_{\mathrm{simple}}
    =
    \mathbb{E}_{t,\boldsymbol{\epsilon}}
    \left[
        \left\|
            \boldsymbol{\epsilon}
            -
            \boldsymbol{\epsilon}_\theta
            (
                \mathbf{x}_t,
                \mathbf{c}(\boldsymbol{\pi}),
                t
            )
        \right\|_2^2
    \right],
\end{equation}
where $t\sim \mathrm{Unif}\{1,\ldots,T\}$,
$\boldsymbol{\epsilon}\sim\mathcal{N}(\mathbf{0},\mathbf{I})$, and
\[
\mathbf{x}_t
=
\sqrt{\bar{\alpha}_t}\mathbf{x}_0
+
\left(1-\sqrt{\bar{\alpha}_t}\right)\mathbf{c}(\boldsymbol{\pi})
+
\sqrt{1-\bar{\alpha}_t}\boldsymbol{\epsilon}.
\]
The final training objective is therefore
\begin{equation}
\label{eq:app_final_training_objective}
    \mathcal{L}(\theta,\phi; \mathbf{x}_0)
    =
    \mathbb{E}_{\boldsymbol{\pi}\sim q_\phi(\boldsymbol{\pi}\mid \mathbf{x}_0)}
    \left[
        L_{\mathrm{simple}}
    \right]
    +
    D_{\mathbb{KL}}
    \left(
        q_\phi(\boldsymbol{\pi}\mid \mathbf{x}_0)
        \,\Vert\,
        p(\boldsymbol{\pi})
    \right).
\end{equation}

\subsection{Closed form of the Dirichlet regularizer}
\label{app:dirichlet_regularizer}

If \(q_\phi(\boldsymbol{\pi}\mid \mathbf{x}_0) = \mathrm{Dir}(\boldsymbol{\alpha})\)
and \(p(\boldsymbol{\pi}) = \mathrm{Dir}(\boldsymbol{\gamma})\), then
\begin{align*}
    D_{\mathbb{KL}}
    \left(
        \mathrm{Dir}(\boldsymbol{\alpha})
        \,\Vert\,
        \mathrm{Dir}(\boldsymbol{\gamma})
    \right)
    &=
    \log \Gamma(\alpha_0)
    -
    \sum_{k=1}^K \log \Gamma(\alpha_k)
    -
    \log \Gamma(\gamma_0)
    +
    \sum_{k=1}^K \log \Gamma(\gamma_k)
    \nonumber \\
    &\quad
    +
    \sum_{k=1}^K
    (\alpha_k-\gamma_k)
    \left[
        \psi(\alpha_k)-\psi(\alpha_0)
    \right],
\end{align*}
where \(\alpha_0=\sum_{k=1}^K \alpha_k\),
\(\gamma_0=\sum_{k=1}^K \gamma_k\), and $\psi(\cdot)$ is the digamma function.

\section{Proofs for Theoretical Results}\label{app:theory_proofs}

\begin{proof}[Proof of Theorem~\ref{thm:weighted_gap}]
Using the notation \(\mathbf{m} = \mathbf{c}(\boldsymbol{\pi})\) introduced above, write \(\mathbf{x}_0 = \mathbf{m} + \boldsymbol{\delta}\). Then the proposed forward process satisfies
\[
\mathbf{x}_t
=
\mathbf{m} + \sqrt{\bar{\alpha}_t}\boldsymbol{\delta} + \sqrt{1-\bar{\alpha}_t}\boldsymbol{\epsilon}.
\]
Equivalently,
\[
\mathbf{x}_t - \mathbf{m}
=
\sqrt{\bar{\alpha}_t}\boldsymbol{\delta} + \sqrt{1-\bar{\alpha}_t}\boldsymbol{\epsilon}.
\]
Conditioned on \(\mathbf{m}\), the pair \((\boldsymbol{\delta}, \mathbf{x}_t - \mathbf{m})\) is jointly Gaussian with mean zero. Its covariance blocks are
\[
\operatorname{Cov}(\boldsymbol{\delta} \mid \mathbf{m}) = \boldsymbol{\Sigma}_{\delta},
\]
\[
\operatorname{Cov}(\mathbf{x}_t - \mathbf{m} \mid \mathbf{m})
=
\bar{\alpha}_t \boldsymbol{\Sigma}_{\delta} + (1-\bar{\alpha}_t)\mathbf{I},
\]
and
\[
\operatorname{Cov}(\boldsymbol{\delta}, \mathbf{x}_t - \mathbf{m} \mid \mathbf{m})
=
\sqrt{\bar{\alpha}_t}\boldsymbol{\Sigma}_{\delta}.
\]
Therefore, by the Gaussian conditioning formula,
\[
\mathbb{E}[\boldsymbol{\delta} \mid \mathbf{x}_t, \mathbf{m}]
=
\sqrt{\bar{\alpha}_t}\boldsymbol{\Sigma}_{\delta}{(\bar{\alpha}_t \boldsymbol{\Sigma}_{\delta} + (1-\bar{\alpha}_t)\mathbf{I})}^{-1}(\mathbf{x}_t - \mathbf{m}).
\]
Define
\[
\mathbf{G}_t
=
\sqrt{\bar{\alpha}_t}\boldsymbol{\Sigma}_{\delta}{(\bar{\alpha}_t \boldsymbol{\Sigma}_{\delta} + (1-\bar{\alpha}_t)\mathbf{I})}^{-1}.
\]
Then
\[
\mathbb{E}[\boldsymbol{\delta} \mid \mathbf{x}_t, \mathbf{m}]
=
\mathbf{G}_t(\mathbf{x}_t - \mathbf{m}),
\]
and hence
\[
\mathbb{E}[\mathbf{x}_0 \mid \mathbf{x}_t, \mathbf{m}]
=
\mathbf{m} + \mathbb{E}[\boldsymbol{\delta} \mid \mathbf{x}_t, \mathbf{m}]
=
\mathbf{m} + \mathbf{G}_t(\mathbf{x}_t - \mathbf{m})
=
\mathbf{G}_t \mathbf{x}_t + (\mathbf{I}-\mathbf{G}_t)\mathbf{m}.
\]
Taking conditional expectation with respect to \(\mathbf{m} \mid \mathbf{x}_t\) yields
\[
\mathbb{E}[\mathbf{x}_0 \mid \mathbf{x}_t]
=
\mathbf{G}_t \mathbf{x}_t + (\mathbf{I}-\mathbf{G}_t)\mathbb{E}[\mathbf{m} \mid \mathbf{x}_t].
\]
Subtracting the two predictors gives
\[
\mathbb{E}[\mathbf{x}_0 \mid \mathbf{x}_t, \mathbf{m}]
-
\mathbb{E}[\mathbf{x}_0 \mid \mathbf{x}_t]
=
(\mathbf{I}-\mathbf{G}_t)(\mathbf{m} - \mathbb{E}[\mathbf{m} \mid \mathbf{x}_t]).
\]

Now let
\[
R_{\mathrm{guided}}(t)
=
\mathbb{E}[\|\mathbf{x}_0 - \mathbb{E}[\mathbf{x}_0 \mid \mathbf{x}_t,\mathbf{m}]\|^2],
\qquad
R_{\mathrm{std}}(t)
=
\mathbb{E}[\|\mathbf{x}_0 - \mathbb{E}[\mathbf{x}_0 \mid \mathbf{x}_t]\|^2].
\]
Since conditional expectation is the Bayes-optimal predictor under square loss, the standard orthogonality identity implies
\[
R_{\mathrm{std}}(t) - R_{\mathrm{guided}}(t)
=
\mathbb{E}[
\|
\mathbb{E}[\mathbf{x}_0 \mid \mathbf{x}_t,\mathbf{m}]
-
\mathbb{E}[\mathbf{x}_0 \mid \mathbf{x}_t]
\|^2
].
\]
Substituting the expression above,
\[
R_{\mathrm{std}}(t) - R_{\mathrm{guided}}(t)
=
\mathbb{E}[
\|
(\mathbf{I}-\mathbf{G}_t)(\mathbf{m} - \mathbb{E}[\mathbf{m} \mid \mathbf{x}_t])
\|^2
].
\]
Condition on \(\mathbf{x}_t\). By the definition of conditional covariance,
\[
\boldsymbol{\Sigma}_{c}(\mathbf{x}_t)
=
\mathbb{E}[
(\mathbf{m} - \mathbb{E}[\mathbf{m} \mid \mathbf{x}_t])
{(\mathbf{m} - \mathbb{E}[\mathbf{m} \mid \mathbf{x}_t])}^{\top}
\mid \mathbf{x}_t
].
\]
Therefore
\[
\mathbb{E}[
\|
(\mathbf{I}-\mathbf{G}_t)(\mathbf{m} - \mathbb{E}[\mathbf{m} \mid \mathbf{x}_t])
\|^2
\mid \mathbf{x}_t
]
=
\operatorname{tr}(
(\mathbf{I}-\mathbf{G}_t)\boldsymbol{\Sigma}_{c}(\mathbf{x}_t){(\mathbf{I}-\mathbf{G}_t)}^{\top}
).
\]
Taking expectation over \(\mathbf{x}_t\) gives
\[
R_{\mathrm{std}}(t) - R_{\mathrm{guided}}(t)
=
\mathbb{E}[
\operatorname{tr}(
(\mathbf{I}-\mathbf{G}_t)\boldsymbol{\Sigma}_{c}(\mathbf{x}_t){(\mathbf{I}-\mathbf{G}_t)}^{\top}
)
].
\]
The claimed formula follows.
\end{proof}

\section{Model Architecture}
\label{app:model_architecture}

Our DCDM consists of two trainable parts, the variational encoder \(q_\phi\) and the decoder \(p_\theta\). The variational encoder contains a concept encoder \(f_{\text{concept}}^\phi\), which parameterizes \(q_\phi(\boldsymbol{\pi}\mid\mathbf{x}_0)\), together with the learnable concept centers \(\{\mathbf{c}_k\}_{k=1}^K\). The decoder is implemented as a reverse denoising network and is written under the noise-prediction parameterization as \(\boldsymbol{\epsilon}_\theta(\cdot)\). Given a clean input \(\mathbf{x}_0\), the concept encoder infers a distribution over concepts. This distribution is used to aggregate the learnable concept centers into \(\mathbf{c}(\boldsymbol{\pi})\). The denoising network then predicts the forward-process noise using the noisy latent \(\mathbf{x}_t\), the aggregated concept center \(\mathbf{c}(\boldsymbol{\pi})\), and the timestep \(t\).

\paragraph{Variational encoder.}
The concept encoder \(f_{\text{concept}}^\phi\) is implemented as a ResNet-based network~\citep{resnet}. Given a clean input \(\mathbf{x}_0\), it outputs concept logits \(\mathbf{h}=f_{\text{concept}}^\phi(\mathbf{x}_0)\in\mathbb{R}^{K}\). We apply a softplus transformation to obtain positive Dirichlet concentration parameters, \(\boldsymbol{\alpha}(\mathbf{x}_0)=\operatorname{softplus}(\mathbf{h})\), and define
\[
q_\phi(\boldsymbol{\pi}\mid\mathbf{x}_0)
=
\mathrm{Dir}\left(\boldsymbol{\alpha}(\mathbf{x}_0)\right).
\]
In addition to the ResNet encoder, the variational parameter set \(\phi\) includes the learnable spatial concept centers \(\{\mathbf{c}_k\}_{k=1}^{K}\), where \(\mathbf{c}_k\in\mathbb{R}^{C\times H\times W}\). These centers are registered as model parameters and optimized jointly by gradient descent. Given a sampled or inferred concept distribution \(\boldsymbol{\pi}\in\Delta^{K-1}\), the aggregated concept center is computed as \(\mathbf{c}(\boldsymbol{\pi})=\sum_{k=1}^{K}\pi_k\mathbf{c}_k\). For batched concept distributions paired with noisy latents \(\mathbf{x}_t\in\mathbb{R}^{B\times C\times H\times W}\), this setup gives \(\mathbf{c}(\boldsymbol{\pi})\in\mathbb{R}^{B\times C\times H\times W}\).

\paragraph{Reverse denoising network.}
The reverse model \(p_\theta\) is implemented using a UNet backbone~\citep{unet}. The timestep embedding, ResBlocks, attention blocks, encoder--decoder structure, skip connections, and noise-prediction target are unchanged. Relative to the base UNet, the only architectural additions are two lightweight concept-input paths that allow the denoising network to use the inferred concept distribution.

The first concept-input path is spatial. Before passing the noisy latent to the UNet, we concatenate the aggregated concept center with the noisy latent along the channel dimension:
\[
\mathbf{u}_t
=
\operatorname{Concat}_{\mathrm{ch}}
\left[
    \mathbf{x}_t,
    \mathbf{c}(\boldsymbol{\pi})
\right]
\in
\mathbb{R}^{B\times 2C\times H\times W}.
\]
Thus, when the latent has \(C=4\) channels, the UNet receives an \(8\)-channel tensor as input and still predicts a \(4\)-channel noise tensor. This channel concatenation implements the dependence of the denoising network on both \(\mathbf{x}_t\) and \(\mathbf{c}(\boldsymbol{\pi})\) in our formulation.

The second concept-input path is global. The FiLM branch maintains a learned vector embedding \(\mathbf{e}_k\) for each concept \(k\). From the same concept distribution \(\boldsymbol{\pi}\), we compute a probability-weighted concept embedding \(\mathbf{v}(\boldsymbol{\pi})=\sum_{k=1}^{K}\pi_k\mathbf{e}_k\). The vector \(\mathbf{v}(\boldsymbol{\pi})\) is passed to enabled ResBlocks through a FiLM-style modulation branch~\citep{film}. For a ResBlock \(\ell\), a small linear layer maps \(\mathbf{v}(\boldsymbol{\pi})\) to per-channel scale and shift vectors,
\[
(\mathbf{s}_{\ell},\mathbf{r}_{\ell})
=
W_{\ell}\mathbf{v}(\boldsymbol{\pi})+\mathbf{a}_{\ell}.
\]
These vectors are broadcast over spatial dimensions and applied to the normalized hidden activation \(\mathbf{h}_{\ell}\) as
\[
\mathbf{h}_{\ell}
\leftarrow
\mathbf{h}_{\ell}\odot(1+\mathbf{s}_{\ell})+\mathbf{r}_{\ell}.
\]
This FiLM-style path gives the ResBlocks a lightweight global concept signal in parallel with the spatial concept-center input. We use this design rather than a transformer cross-attention interface to keep the additional GPU memory cost close to that of the base UNet.

\section{Experimental Details}
\label{app:experimental_details}

Unless otherwise stated, quantitative metrics are reported as mean \(\pm 2\sigma\) over three runs with different random seeds.

\subsection{Conceptual ImageNet}
\label{app:conceptual-imagenet}

Conceptual ImageNet is a semantically controlled subset of ImageNet constructed using WordNet hierarchy information. We select ImageNet leaf classes whose synsets fall under a small set of broad WordNet hypernym roots covering animals, natural scenes, and vehicles, as listed in Table~\ref{tab:conceptual-imagenet-construction}. We cap the number of selected leaf classes per coarse group to avoid domination by dense WordNet branches such as dog breeds, while preserving ImageNet's near-balanced sampling at the leaf-class level. The resulting subset contains 103 ImageNet leaf classes, 132,214 training images, and 5,150 validation images.

\newcommand{\wnsynset}[1]{\texttt{\detokenize{#1}}}
\begin{table}[h]
  \centering
  \caption{Conceptual ImageNet coarse groups and WordNet roots.}
  \label{tab:conceptual-imagenet-construction}
  \scriptsize
  \setlength{\tabcolsep}{3pt}
  \resizebox{\linewidth}{!}{%
  \begin{tabular}{l p{0.53\linewidth} c}
    \toprule
    Coarse group
      & WordNet root synsets
      & Leaf classes \\
    \midrule
    Bird
      & \wnsynset{bird.n.01}
      & 20 \\
    Geological place
      & \wnsynset{geological_formation.n.01}
      & 10 \\
    Marine animals
      & \wnsynset{fish.n.01}, \wnsynset{aquatic_mammal.n.01}, \wnsynset{crab.n.01}
      & 20 \\
    Wheeled vehicle
      & \wnsynset{motor_vehicle.n.01}
      & 18 \\
    Dog
      & \wnsynset{dog.n.01}
      & 20 \\
    Nonland vehicle
      & \wnsynset{aircraft.n.01}, \wnsynset{vessel.n.02}
      & 15 \\
    \midrule
    Total
      & --
      & 103 \\
    \bottomrule
  \end{tabular}%
  }
\end{table}

\subsection{Training and Model Details}
\label{app:training_model_details}

We summarize training hyperparameters for the LDCD models in Table~\ref{tab:training-hyperparams}. The same trained models are used throughout the experiments. All diffusion models are trained with AdamW. For latent experiments, the autoencoder is trained following the latent-diffusion setup of \citet{rombach2021latentdiffusion}. Concept centers use orthogonal initialization. Each matched generative baseline uses the comparable U-Net backbone and training schedule, with the concept encoder, concept centers, spatial concept concatenation, and FiLM concept branch removed. Each run used a single NVIDIA A10 GPU. For computational efficiency, CelebA, Conceptual ImageNet, LSUN Bedroom, and LSUN Church images are resized to \(64\times64\) before latent encoding, while CIFAR-10 is kept at its native \(32\times32\) resolution.

\begin{table}[h]
  \centering
  \caption{Training hyperparameters for LDCD.}
  \label{tab:training-hyperparams}
  \scriptsize
  \setlength{\tabcolsep}{5pt}
  \begin{tabular}{l c c c c}
    \toprule
    Dataset
      & LR
      & Train steps
      & Batch size
      & Diffusion schedule \\
    \midrule
    CIFAR-10
      & \(5{\times}10^{-5}\)
      & \(500\mathrm{k}\)
      & \(128\)
      & cosine \\
    CelebA
      & \(6{\times}10^{-5}\)
      & \(400\mathrm{k}\)
      & \(128\)
      & cosine \\
    C-ImageNet
      & \(6{\times}10^{-5}\)
      & \(1.5\mathrm{M}\)
      & \(128\)
      & cosine \\
    LSUN Bedroom
      & \(3{\times}10^{-5}\)
      & \(1\mathrm{M}\)
      & \(128\)
      & cosine \\
    LSUN Church
      & \(6{\times}10^{-5}\)
      & \(800\mathrm{k}\)
      & \(128\)
      & cosine \\
    \bottomrule
  \end{tabular}
\end{table}

Table~\ref{tab:model-hyperparams} reports the latent resolution and U-Net architecture used by these models.

\begin{table}[h]
  \centering
  \caption{Model hyperparameters for DCDM.}
  \label{tab:model-hyperparams}
  \scriptsize
  \setlength{\tabcolsep}{4pt}
  \begin{tabular}{l c c c c c c}
    \toprule
    Dataset
      & Latent size
      & Model channels
      & Channel mult.
      & Res. blocks
      & Attn. res.
      & Head channels \\
    \midrule
    CIFAR-10
      & \(4{\times}8{\times}8\)
      & \(256\)
      & \((1,2,4)\)
      & \(2\)
      & \((8,4,2)\)
      & \(32\) \\
    CelebA
      & \(4{\times}16{\times}16\)
      & \(256\)
      & \((1,2,4,4)\)
      & \(2\)
      & \((8,4,2)\)
      & \(32\) \\
    C-ImageNet
      & \(4{\times}16{\times}16\)
      & \(256\)
      & \((1,2,4,4)\)
      & \(2\)
      & \((8,4,2)\)
      & \(32\) \\
    LSUN Bedroom
      & \(4{\times}16{\times}16\)
      & \(256\)
      & \((1,2,4,4)\)
      & \(2\)
      & \((8,4,2)\)
      & \(32\) \\
    LSUN Church
      & \(4{\times}16{\times}16\)
      & \(256\)
      & \((1,2,4,4)\)
      & \(2\)
      & \((8,4,2)\)
      & \(32\) \\
    \bottomrule
  \end{tabular}
\end{table}

Table~\ref{tab:concept-space-config} summarizes the concept-space configuration used per dataset.

\begin{table}[h]
  \centering
  \caption{Concept-space configuration per dataset.}
  \label{tab:concept-space-config}
  \scriptsize
  \setlength{\tabcolsep}{5pt}
  \begin{tabular}{l c c c}
    \toprule
    Dataset
      & Total concepts
      & Groups
      & Concepts per group \\
    \midrule
    CIFAR-10     & \(16\) & \(1\) & \(16\) \\
    CelebA       & \(24\) & \(4\) & \(6\) \\
    C-ImageNet   & \(24\) & \(1\) & \(24\) \\
    LSUN Bedroom & \(24\) & \(1\) & \(24\) \\
    LSUN Church  & \(24\) & \(1\) & \(24\) \\
    \bottomrule
  \end{tabular}
\end{table}

\section{Additional Experiments}
\label{app:additional_experiments}

\subsection{Empirical Risk Gap from Concept Guidance}
\label{app:risk_gap}

We provide direct empirical evidence for Theorem~\ref{thm:weighted_gap} by measuring the per-timestep risk gap \(R_{\mathrm{std}}(t)-R_{\mathrm{guided}}(t)\) on real data. For each held-out LSUN Church sample \(\mathbf{x}_0\) and each timestep \(t\), we form a noisy latent under each model's forward process with shared \(\boldsymbol{\epsilon}\), run the corresponding noise predictor, recover \(\widehat{\mathbf{x}}_0\) from the noise prediction, and compute the per-pixel \(\mathbf{x}_0\)-MSE. Averaging over the full LSUN Church test set with 4 noise seeds per timestep yields the curves used to estimate \(R_{\mathrm{std}}(t)\) (baseline) and \(R_{\mathrm{guided}}(t)\) (DCDM).

\begin{figure}[!h]
  \centering
  \includegraphics[width=0.85\linewidth]{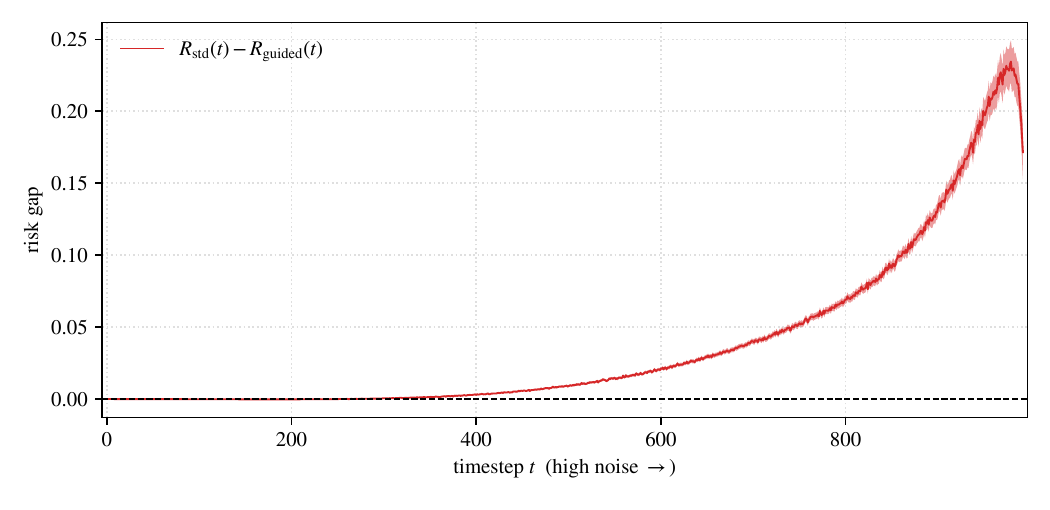}
  \caption{Empirical risk gap \(R_{\mathrm{std}}(t)-R_{\mathrm{guided}}(t)\) on LSUN Church, computed from \(\mathbf{x}_0\)-prediction MSE. Shaded band is 95\% CI. Consistent with Theorem~\ref{thm:weighted_gap}, the gap concentrates at high noise and decays toward zero as \(t\to 0\).}
  \label{fig:risk-gap}
\end{figure}

The measured gap concentrates at high noise and decays toward zero as \(t\to 0\), matching the qualitative \((\mathbf{I}-\mathbf{G}_t)\boldsymbol{\Sigma}_c(\mathbf{x}_t)(\mathbf{I}-\mathbf{G}_t)^{\top}\) shape implied by the theorem. At high noise \(\mathbf{G}_t\approx\mathbf{0}\) and the concept-conditional posterior of \(\mathbf{c}(\boldsymbol{\pi})\) is broad, while at low noise \(\mathbf{G}_t\to\mathbf{I}\) and the residual \(\boldsymbol{\delta}\) is largely determined by \(\mathbf{x}_t\).

\subsection{Global Concept Visualizations}
\label{app:global_concept_visualizations}

The following visualizations provide a broader view of what the learned components capture across datasets. Each row corresponds to one learned component \(k\) and shows uncurated samples generated from the posteriors \(\widehat{\boldsymbol{\pi}}_i\) of the top-10 in-distribution samples ranked by \(\widehat{\pi}_{i,k}\). The figures include every learned component rather than only selected examples, which gives additional insight into the structure learned by the model, including recurring visual modes, component diversity, and failure cases. Presenting all components keeps the evidence behind our interpretations available for inspection, consistent with broader work on auditable AI-assisted research~\citep{geng2026atelier}.

\newcommand{\globalconceptfig}[4]{%
  \begin{figure}[p]
    \centering
    \includegraphics[width=\textwidth,height=0.80\textheight,keepaspectratio]{#2}
    \caption{Global concept visualization for #1. #3 Rows cover all learned components, with uncurated prototype samples shown for each component.}
    \label{#4}
  \end{figure}
}

\globalconceptfig{CelebA}{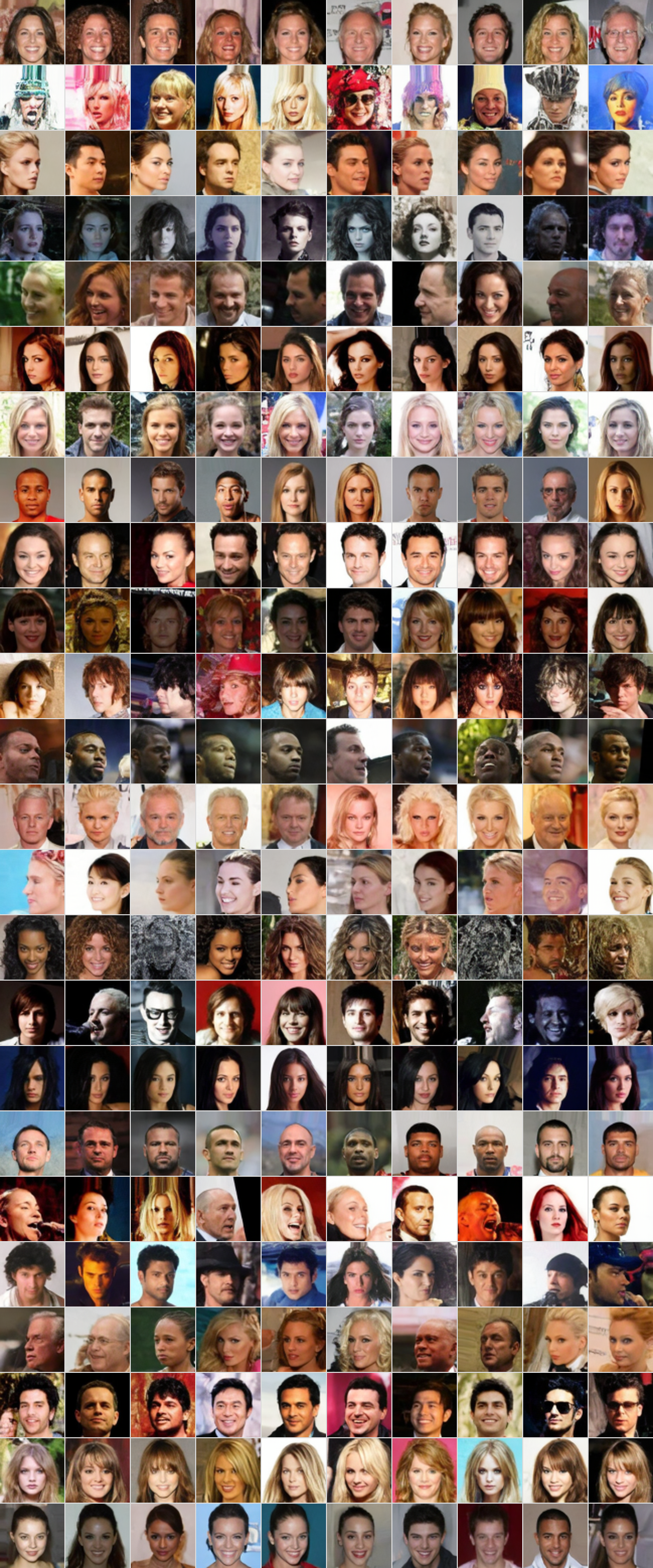}{The model uses 24 components across 4 groups.}{fig:global-concepts-celeba-24c4g}

\globalconceptfig{CIFAR-10}{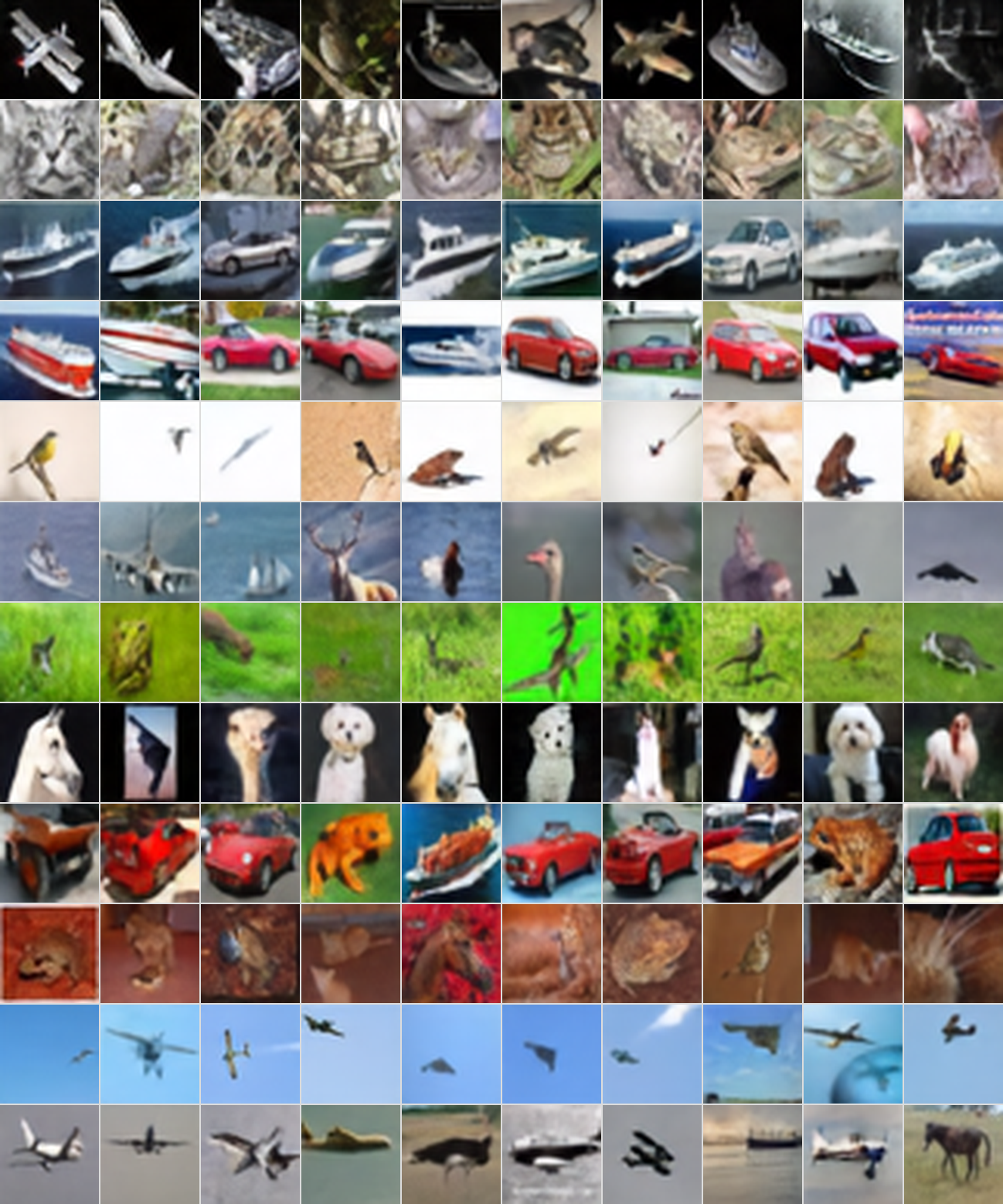}{The model uses 12 components in one group.}{fig:global-concepts-cifar10-12c1g}

\globalconceptfig{CIFAR-10}{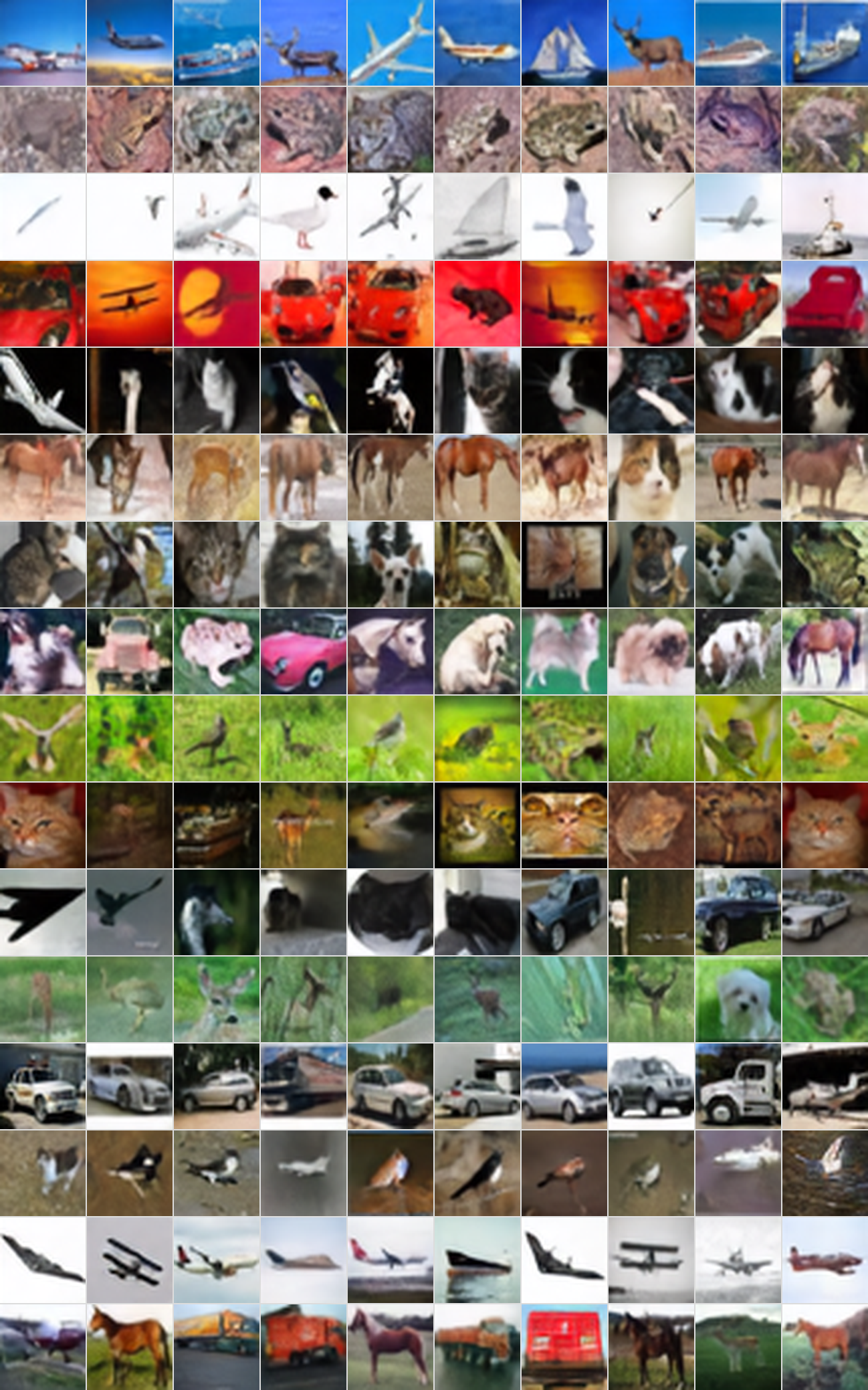}{The model uses 16 components in one group.}{fig:global-concepts-cifar10-16c1g}

\globalconceptfig{CIFAR-10 with concept distillation}{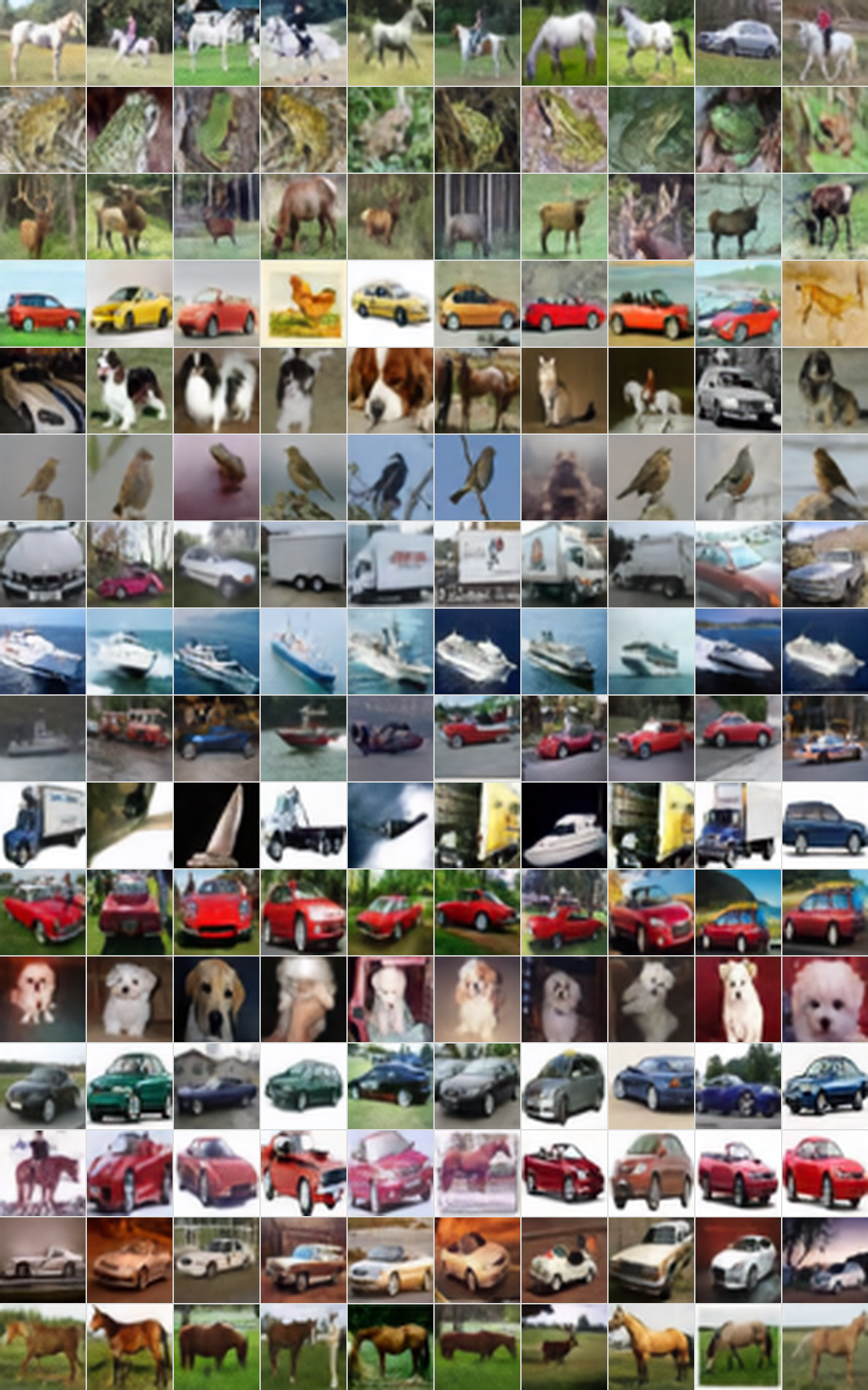}{The model uses 16 components in one group.}{fig:global-concepts-cifar10-distill-16c1g}

\globalconceptfig{CIFAR-10}{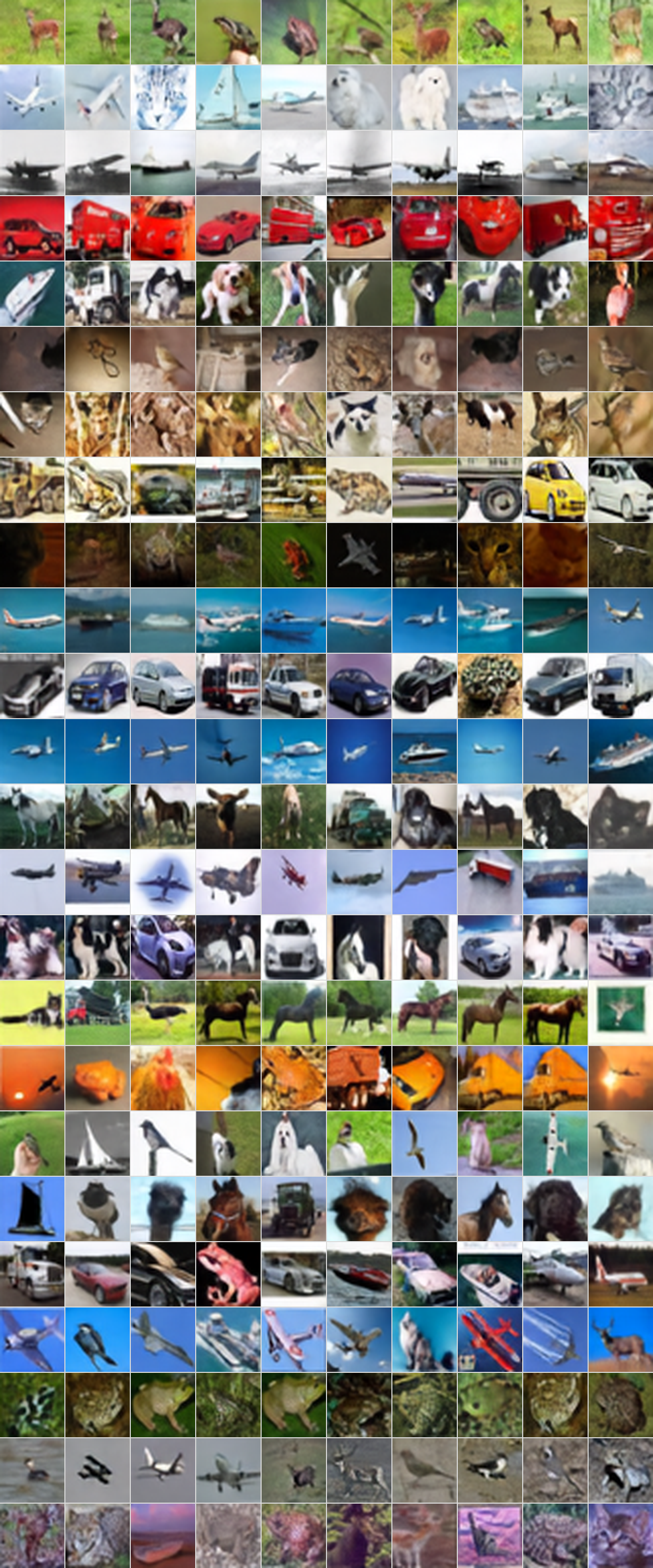}{The model uses 24 components in one group.}{fig:global-concepts-cifar10-24c1g}

\globalconceptfig{CIFAR-10}{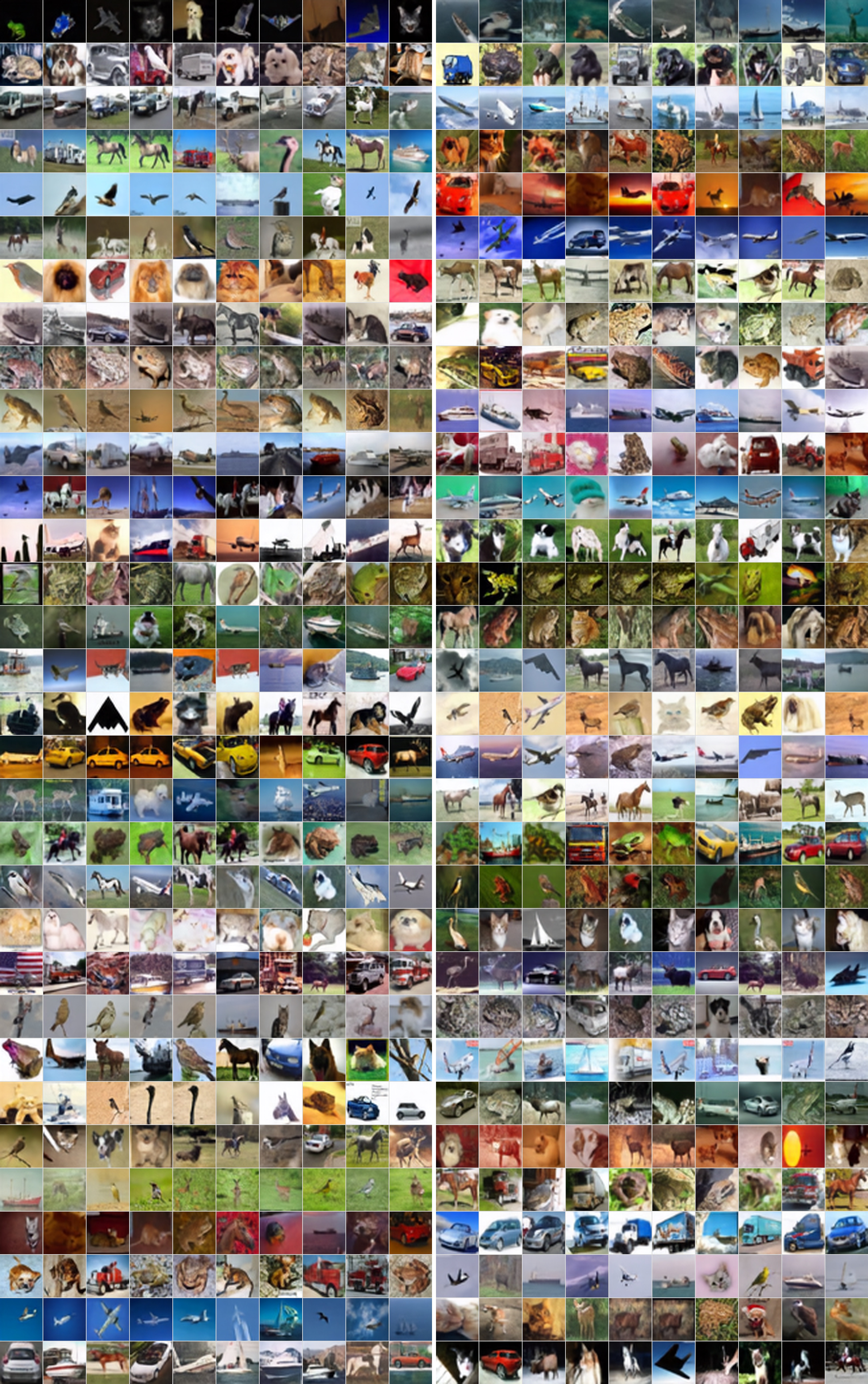}{The model uses 64 components across 8 groups.}{fig:global-concepts-cifar10-64c8g}

\globalconceptfig{LSUN Bedroom}{plots/concept_gallery/LSUNBedroom_appendix_global_concept_gallery_rowwise_10cols_full_ddpm_no_annotations.png}{The visualization is shown without text annotations.}{fig:global-concepts-lsun-bedroom}

\globalconceptfig{LSUN Church}{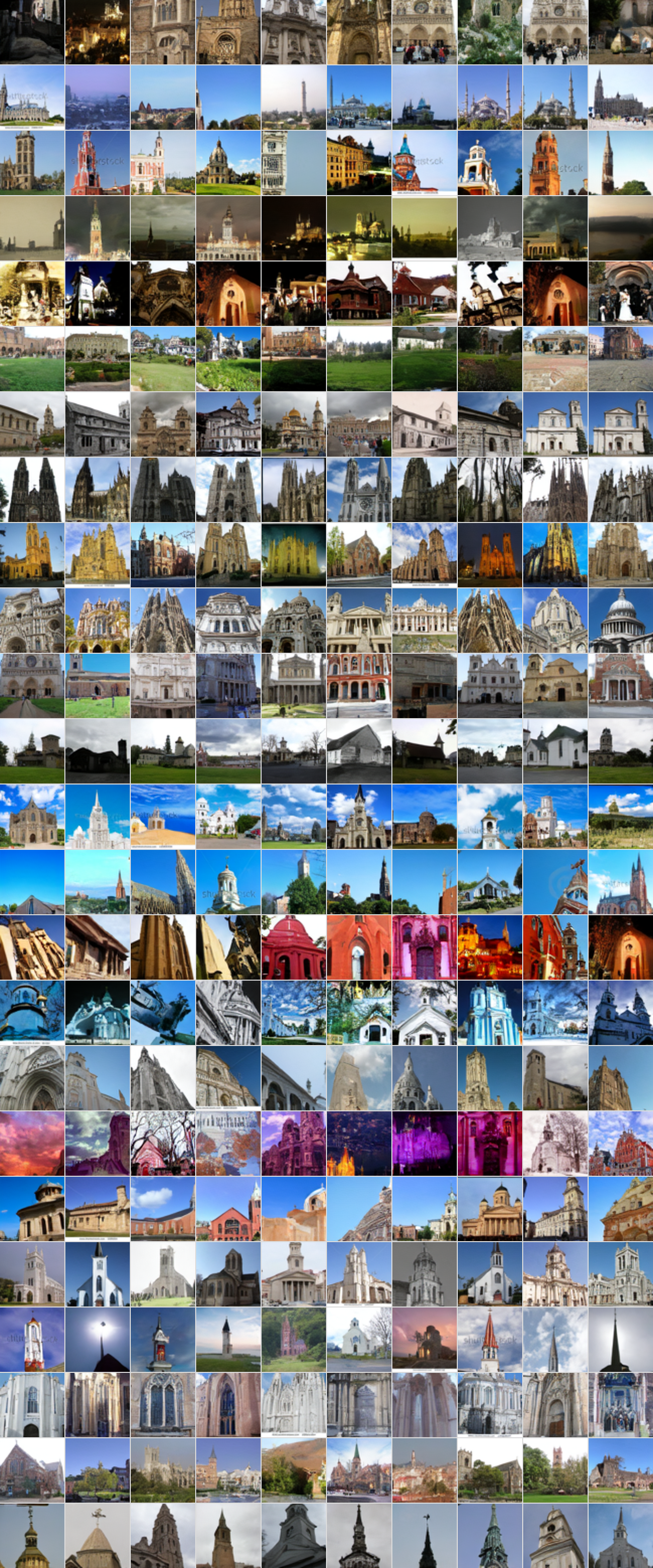}{The model uses 24 components in one group.}{fig:global-concepts-lsun-church-24c1g}

\clearpage

\subsection{Generation Quality Metrics with 100-Step DDIM}
\label{app:generation-metrics}

We report generation quality metrics from 100-step DDIM sampling as auxiliary diagnostics. Table~\ref{tab:generation-metrics} compares DCDM with the corresponding generative baseline for each dataset. Bold entries indicate the better method within each dataset for each metric.

\begin{table}[h]
  \centering
  \caption{Generation quality metrics using 100-step DDIM sampling.}
  \label{tab:generation-metrics}
  \scriptsize
  \setlength{\tabcolsep}{2.5pt}
  \resizebox{\linewidth}{!}{%
  \begin{tabular}{l l c c c c c c c}
    \toprule
    Dataset
      & Method
      & FID \(\downarrow\)
      & KID \(\downarrow\)
      & IS \(\uparrow\)
      & Precision \(\uparrow\)
      & Recall \(\uparrow\)
      & LPIPS \(\uparrow\)
      & MS-SSIM \(\downarrow\) \\
    \midrule
    \multirow{2}{*}{CIFAR-10}
      & Baseline
      & \(4.815{\pm}0.080\)
      & \(0.02702{\pm}0.00038\)
      & \(6.308{\pm}0.034\)
      & \(0.689{\pm}0.029\)
      & \(0.378{\pm}0.023\)
      & \(\mathbf{0.257{\pm}0.006}\)
      & \(0.387{\pm}0.019\) \\
    & Ours
      & \(\mathbf{4.611{\pm}0.030}\)
      & \(\mathbf{0.00379{\pm}0.00006}\)
      & \(\mathbf{8.874{\pm}0.034}\)
      & \(\mathbf{0.710{\pm}0.025}\)
      & \(\mathbf{0.687{\pm}0.011}\)
      & \(0.221{\pm}0.002\)
      & \(\mathbf{0.284{\pm}0.038}\) \\
    \midrule
    \multirow{2}{*}{CelebA}
      & Baseline
      & \(\mathbf{4.091{\pm}0.025}\)
      & \(\mathbf{0.00283{\pm}0.00002}\)
      & \(2.782{\pm}0.010\)
      & \(0.724{\pm}0.012\)
      & \(\mathbf{0.582{\pm}0.014}\)
      & \(\mathbf{0.280{\pm}0.013}\)
      & \(\mathbf{0.326{\pm}0.023}\) \\
    & Ours
      & \(4.593{\pm}0.014\)
      & \(0.00331{\pm}0.00012\)
      & \(\mathbf{2.817{\pm}0.001}\)
      & \(\mathbf{0.743{\pm}0.006}\)
      & \(0.566{\pm}0.012\)
      & \(0.270{\pm}0.001\)
      & \(0.327{\pm}0.011\) \\
    \midrule
    \multirow{2}{*}{C-ImageNet}
      & Baseline
      & \(21.366{\pm}0.183\)
      & \(0.01450{\pm}0.00017\)
      & \(\mathbf{15.022{\pm}0.141}\)
      & \(\mathbf{0.599{\pm}0.034}\)
      & \(0.627{\pm}0.032\)
      & \(0.550{\pm}0.010\)
      & \(\mathbf{0.142{\pm}0.000}\) \\
    & Ours
      & \(\mathbf{19.295{\pm}0.146}\)
      & \(\mathbf{0.01231{\pm}0.00025}\)
      & \(10.700{\pm}0.021\)
      & \(0.591{\pm}0.004\)
      & \(\mathbf{0.639{\pm}0.006}\)
      & \(\mathbf{0.561{\pm}0.020}\)
      & \(0.151{\pm}0.025\) \\
    \midrule
    \multirow{2}{*}{LSUN Bedroom}
      & Baseline
      & \(6.173{\pm}0.020\)
      & \(0.00412{\pm}0.00020\)
      & \(2.567{\pm}0.017\)
      & \(0.626{\pm}0.006\)
      & \(0.505{\pm}0.031\)
      & \(\mathbf{0.489{\pm}0.008}\)
      & \(0.145{\pm}0.006\) \\
    & Ours
      & \(\mathbf{5.028{\pm}0.062}\)
      & \(\mathbf{0.00328{\pm}0.00012}\)
      & \(\mathbf{2.575{\pm}0.012}\)
      & \(\mathbf{0.627{\pm}0.007}\)
      & \(\mathbf{0.520{\pm}0.005}\)
      & \(0.484{\pm}0.012\)
      & \(\mathbf{0.143{\pm}0.013}\) \\
    \midrule
    \multirow{2}{*}{LSUN Church}
      & Baseline
      & \(6.941{\pm}0.012\)
      & \(0.00513{\pm}0.00010\)
      & \(2.828{\pm}0.012\)
      & \(0.693{\pm}0.010\)
      & \(0.499{\pm}0.020\)
      & \(\mathbf{0.459{\pm}0.003}\)
      & \(0.169{\pm}0.014\) \\
    & Ours
      & \(\mathbf{5.142{\pm}0.039}\)
      & \(\mathbf{0.00345{\pm}0.00010}\)
      & \(\mathbf{2.876{\pm}0.006}\)
      & \(\mathbf{0.701{\pm}0.010}\)
      & \(\mathbf{0.530{\pm}0.019}\)
      & \(0.458{\pm}0.013\)
      & \(\mathbf{0.167{\pm}0.019}\) \\
    \bottomrule
  \end{tabular}%
  }
\end{table}

\subsection{Extended CAC Diagnostics}
\label{app:cac-extended}

Tables~\ref{tab:cac-dino-ext} and~\ref{tab:cac-clip-ext} report the full CAC diagnostics under DINOv2 and CLIP. In addition to $\Delta_{\text{tgt}}$, $\Delta_{\text{ctrl}}$, and the lift reported in the main text, we include a high-mass control $\Delta_{\text{hi}}$ that ablates the second-highest-mass non-target component (matching the target in $\boldsymbol{\pi}$-perturbation magnitude), the half-ablation magnitude $\Delta_{\text{half}}$ obtained by replacing $\boldsymbol{\pi}^{\setminus k}$ with the partial-ablation distribution at $\lambda=0.5$, and direction consistencies measured as the mean pairwise cosine similarity of ablation-induced embedding shifts across samples. The corresponding lift$_{\text{hi}} = \Delta_{\text{tgt}}-\Delta_{\text{hi}}$ remains positive on every dataset and encoder. The direction-consistency gap (target \(\sim 0.1\)–\(0.2\), control \(\sim 0\)), together with the smooth ablation sweep in Figure~\ref{fig:cac-decay}, shows that targeted ablations move samples along coherent semantic directions while control ablations produce essentially random shifts.

\begin{table}[h]
  \centering
  \caption{CAC diagnostics under DINOv2.}
  \label{tab:cac-dino-ext}
  \footnotesize
  \setlength{\tabcolsep}{3pt}
  \resizebox{\linewidth}{!}{%
  \begin{tabular}{l cccccc cc}
    \toprule
    & \multicolumn{6}{c}{Magnitude} & \multicolumn{2}{c}{Direction consistency} \\
    \cmidrule(lr){2-7}\cmidrule(lr){8-9}
    Dataset
      & $\Delta_{\text{tgt}}\,\uparrow$
      & $\Delta_{\text{ctrl}}\,\downarrow$
      & $\Delta_{\text{hi}}\,\downarrow$
      & $\Delta_{\text{half}}$
      & lift $\uparrow$
      & lift$_{\text{hi}}\,\uparrow$
      & target $\uparrow$
      & control $\downarrow$ \\
    \midrule
    CIFAR-10      & $1.283 \pm 0.004$ & $0.069 \pm 0.004$ & $1.169 \pm 0.007$ & $0.971 \pm 0.033$ & $1.214 \pm 0.007$ & $0.114 \pm 0.011$ & $0.105 \pm 0.002$ & $0.001 \pm 0.001$ \\
    C-ImageNet    & $1.250 \pm 0.003$ & $0.356 \pm 0.009$ & $1.125 \pm 0.008$ & $1.039 \pm 0.007$ & $0.893 \pm 0.010$ & $0.125 \pm 0.011$ & $0.082 \pm 0.001$ & $0.002 \pm 0.001$ \\
    CelebA        & $0.990 \pm 0.010$ & $0.162 \pm 0.001$ & $0.547 \pm 0.004$ & $0.508 \pm 0.014$ & $0.828 \pm 0.010$ & $0.443 \pm 0.011$ & $0.221 \pm 0.006$ & $0.002 \pm 0.002$ \\
    LSUN Bedroom  & $1.017 \pm 0.018$ & $0.297 \pm 0.004$ & $0.916 \pm 0.011$ & $0.806 \pm 0.016$ & $0.720 \pm 0.022$ & $0.101 \pm 0.027$ & $0.087 \pm 0.006$ & $0.001 \pm 0.001$ \\
    LSUN Church   & $1.189 \pm 0.008$ & $0.264 \pm 0.004$ & $1.029 \pm 0.009$ & $0.967 \pm 0.011$ & $0.925 \pm 0.007$ & $0.160 \pm 0.014$ & $0.108 \pm 0.002$ & $0.001 \pm 0.001$ \\
    \bottomrule
  \end{tabular}%
  }
\end{table}

\begin{table}[h]
  \centering
  \caption{CAC diagnostics under CLIP.}
  \label{tab:cac-clip-ext}
  \footnotesize
  \setlength{\tabcolsep}{3pt}
  \resizebox{\linewidth}{!}{%
  \begin{tabular}{l cccccc cc}
    \toprule
    & \multicolumn{6}{c}{Magnitude} & \multicolumn{2}{c}{Direction consistency} \\
    \cmidrule(lr){2-7}\cmidrule(lr){8-9}
    Dataset
      & $\Delta_{\text{tgt}}\,\uparrow$
      & $\Delta_{\text{ctrl}}\,\downarrow$
      & $\Delta_{\text{hi}}\,\downarrow$
      & $\Delta_{\text{half}}$
      & lift $\uparrow$
      & lift$_{\text{hi}}\,\uparrow$
      & target $\uparrow$
      & control $\downarrow$ \\
    \midrule
    CIFAR-10      & $0.612 \pm 0.007$ & $0.039 \pm 0.002$ & $0.528 \pm 0.007$ & $0.417 \pm 0.012$ & $0.573 \pm 0.007$ & $0.085 \pm 0.010$ & $0.166 \pm 0.008$ & $0.002 \pm 0.004$ \\
    C-ImageNet    & $0.665 \pm 0.003$ & $0.150 \pm 0.005$ & $0.571 \pm 0.012$ & $0.508 \pm 0.001$ & $0.515 \pm 0.003$ & $0.094 \pm 0.010$ & $0.132 \pm 0.004$ & $0.004 \pm 0.001$ \\
    CelebA        & $0.660 \pm 0.005$ & $0.093 \pm 0.005$ & $0.357 \pm 0.005$ & $0.324 \pm 0.011$ & $0.567 \pm 0.010$ & $0.303 \pm 0.010$ & $0.198 \pm 0.003$ & $0.003 \pm 0.004$ \\
    LSUN Bedroom  & $0.456 \pm 0.005$ & $0.114 \pm 0.002$ & $0.400 \pm 0.007$ & $0.341 \pm 0.003$ & $0.342 \pm 0.005$ & $0.056 \pm 0.011$ & $0.148 \pm 0.008$ & $0.003 \pm 0.004$ \\
    LSUN Church   & $0.608 \pm 0.003$ & $0.117 \pm 0.001$ & $0.511 \pm 0.002$ & $0.469 \pm 0.001$ & $0.491 \pm 0.005$ & $0.097 \pm 0.005$ & $0.149 \pm 0.003$ & $0.001 \pm 0.001$ \\
    \bottomrule
  \end{tabular}%
  }
\end{table}

\subsection{Extended Neighborhood and Probe Diagnostics}
\label{app:npc-probe-extended}

Table~\ref{tab:npc-probe-ext} reports the full NC and linear-probe diagnostics. NC uses the leave-source-out nearest-neighbor protocol at $m=10$, and probe rows use \(\widehat{\boldsymbol{\pi}}=\mathbb{E}_{q_\phi(\boldsymbol{\pi}\mid\mathbf{x}_0)}[\boldsymbol{\pi}]\) as the target. The final column reports the saturation ceiling of \(A^D_{\text{adj}}\) under hard DINOv2 k-means and serves as a metric calibration. \(A_{\text{adj}}\) scores hard 1-of-K assignments, while \textsc{DCDM} is compositional by design and produces soft Dirichlet distributions over multiple components.

\begin{table}[h]
  \centering
  \caption{NC and linear-probe diagnostics.}
  \label{tab:npc-probe-ext}
  \scriptsize
  \setlength{\tabcolsep}{1.8pt}
  \resizebox{\linewidth}{!}{%
  \begin{tabular}{l cc cc cc c}
    \toprule
    Dataset
      & \multicolumn{2}{c}{NC@10 LSO}
      & \multicolumn{2}{c}{DINO probe}
      & \multicolumn{2}{c}{CLIP probe}
      & K-means $A_{\text{adj}}^D$ \\
    \cmidrule(lr){2-3}
    \cmidrule(lr){4-5}
    \cmidrule(lr){6-7}
    & DINO & CLIP & $R^2$ & $A_{\text{adj}}$ & $R^2$ & $A_{\text{adj}}$ & \\
    \midrule
    CIFAR-10               & $0.325 \pm 0.006$ & $0.371 \pm 0.006$ & $0.510 \pm 0.003$ & $0.420 \pm 0.006$ & $0.584 \pm 0.003$ & $0.453 \pm 0.008$ & $0.972 \pm 0.003$ \\
    C-ImageNet             & $0.364 \pm 0.008$ & $0.358 \pm 0.004$ & $0.451 \pm 0.001$ & $0.398 \pm 0.004$ & $0.471 \pm 0.002$ & $0.407 \pm 0.003$ & $0.963 \pm 0.002$ \\
    CelebA                 & $0.387 \pm 0.012$ & $0.314 \pm 0.010$ & $0.741 \pm 0.001$ & $0.634 \pm 0.003$ & $0.646 \pm 0.002$ & $0.548 \pm 0.002$ & $0.986 \pm 0.001$ \\
    LSUN Bedroom           & $0.186 \pm 0.009$ & $0.200 \pm 0.006$ & $0.437 \pm 0.003$ & $0.303 \pm 0.013$ & $0.418 \pm 0.003$ & $0.283 \pm 0.008$ & $0.931 \pm 0.003$ \\
    LSUN Church            & $0.344 \pm 0.010$ & $0.337 \pm 0.001$ & $0.541 \pm 0.001$ & $0.374 \pm 0.005$ & $0.555 \pm 0.001$ & $0.375 \pm 0.001$ & $0.955 \pm 0.002$ \\
    \bottomrule
  \end{tabular}%
  }
\end{table}

\subsection{Extended SGA Diagnostics}
\label{app:sga-extended}

Table~\ref{tab:sga-ext} reports source-generation agreement. The \(S_{\text{mis}}\) column is the unrelated generated-image baseline.

\begin{table}[h]
  \centering
  \caption{SGA diagnostics.}
  \label{tab:sga-ext}
  \scriptsize
  \setlength{\tabcolsep}{1.8pt}
  \resizebox{\linewidth}{!}{%
  \begin{tabular}{l ccccc ccccc}
    \toprule
    & \multicolumn{5}{c}{DINOv2} & \multicolumn{5}{c}{CLIP} \\
    \cmidrule(lr){2-6}\cmidrule(lr){7-11}
    Dataset
      & $S_{\text{match}}$
      & $S_{\text{mis}}$
      & $S_{\text{random}}$
      & $S_{\text{NN}}$
      & lift
      & $S_{\text{match}}$
      & $S_{\text{mis}}$
      & $S_{\text{random}}$
      & $S_{\text{NN}}$
      & lift \\
    \midrule
    CIFAR-10     & $0.759 \pm 0.001$ & $0.094 \pm 0.000$ & $0.084 \pm 0.000$ & $0.709 \pm 0.000$ & $0.665 \pm 0.001$ & $0.949 \pm 0.000$ & $0.762 \pm 0.000$ & $0.757 \pm 0.000$ & $0.941 \pm 0.000$ & $0.187 \pm 0.000$ \\
    C-ImageNet   & $0.242 \pm 0.000$ & $0.031 \pm 0.000$ & $0.026 \pm 0.000$ & $0.767 \pm 0.000$ & $0.211 \pm 0.000$ & $0.789 \pm 0.000$ & $0.663 \pm 0.000$ & $0.636 \pm 0.000$ & $0.920 \pm 0.000$ & $0.126 \pm 0.000$ \\
    CelebA       & $0.648 \pm 0.000$ & $0.335 \pm 0.000$ & $0.317 \pm 0.000$ & $0.817 \pm 0.000$ & $0.313 \pm 0.000$ & $0.837 \pm 0.000$ & $0.692 \pm 0.000$ & $0.670 \pm 0.000$ & $0.924 \pm 0.000$ & $0.146 \pm 0.000$ \\
    LSUN Bedroom & $0.481 \pm 0.001$ & $0.314 \pm 0.002$ & $0.304 \pm 0.000$ & $0.794 \pm 0.000$ & $0.167 \pm 0.002$ & $0.881 \pm 0.001$ & $0.837 \pm 0.000$ & $0.823 \pm 0.000$ & $0.948 \pm 0.000$ & $0.044 \pm 0.000$ \\
    LSUN Church  & $0.360 \pm 0.001$ & $0.098 \pm 0.000$ & $0.088 \pm 0.000$ & $0.751 \pm 0.000$ & $0.262 \pm 0.001$ & $0.837 \pm 0.000$ & $0.731 \pm 0.000$ & $0.710 \pm 0.000$ & $0.928 \pm 0.000$ & $0.105 \pm 0.000$ \\
    \bottomrule
\end{tabular}%
  }
\end{table}

Figure~\ref{fig:sga-visual-cues} provides qualitative examples corresponding to the SGA metric.

\newcommand{\sgavisualcell}[1]{%
  \begin{minipage}[t]{0.47\linewidth}
    \includegraphics[width=\linewidth]{#1}
  \end{minipage}%
}

\newcommand{\sgavisualdatasetblock}[2]{%
  \noindent
  \begin{minipage}[c]{0.065\linewidth}
    \centering
    \rotatebox{90}{\scriptsize\textbf{#1}}
  \end{minipage}\hfill
  \begin{minipage}[c]{0.91\linewidth}
    #2
  \end{minipage}\par
}

\begin{figure}[!ht]
  \centering
  \setlength{\parskip}{0pt}
  \setlength{\abovecaptionskip}{4pt}
  \noindent
  \begin{minipage}[c]{0.065\linewidth}
    \mbox{}
  \end{minipage}\hfill
  \begin{minipage}[c]{0.91\linewidth}
    \makebox[0.05\linewidth][c]{\scriptsize\textbf{Source}}\hspace{0.46\linewidth}
    \makebox[0.05\linewidth][c]{\scriptsize\textbf{Source}}
  \end{minipage}\par\vspace{0.2em}
  \sgavisualdatasetblock{C-ImageNet}{%
    \sgavisualcell{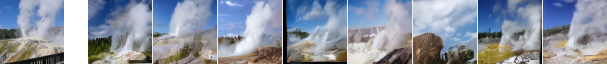}\hspace{0.04\linewidth}
    \sgavisualcell{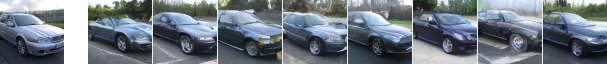}\par\vspace{0.35em}
    \sgavisualcell{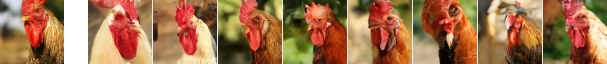}\hspace{0.04\linewidth}
    \sgavisualcell{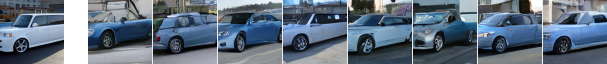}\par\vspace{0.35em}
    \sgavisualcell{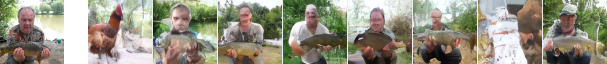}\hspace{0.04\linewidth}
    \sgavisualcell{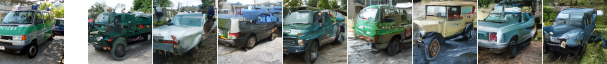}
  }

  \vspace{0.45em}
  \sgavisualdatasetblock{CelebA}{%
    \sgavisualcell{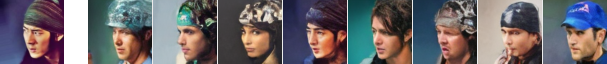}\hspace{0.04\linewidth}
    \sgavisualcell{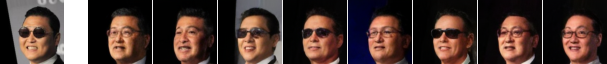}\par\vspace{0.35em}
    \sgavisualcell{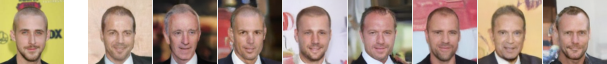}\hspace{0.04\linewidth}
    \sgavisualcell{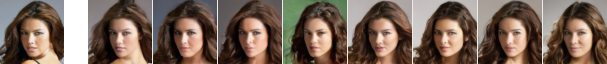}\par\vspace{0.35em}
    \sgavisualcell{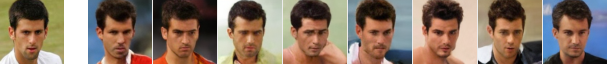}\hspace{0.04\linewidth}
    \sgavisualcell{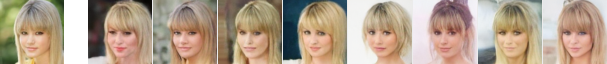}
  }

  \vspace{0.45em}
  \sgavisualdatasetblock{LSUN Bedroom}{%
    \sgavisualcell{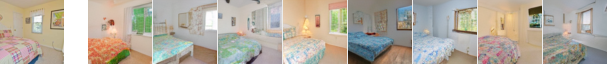}\hspace{0.04\linewidth}
    \sgavisualcell{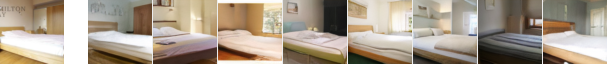}\par\vspace{0.35em}
    \sgavisualcell{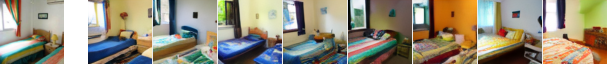}\hspace{0.04\linewidth}
    \sgavisualcell{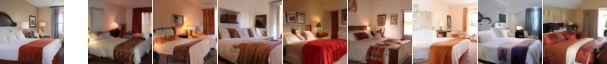}\par\vspace{0.35em}
    \sgavisualcell{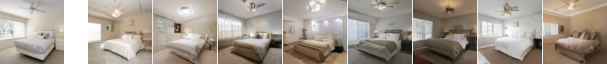}\hspace{0.04\linewidth}
    \sgavisualcell{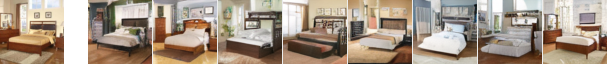}
  }

  \vspace{0.45em}
  \sgavisualdatasetblock{LSUN Church}{%
    \sgavisualcell{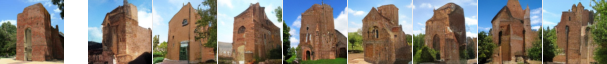}\hspace{0.04\linewidth}
    \sgavisualcell{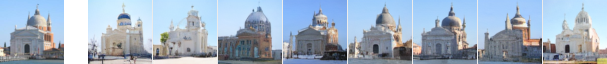}\par\vspace{0.35em}
    \sgavisualcell{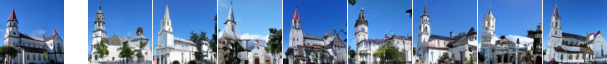}\hspace{0.04\linewidth}
    \sgavisualcell{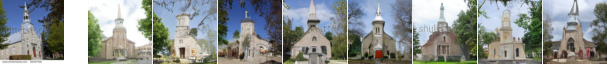}\par\vspace{0.35em}
    \sgavisualcell{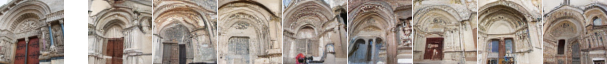}\hspace{0.04\linewidth}
    \sgavisualcell{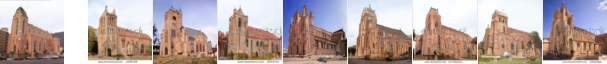}
  }
  \caption{Source-generation agreement visualization. Each strip begins with a source image and then shows generations from the corresponding inferred concept distribution.}
  \label{fig:sga-visual-cues}
\end{figure}

\subsection{Concept Capacity Ablation}
\label{app:concept-capacity-ablation}

We evaluate how the number of learned components affects the quality of discovered concepts on CIFAR-10. Table~\ref{tab:concept-capacity-ablation} reports DINO-primary metrics. Here, \(K\) denotes the total number of concept components across all groups, and \(G\) denotes the number of groups.

\begin{table}[h]
  \centering
  \caption{Concept capacity ablation on CIFAR-10.}
  \label{tab:concept-capacity-ablation}
  \scriptsize
  \setlength{\tabcolsep}{3pt}
  \begin{tabular}{l c c c c c c}
    \toprule
    Dataset
      & \(K\)
      & \(G\)
      & CAC lift \(\uparrow\)
      & NC@10 LSO \(\uparrow\)
      & Probe \(R^2\) \(\uparrow\)
      & SGA lift \(\uparrow\) \\
    \midrule
    \multirow{4}{*}{CIFAR-10}
      & \(12\) & \(1\) & \(1.134 \pm 0.010\) & \(0.447 \pm 0.010\) & \(0.563 \pm 0.001\) & \(0.599 \pm 0.001\) \\
      & \(16\) & \(1\) & \(1.214 \pm 0.007\) & \(0.325 \pm 0.006\) & \(0.510 \pm 0.003\) & \(0.665 \pm 0.001\) \\
      & \(24\) & \(1\) & \(1.216 \pm 0.002\) & \(0.246 \pm 0.002\) & \(0.481 \pm 0.003\) & \(0.670 \pm 0.000\) \\
      & \(64\) & \(8\) & \(0.731 \pm 0.009\) & \(0.107 \pm 0.002\) & \(0.457 \pm 0.002\) & \(0.674 \pm 0.000\) \\
    \bottomrule
  \end{tabular}
\end{table}

Across the single-group variants, CAC remains strong as \(K\) increases from 12 to 24, indicating that the learned components continue to interventionally shape generation under moderate changes in concept capacity. At the same time, NC and probe \(R^2\) decrease with larger \(K\), suggesting that additional components split CIFAR-10 into finer or partially overlapping factors that are less aligned with DINO-local neighborhoods. In contrast, SGA improves with \(K\), indicating that higher concept capacity can preserve more source-image-specific information. The high-capacity grouped setting with \(K=64\) and \(G=8\) follows the same tradeoff more strongly. SGA remains high, but CAC and NC drop substantially. The result suggests that high-capacity grouped concept spaces can over-fragment the data distribution, preserving source-image information while weakening component-level coherence.

\subsection{Optional Concept Distillation}
\label{app:concept-distillation}

Complementing DCDM, we consider an optional learning scheme referred to as \textit{concept distillation}. While the diffusion objective in Eq.~\eqref{eq:loss_diff} alone enables the model to discover meaningful structure in a fully unsupervised manner, the learned structure typically reflects visual semantics present in the input distribution. To encourage the model to capture higher-level semantic relationships beyond purely visual similarity, we introduce an additional training signal from a foundation model. In practice, the proposed model does not rely on this auxiliary objective, and the majority of experiments are conducted without concept distillation.

The insight behind concept distillation is that a good concept learner should understand data in a way aligned with an oracle's knowledge. Prior work building on the Concept Bottleneck Model \citep{koh2020cbm} enforces a similar principle by explicitly using concept annotations from domain experts or crowd-sourcing as a learning signal for supervised concept learning on intermediate neural network layers. However, such supervision is costly and often unavailable. In contrast, our approach replaces human labeling with knowledge distillation from a foundation model. Concretely, given an input $\mathbf{x}_0$, the concept encoder $f_{\text{concept}}^\phi$ produces logits $\mathbf{h}$, which parameterize Dirichlet parameters $\boldsymbol{\alpha}$ and induce a concept distribution $\boldsymbol{\pi} \in \Delta^{K-1}$. Concept distillation is applied directly to $\mathbf{h}$, encouraging the relational structure of $\mathbf{h}$ to align with semantic representations obtained from a foundation model.

We employ a foundation model $f_\text{oracle}$ to generate a natural language description from $\mathbf{x}_0$ and a prompt $p$. The description is then embedded using a CLIP text encoder $f_{\text{clip}}$ \citep{clip}, producing a semantic embedding $\mathbf{e} \in \mathbb{R}^d$, where $d \gg K$. Given a batch of unperturbed inputs $\mathbf{X} = \{\mathbf{x}^1, \dots, \mathbf{x}^m\}$, their corresponding embeddings $\{\mathbf{e}^i\}_{i=1}^m$, and logits $\{\mathbf{h}^i\}_{i=1}^m$, we apply the relational distillation loss of~\cite{park2019relational}:

\begin{gather*}
L_{\text{distill}} =
\sum_{(\mathbf{x}^i, \mathbf{x}^j, \mathbf{x}^k) \in \mathbf{X}^3}
\, l_\delta\big( \psi(\mathbf{h}^i, \mathbf{h}^j, \mathbf{h}^k), \psi(\mathbf{e}^i, \mathbf{e}^j, \mathbf{e}^k) \big)
\label{eq:ldistill} \\[0.5em]
\psi(\mathbf{v}^i, \mathbf{v}^j, \mathbf{v}^k) =
\langle \hat{\mathbf{v}}^{i,j}, \hat{\mathbf{v}}^{k,j} \rangle,
\quad
\hat{\mathbf{v}}^{i,j} = \frac{\mathbf{v}^i - \mathbf{v}^j}{\|\mathbf{v}^i - \mathbf{v}^j\|_2}
\label{eq:psi}
\end{gather*}

where $l_\delta$ denotes the Huber loss~\citep{huber_loss}. This objective encourages the concept encoder to preserve the relative semantic relationships between inputs as captured by the foundation model. We evaluate whether the optional weak semantic supervision changes the learned concepts. Table~\ref{tab:concept-distillation-ablation} compares the vision-only model against concept-distilled DCDM on CIFAR-10.

\begin{table}[h]
  \centering
  \caption{Optional concept-distillation ablation on CIFAR-10.}
  \label{tab:concept-distillation-ablation}
  \scriptsize
  \setlength{\tabcolsep}{3pt}
  \begin{tabular}{l c c c c c}
    \toprule
    Dataset
      & Concept-distilled
      & CAC lift \(\uparrow\)
      & NC@10 LSO \(\uparrow\)
      & Probe \(R^2\) \(\uparrow\)
      & SGA lift \(\uparrow\) \\
    \midrule
    CIFAR-10 & \(\times\) & \(1.214 \pm 0.007\) & \(0.325 \pm 0.006\) & \(0.510 \pm 0.003\) & \(0.665 \pm 0.001\) \\
    CIFAR-10 & \(\checkmark\) & \(1.202 \pm 0.005\) & \(0.524 \pm 0.006\) & \(0.638 \pm 0.005\) & \(0.663 \pm 0.001\) \\
    \bottomrule
  \end{tabular}
\end{table}

Concept distillation primarily affects semantic alignment rather than generative control. The vision-only model matches the concept-distilled variant on CAC and SGA, showing that external semantic supervision is not needed for learned components to interventionally shape generation or preserve source-image information. Distillation improves NC and probe \(R^2\), suggesting that weak semantic supervision from a foundation model aligns the learned concept space more closely with external feature geometry.

\end{document}